\pdfoutput=1
\documentclass[10pt,letterpaper]{article}

\usepackage[letterpaper,margin=1in]{geometry}
\usepackage{times}
\usepackage{natbib}
\setcitestyle{authoryear,round,citesep={;},aysep={,},yysep={;}}

\usepackage[utf8]{inputenc}
\usepackage[T1]{fontenc}
\usepackage[hidelinks]{hyperref}
\usepackage{xurl}
\usepackage{booktabs}
\usepackage{amsfonts}
\usepackage{amsmath}
\usepackage{nicefrac}
\usepackage{microtype}
\usepackage{xcolor}
\usepackage{graphicx}
\usepackage{adjustbox}
\usepackage{placeins}
\usepackage{tikz}
\usepackage{amssymb}

\title{MisLocus: A single-cell imaging benchmark for protein mislocalization}
\author{%
  Johan Fredin Haslum\textsuperscript{1}, Alán F Muñoz\textsuperscript{1,2}, Cihan Ruan\textsuperscript{1}\\
  Anne E Carpenter\textsuperscript{2,1}, Shantanu Singh\textsuperscript{1}, Runxi Shen\textsuperscript{2,1}\\[0.5em]
  \small \textsuperscript{1}Broad Institute of MIT and Harvard, Cambridge, MA 02142, USA\\
  \small \textsuperscript{2}Purdue University, West Lafayette, IN 47907, USA
}
\date{}
\hypersetup{
  pdftitle={MisLocus: A single-cell imaging benchmark for protein mislocalization},
  pdfauthor={Johan Fredin Haslum, Alán F Muñoz, Cihan Ruan, Anne E Carpenter, Shantanu Singh, Runxi Shen}
}

\begin{document}

\maketitle

\begin{abstract}

Genetic variants that alter the location of proteins within cells can disrupt protein function and contribute to disease. Microscopy can detect protein mislocalization, but benchmarking image representations for automated detection requires data for reference (healthy) proteins and their variants, with replicates that separate biological signal from technical variation. We introduce \textbf{MisLocus}, a single-cell imaging benchmark for variant-induced protein mislocalization. It contains $\sim$3.3 million single-cell images, covering 250 reference proteins and 1,291 variants, with experimental replicates spanning imaging wells, plates, and batches. We evaluate 19 image representations from five model families (CellProfiler, Cytoself, SubCell, MorphEM, and DINOv3), including handcrafted features, pretrained representations, and models retrained or fine-tuned on MisLocus, alongside four intensity and cell-count baselines. We assess representations along three complementary axes: detecting variant-induced mislocalizations, testing agreement between mislocalization scores and clinical pathogenicity, and organizing reference proteins by annotated subcellular localization. We find that no single representation dominates all evaluation axes. When a supervised classifier is trained for each reference--variant pair, all image representations achieve similar agreement with expert visual mislocalization annotations and clinical variant classifications. However, when evaluated directly in embedding space without classifier training (via nearest-neighbor retrieval), representations diverge sharply: a SubCell model fine-tuned on MisLocus best aligns with expert and clinical labels and best organizes proteins by subcellular localization. MisLocus establishes a controlled and reproducible framework for benchmarking how well single-cell microscopy representations detect protein mislocalization.

\end{abstract}

\section{Introduction}
\label{sec:intro}

The location of a protein within the cell is typically critical for proper cellular function: it determines its immediate environment, the interaction partners it can access, and the processes it can influence~\citep{Sigaeva2026_41709002}. Genetic variants (``alleles'') in the protein-coding regions of genes (``coding variants'') can change the native spatial distribution of the original protein, producing a directly observable mislocalization phenotype. Such mislocalization has been reported across cancer~\citep{Wang2014_24709009}, neurodegeneration~\citep{Suk2020TDP43Mislocalization}, autoimmunity~\citep{Bawadekar2015IFI16,Gugliesi2013IFI16}, and inherited disorders, including dilated cardiomyopathy and cystic fibrosis~\citep{dornan_lost_2024,Kartner1992CFTR,Kornienko2023RBM20,Lacoste2024_39353438}. Several approved drugs act by reversing protein mislocalization, motivating systematic efforts to discover more~\citep{Hung2011_22010196,Wang2014_24709009,VanGoor2011CFTR}.

\begin{figure}[t]
    \centering
    \includegraphics[width=1.0\textwidth, trim={0 4.5cm 0 2.5cm}, clip]{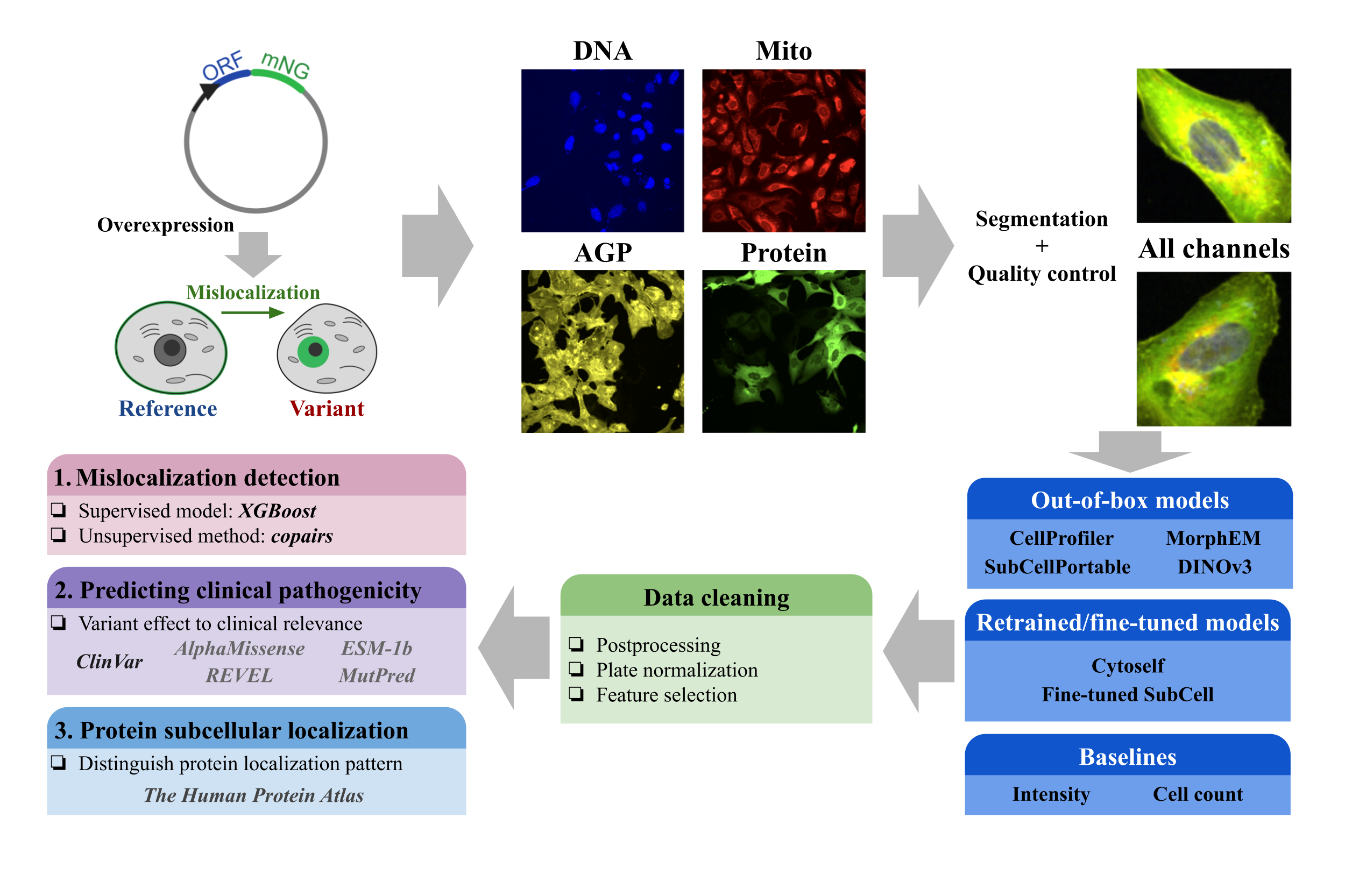}
    \caption{\textbf{Overview of the MisLocus benchmark for detecting variant-induced protein mislocalization from multi-channel cell images.} MisLocus comprises mNeonGreen-tagged reference or variant proteins imaged in four fluorescence channels (shown as illustrative single-channel fields of view): the GFP protein channel and three cellular-context channels---nuclear DNA, mitochondria (Mito), and actin/Golgi/plasma membrane (AGP). After segmentation and quality control, high-quality single-cell image crops containing all channels are passed to image-representation models spanning out-of-the-box representations and retrained or fine-tuned deep learning models. Extracted image features pass through a standardized data-cleaning pipeline covering postprocessing, plate normalization, and feature selection. Resulting representations are evaluated on three tasks: mislocalization detection with supervised XGBoost classifiers and unsupervised copairs retrieval, agreement with ClinVar classifications and sequence-based variant-effect predictors, and retrieval of reference proteins by Human Protein Atlas (HPA) localization annotations.}
    \label{fig:overview}
\end{figure}

Microscopy imaging makes mislocalization phenotypes measurable at scale by fluorescently labeling the protein to capture shifts in the subcellular distribution of a variant protein relative to its healthy (``reference'') counterpart. Recent studies show that mislocalization occurs often in disease: for example, \citet{Lacoste2024_39353438} profiled 3,448 genetic variants across 1,269 proteins and reported mislocalization in 16\% of pathogenic (disease-causing) variants. Existing image analyses rely on manual observation or handcrafted cell-morphology profiles, using profile distances or supervised classifiers trained to distinguish each variant protein from its reference~\citep{Lacoste2024_39353438,Pendyala2025_biorxiv,Tejura2026_biorxiv}. Meanwhile, microscopy image analysis has moved toward learned representations, including self-supervised encoders and foundation models that embed spatial and morphological structure at scale~\citep{Agrawal2026_iclr,Gupta2025_biorxiv,Kobayashi2022_35879608}. However, these models have mainly been evaluated on categorizing healthy protein localizations or general morphological profiling tasks, leaving unresolved whether they better capture variant-induced localization changes than handcrafted features.

Variant-induced mislocalization poses a distinct representation-learning problem from protein localization. Categorizing the absolute location of a protein---for example, in the nucleus, cytoplasm, or membrane---is typically easier than detecting a subtle shift between a variant protein and its paired reference, which often share highly similar localizations. Crucially, because each cell expresses either the reference or the variant protein, we never observe paired images of the same cell; instead, mislocalization must be detected as a distribution shift between two separate single-cell populations. Separating subtle population-level localization shifts from natural cell-to-cell heterogeneity (variation in cell morphology, cell cycle, or expression level) and technical confounders such as well-position effects (systematic biases tied to a cell's position on a multi-well imaging plate) is therefore inherently challenging. Evaluating how well an image representation detects protein mislocalization thus requires paired reference--variant imaging, replication across wells, plates, and batches, and standardized tasks that separate localization shifts from technical variation.

Existing resources do not jointly satisfy these requirements. Large-scale variant-imaging studies demonstrate the relevance of mislocalization, but lack the controlled-benchmark structure needed to compare alternative image representations~\citep{Lacoste2024_39353438}. Reference-localization resources such as OpenCell~\citep{cho_opencell_2021} and the Human Protein Atlas (HPA)~\citep{Thul2017CellAtlas,Uhlen2015HumanProteinAtlas} support localization modeling but lack images for genetic variants. General evaluations of learned microscopy representations assess localization or transfer across imaging settings, but do not directly test whether embeddings capture variant-induced spatial changes~\citep{Agrawal2026_iclr,Gupta2025_biorxiv,Kobayashi2022_35879608,Moutakanni2025CellDINO}.

We introduce \textbf{MisLocus}, a controlled single-cell imaging benchmark for variant-induced protein mislocalization derived from the public VarChAMP image collection~\citep{Tejura2026_biorxiv}. Beyond the upstream image acquisition, we contribute quality-controlled single-cell crops, precomputed image representations, curated clinical and localization annotations, replicate-aware splits, and a standardized evaluation harness. MisLocus contains 3,332,309 high-quality single-cell images across protein and morphology channels, including 3,002,837 images from the biological cohort of 250 reference proteins and 1,291 protein variants after excluding proteins used as assay controls. Its paired reference--variant design and replicated measurements enable standardized evaluation of image representations along three complementary axes: detecting reference--variant localization shifts, testing mislocalization phenotype as an indicator of clinical pathogenicity, and preserving annotated reference-localization structure (Figure~\ref{fig:overview}).

Within this framework, we benchmark 19 feature sets spanning five representation families: handcrafted CellProfiler descriptors~\citep{Stirling2021_34507520}; Cytoself, a vector-quantized variational autoencoder (VQ-VAE) trained from scratch on MisLocus~\citep{Kobayashi2022_35879608}; SubCell, a microscopy Vision Transformer (ViT) evaluated under both frozen and MisLocus fine-tuned regimes~\citep{Gupta2025_biorxiv}; MorphEM, a frozen channel-agnostic ViT pretrained on heterogeneous multi-study microscopy data~\citep{Agrawal2026_iclr}; and DINOv3, a frozen general-purpose self-supervised ViT pretrained on natural images~\citep{simeoni2025dinov3}. Alongside these models, we evaluate four baselines based solely on fluorescence intensity or cell count to test whether representations capture subcellular localization shifts beyond changes in protein abundance, staining intensity, or cell density (Figure~\ref{fig:overview}).

MisLocus shows that the three evaluation axes are related but distinct. Imaging phenotype scores correlate across representations, indicating a shared mislocalization signal, yet different methods emphasize different aspects of this phenotype. CellProfiler relies heavily on intensity measurements that can entangle protein abundance, imaging artifacts, and true localization changes, while remaining directly interpretable. Per-variant supervised classifiers yield similar visual and clinical agreement for CellProfiler and learned representations; directly in embedding space, however, learned representations separate variants much better. A SubCell model fine-tuned on MisLocus best captures variant shifts and reference-protein localization, whereas frozen pretrained encoders perform comparably to protein-channel CellProfiler on reference localization. Together, these results establish MisLocus as a benchmark for separating subtle variant-induced localization shifts from experimental confounders and developing paired distribution-shift methods for single-cell imaging.

\section{Related Work and Background}
\label{sec:background}

\textbf{Image representations for protein localization.}
Early large-scale efforts to map protein localization relied on expert visual inspection or manually defined compartment categories, which assign proteins to coarse classes effectively but are poorly suited for detecting subtle or heterogeneous spatial shifts across single cells. Modern image representations instead learn features directly from microscopy images, reducing dependence on manual annotations and enabling fine-grained comparisons between cellular states.

Existing representations for protein localization fall broadly into two families.
\emph{Protein-localization-specific models} are trained to capture the spatial distribution of tagged proteins: Cytoself learns self-supervised representations using a VQ-VAE architecture and a protein-identity pretext task~\citep{Kobayashi2022_35879608}, whereas SubCell trains Vision Transformers on HPA images using the protein channel alongside DNA, microtubule, and endoplasmic-reticulum channels~\citep{Gupta2025_biorxiv}.
\emph{General-purpose microscopy representations} aim to capture broadly transferable cellular morphology across assays, staining panels, and biological tasks. CellProfiler extracts handcrafted, interpretable per-cell measurements of intensity, texture, shape, and spatial organization and remains a strong baseline for image-based profiling experiments such as Cell Painting~\citep{Bray2016_27560178,Chandrasekaran2024_38594452,Stirling2021_34507520}. By contrast, channel-agnostic foundation models such as MorphEM are pretrained on heterogeneous microscopy collections to support diverse biological tasks~\citep{Agrawal2026_iclr}.

These methods offer complementary views of cellular images: handcrafted measurements are interpretable, protein-localization encoders specialize in subcellular spatial patterns, and foundation models target broader transfer across imaging tasks. All have been evaluated on classifying or retrieving reference-protein localization~\citep{Gupta2025_biorxiv,Isselmann2026SSLProteinLocalization,Kobayashi2022_35879608}, but their ability to detect a variant-induced localization shift between two cell populations remains untested.

\textbf{Variant-induced mislocalization as a representation benchmark.}
Prior variant-imaging studies quantified mislocalization through manual inspection, CellProfiler features, and per-variant supervised classifiers~\citep{Lacoste2024_39353438,Pendyala2025_biorxiv,Tejura2026_biorxiv}, without comparing alternative representation-learning strategies. Benchmarking this task is harder than classifying reference-protein localization because the shift between a variant and its paired reference is often subtle, and many reference proteins do not fit neatly into predefined compartment categories. MisLocus addresses this gap by evaluating diverse representations on paired reference--variant populations while explicitly separating localization changes from well-position, plate, and batch variation.

\section{MisLocus Dataset and Evaluation}
\label{sec:dataset}

MisLocus is derived from six U2OS imaging batches in the public VarChAMP collection (\texttt{cpg0020-varchamp}; \citealp{Tejura2026_biorxiv}). In the source assay, cells overexpressed an mNeonGreen-tagged reference or variant protein and were imaged using an adapted multiplexed Cell Painting protocol across four fluorescence channels: the tagged protein (GFP), nuclear DNA, actin/Golgi/plasma-membrane structure (AGP), and mitochondria (Mito). While the underlying image acquisition and CellProfiler measurements come from the upstream release, we contribute the quality-controlled (QC) crop cohort, precomputed embeddings, curated annotations, replicate-aware splits, and evaluation harness that make the collection benchmark-ready. All released data products are keyed to a single quality-controlled single-cell manifest; because representation-specific preprocessing can drop a small number of ineligible rows, each result reports its evaluable comparison set rather than assuming identical denominators across methods.

\subsection{Dataset overview}
\label{sec:dataset:overview}

The benchmark uses six imaging batches organized as three biological-replicate batch pairs, each screened twice under identical platemap designs and experimental setups. Each batch contains arrayed 384-well plates in which each well expresses a single reference or variant protein. The data follow a five-level hierarchy: batch $\rightarrow$ plate $\rightarrow$ well $\rightarrow$ imaging site (field of view) $\rightarrow$ single cell, with metadata linking every layer to the reference or variant identity in each well.

We index QC-passed single-cell crops and provide identifiers to join each representation's profiles. Crops retain raw pixel intensities and consist of one four-channel crop per retained cell, centered on the segmented nucleus. This design gives every representation the same starting cohort and quality-control decisions while permitting representation-specific preprocessing (following each method's documentation) and row filtering. The full manifest contains 3,332,309 QC-passed cells. Appendix~\ref{app:dataset_preprocessing} details single-cell quality-control thresholds, crop extraction rules, and batch-level counts.

\subsection{Benchmark structure}
\label{sec:dataset:alleles}

MisLocus is organized around paired reference proteins and their variants. Across the designed platemaps, the original VarChAMP dataset covers 1,623 tested proteins (excluding proteins used as experimental controls), including 281 reference proteins and 1,342 variants across 310 genes (some variants lack a paired reference protein and vice versa because their partner was dropped due to sequence truncation or sample contamination; these cells remain useful for representation learning but are excluded from paired mislocalization evaluation). After imaging and single-cell quality control, the released crop manifest retains 1,541 tested proteins, including 250 reference proteins and 1,291 variants across 282 genes. Of these, 125 reference proteins retain at least one variant, yielding 1,055 reference--variant pairs for mislocalization analysis (Appendix Table~\ref{tab:allele_inventory}).

\subsection{Replicate structure and benchmark splits}
\label{sec:dataset:splits}

MisLocus is designed to separate biological signal from technical variation. Each unique platemap is replicated across physical plates, denoted by technical replicates T1--T4. These technical replicates contain the same proteins in the same well positions but undergo independent physical preparation, staining, and imaging. Each imaging plate includes five to six control alleles---four or five reference proteins and one variant protein---screened across three to four well positions (all six alleles across four wells in B13--B16; five alleles omitting reference ALK across three to four wells in B7--B8) to assess well-position effects and technical variation.

For representation models trained on MisLocus images, we use a deterministic technical-replicate split: T1 and T2 for training, T3 for validation, and T4 for testing. This split keeps the same protein identities across splits while ensuring that cells from the same physical plate never appear in both training and test sets, so held-out performance measures robustness to technical replicate variation rather than generalization to unseen protein identities. Benchmark evaluation uses fixed folds derived from the same manifest and replicate structure. Representations that do not require retraining or fine-tuning, such as CellProfiler profiles or frozen pretrained image encoders, are evaluated on the same downstream cells, controls, and aggregation rules (Appendix~\ref{app:evaluation:variant}). Because fine-tuned SubCell and Cytoself are trained with reference and variant labels on T1--T2, we separately test generalization to unseen proteins by retraining these models with all cells of 24 genes (162 variants) withheld and comparing them on those genes with models trained on all genes (Appendix~\ref{app:validation:heldout_genes}). Appendix~\ref{app:representations:training_split} describes the training and validation split.

\subsection{Clinical and computational variant annotation}
\label{sec:dataset:clinvar}

We used clinical classifications from ClinVar~\citep{Landrum2018ClinVar} and variant-effect predictions from dbNSFP v5.0a~\citep{Liu2011dbNSFP,Liu2020dbNSFP}. The clinical classifications used for evaluation agree with the January 2025 ClinVar release. ClinVar provides clinician- and expert-submitted assertions of clinical significance for human genetic variants; we aggregated these assertions into binary pathogenicity labels by merging pathogenic and likely pathogenic variants into the pathogenic category, and benign and likely benign variants into the benign category. To complement clinically curated labels with model-based functional priors, we extracted per-variant scores from four widely used computational variant-effect predictors via dbNSFP: AlphaMissense~\citep{Cheng2023AlphaMissense}, REVEL~\citep{Ioannidis2016REVEL}, MutPred~\citep{Li2009MutPred}, and ESM-1b~\citep{Brandes2023ESM1b}. We compared imaging-derived phenotype scores with binary labels derived from these predictions (Appendix~\ref{app:evaluation:clinical}).

\subsection{Evaluation tasks}
\label{sec:dataset:evaluation}

MisLocus evaluates image representations along three complementary axes: \textbf{(1) reference--variant mislocalization detection}, testing whether variant proteins separate from their paired references; \textbf{(2) clinical agreement}, testing whether per-variant scores track ClinVar annotations and sequence-based variant-effect predictors; and \textbf{(3) reference-localization structure}, testing whether reference proteins organize by annotated subcellular localization. Performance on these axes can diverge because they probe different biological tasks and use overlapping but non-identical subsets of the shared single-cell manifest. Appendices~\ref{app:representations} and~\ref{app:evaluation_protocols} detail model settings, control-null construction, and per-task cell selection.

\paragraph{(1) Reference--variant mislocalization detection.} The inventory contains 1,055 potential paired reference--variant comparisons. After task-specific availability and classifier-quality filters, we retain all variants with an eligible score---980 for supervised XGBoost and 993 for unsupervised retrieval---shared by all representations. We score each evaluable pair under two paradigms. In the \textit{supervised} setting, we train a separate XGBoost classifier for each reference--variant pair to distinguish single cells expressing the variant protein from cells expressing the paired reference protein, using held-out AUROC as the imaging phenotype score. In the \textit{unsupervised} setting, we score each pair using the copairs normalized mean average precision (\texttt{mAP\_norm}, referred to as unsupervised phenotypic activity, PA)~\citep{Kalinin2025Copairs}. Each query is the median feature vector of variant cells at one T4 imaging site. We rank site profiles by cosine similarity and measure whether profiles of the same variant on other plates rank above paired reference profiles on T4 (with 0 corresponding to random retrieval and 1 to perfect separation). For hit-rate analyses, both scores are compared with the batch-, representation-, and channel-matched control-null distribution using a \v{S}id\'ak-corrected per-batch threshold (Appendix~\ref{app:evaluation:variant}); unsupervised hits must additionally pass Benjamini--Hochberg (BH)-corrected significance testing of \texttt{mAP\_norm}. To anchor these continuous imaging phenotype scores against human visual judgment, we evaluate threshold-free ranking (AUROC and average precision) against published expert mislocalization annotations for overlapping variants~\citep{Lacoste2024_39353438} (Appendix~\ref{app:validation:expert}) and against blinded visual scoring by three independent image analysts on the held-out genes (Appendix~\ref{app:validation:blinded_scoring}). Appendix~\ref{app:evaluation:variant} details eligibility filters, null construction, replicate aggregation, and hit calling.

\paragraph{(2) Clinical agreement.} This axis evaluates whether per-variant mislocalization scores track clinical annotations in ClinVar~\citep{Landrum2018ClinVar} and sequence-based variant-effect predictors. Higher imaging phenotype scores should correspond more often to variants annotated or predicted as pathogenic (disease-causing) than benign (harmless). Disagreement on variants with strong imaging phenotypes points to inconsequential localization changes, false negatives in sequence-only models, or potentially inaccurate annotations in ClinVar.

\paragraph{(3) Reference-localization structure.} This axis evaluates whether a representation organizes reference proteins by annotated subcellular localization. Computed strictly on held-out T4 reference cells pooled across batches and aggregated to one consensus profile per protein, it uses HPA~\citep{Thul2017CellAtlas} location annotations as coarse compartment labels: proteins sharing a location label should lie closer in feature space than proteins that do not. We use unsupervised retrieval rather than a supervised HPA-label classifier because location annotations are sparse and multi-label per protein, leaving too few clean per-class examples to train per-location classifiers.

\section{Results}
\label{sec:results}

We evaluated image representations along the three complementary axes described in Section~\ref{sec:dataset:evaluation}. We use held-out T4 plates for XGBoost testing, retrieval queries, and reference-localization profiles. We average variant scores across eligible batches.

\subsection{Imaging phenotype scores against expert and visual mislocalization annotations}
\label{sec:results:hits}

We first quantified each representation's sensitivity to variant-induced mislocalization using the two complementary per-pair scores introduced in Section~\ref{sec:dataset:evaluation}: held-out XGBoost AUROC (supervised discriminability) and copairs \texttt{mAP\_norm} (unsupervised phenotypic activity, PA, measuring whether variant and reference profiles separate directly by cosine similarity without classifier training), together with control-calibrated hit calls (Appendix~\ref{app:evaluation:variant}).
To validate these scores against visual annotations, we first compared them with the expert mislocalization calls from \citet{Lacoste2024_39353438} across the 64 overlapping variants (9 mislocalized, 55 unchanged). Under XGBoost, every image representation detects 8--9 of the 9 mislocalized variants (Appendix Table~\ref{tab:supp_hit_rules}) and clearly separates them from unchanged variants (AUROC 0.83--0.92, average precision 0.38--0.73 vs.\ a mislocalization prevalence of 0.14; Table~\ref{tab:xgb_hit_rates_t4_gfp}), whereas the cell-count baseline fails to separate them (AUROC 0.51). Hit-call precision against these manual calls is modest (0.22--0.33 under XGBoost; Table~\ref{tab:xgb_hit_rates_t4_gfp}), as human visual inspection primarily captures overt compartment switches and can miss subtler partial redistributions that quantitative single-cell models detect across replicates. To expand this visual benchmark, three blinded image analysts independently scored paired reference and variant images for all 162 variants across 24 held-out genes: all learned representations strongly separate the visually confirmed mislocalizations from unchanged variants (AUROC 0.91--0.94 under XGBoost and 0.88--0.95 under PA), whereas the all-channel and non-protein intensity baselines remain near chance (0.37--0.56; Appendix Table~\ref{tab:val_heldout_profile}).

\begin{table*}[t]
\centering
\tiny
\caption{\textbf{Detection results across representation settings.} \emph{Expert AUROC / AP}: AUROC (gene-clustered bootstrap 95\% CI) and average precision (AP) against the mislocalization calls of \citet{Lacoste2024_39353438}. In this set, the prevalence of expert-annotated mislocalization is 0.14. \emph{Prec.}: precision of calibrated hit calls against the same expert calls. \emph{Score}: gene-balanced mean XGBoost AUROC or unsupervised phenotypic activity (PA) \texttt{mAP\_norm} with gene-bootstrap 95\% CI (980 XGBoost, 993 PA variants). \emph{Hits (ctrl)}: calibrated \v{S}id\'ak hit rate and control hit rate, in \%. Abbreviations: SC, SubCell; ft, fine-tuned; ViT, Vision Transformer; MAE, masked autoencoder; 2ch, 3ch, 4ch: SubCell on DNA and GFP, on AGP, DNA, and GFP, or on all four channels (SC ft without a channel count uses four); n/m: not meaningful (retrieval on a single feature); --: no PA score.}
\label{tab:xgb_hit_rates_t4_gfp}
\adjustbox{max width=\textwidth}{%
\begingroup%
\setlength{\tabcolsep}{2pt}%
\begin{tabular*}{\textwidth}{@{\extracolsep{\fill}}lllllllllll@{}}
\toprule
 & \multicolumn{5}{c}{Supervised (XGBoost)} & \multicolumn{5}{c}{Unsupervised retrieval (PA)} \\
\cmidrule(lr){2-6}\cmidrule(lr){7-11}
Setting & Expert AUROC & Expert AP & Prec. & Score & Hits (ctrl) & Expert AUROC & Expert AP & Prec. & Score & Hits (ctrl) \\
\midrule
\multicolumn{11}{l}{\textit{Adapted (trained or fine-tuned on MisLocus images)}} \\
SC ft/ViT & 0.90 [0.80, 0.97] & 0.62 & 0.27 & 0.808 [0.789, 0.829] & 33 (4.2) & 0.88 [0.76, 1.00] & 0.63 & 0.31 & 0.398 [0.344, 0.454] & 29 (6.1) \\
SC ft/MAE & 0.90 [0.83, 1.00] & 0.64 & 0.26 & 0.799 [0.780, 0.821] & 37 (4.2) & 0.86 [0.72, 1.00] & 0.63 & 0.31 & 0.394 [0.341, 0.448] & 31 (6.1) \\
SC ft 3ch/ViT & 0.91 [0.81, 1.00] & 0.66 & 0.28 & 0.772 [0.751, 0.794] & 27 (4.2) & 0.85 [0.69, 1.00] & 0.59 & 0.26 & 0.366 [0.314, 0.420] & 27 (6.1) \\
SC ft 2ch/ViT & 0.92 [0.82, 1.00] & 0.73 & 0.24 & 0.752 [0.732, 0.775] & 38 (4.2) & 0.86 [0.70, 1.00] & 0.52 & 0.27 & 0.401 [0.349, 0.454] & 34 (6.8) \\
SC ft 3ch/MAE & 0.90 [0.79, 1.00] & 0.63 & 0.28 & 0.767 [0.746, 0.791] & 26 (4.2) & 0.85 [0.67, 1.00] & 0.62 & 0.29 & 0.374 [0.321, 0.428] & 28 (6.1) \\
SC ft 2ch/MAE & 0.91 [0.79, 1.00] & 0.66 & 0.23 & 0.757 [0.736, 0.780] & 40 (4.2) & 0.85 [0.66, 1.00] & 0.59 & 0.28 & 0.402 [0.352, 0.454] & 34 (6.1) \\
Cytoself & 0.83 [0.69, 0.98] & 0.38 & 0.26 & 0.695 [0.675, 0.717] & 43 (4.2) & 0.73 [0.57, 1.00] & 0.37 & 0.29 & 0.199 [0.163, 0.238] & 16 (4.5) \\
\midrule
\multicolumn{11}{l}{\textit{Frozen (pretrained or engineered, no MisLocus training)}} \\
SC frozen 4ch/ViT & 0.91 [0.82, 0.98] & 0.64 & 0.32 & 0.784 [0.765, 0.806] & 27 (4.2) & 0.85 [0.69, 1.00] & 0.58 & 0.29 & 0.352 [0.304, 0.400] & 28 (6.8) \\
SC frozen 4ch/MAE & 0.91 [0.81, 1.00] & 0.65 & 0.33 & 0.770 [0.750, 0.792] & 25 (4.2) & 0.86 [0.71, 1.00] & 0.58 & 0.26 & 0.344 [0.296, 0.398] & 27 (6.8) \\
SC frozen 3ch/MAE & 0.91 [0.81, 0.98] & 0.61 & 0.31 & 0.742 [0.721, 0.765] & 23 (4.2) & 0.85 [0.71, 1.00] & 0.55 & 0.32 & 0.340 [0.292, 0.393] & 30 (6.8) \\
SC frozen 3ch/ViT & 0.91 [0.81, 1.00] & 0.66 & 0.33 & 0.743 [0.723, 0.765] & 19 (4.2) & 0.84 [0.69, 1.00] & 0.52 & 0.29 & 0.317 [0.273, 0.365] & 29 (6.8) \\
SC frozen 2ch/ViT & 0.91 [0.81, 1.00] & 0.65 & 0.28 & 0.728 [0.708, 0.751] & 35 (4.2) & 0.83 [0.65, 1.00] & 0.49 & 0.24 & 0.353 [0.309, 0.402] & 34 (6.8) \\
SC frozen 2ch/MAE & 0.91 [0.79, 0.99] & 0.62 & 0.25 & 0.736 [0.715, 0.758] & 37 (4.2) & 0.85 [0.70, 1.00] & 0.54 & 0.28 & 0.367 [0.320, 0.418] & 31 (6.8) \\
MorphEM ALL & 0.89 [0.77, 1.00] & 0.61 & 0.32 & 0.762 [0.743, 0.784] & 19 (4.2) & 0.79 [0.68, 0.97] & 0.47 & 0.45 & 0.255 [0.216, 0.296] & 15 (7.6) \\
MorphEM GFP & 0.89 [0.77, 1.00] & 0.60 & 0.25 & 0.728 [0.708, 0.752] & 37 (4.2) & 0.85 [0.68, 1.00] & 0.57 & 0.25 & 0.359 [0.309, 0.409] & 27 (7.6) \\
DINOv3 ViT-S ALL & 0.85 [0.69, 1.00] & 0.62 & 0.27 & 0.756 [0.736, 0.778] & 25 (4.2) & 0.72 [0.61, 0.96] & 0.34 & 0.38 & 0.268 [0.225, 0.312] & 14 (5.3) \\
DINOv3 ViT-S GFP & 0.87 [0.72, 0.99] & 0.59 & 0.23 & 0.728 [0.707, 0.752] & 41 (4.2) & 0.79 [0.62, 1.00] & 0.48 & 0.25 & 0.357 [0.312, 0.407] & 26 (6.1) \\
CellProfiler ALL & 0.87 [0.76, 0.98] & 0.56 & 0.22 & 0.768 [0.745, 0.792] & 37 (3.6) & 0.74 [0.63, 0.86] & 0.41 & 1.00 & 0.076 [0.059, 0.095] & 3 (3.8) \\
CellProfiler GFP & 0.86 [0.71, 0.98] & 0.55 & 0.33 & 0.785 [0.763, 0.810] & 22 (4.2) & 0.81 [0.66, 0.96] & 0.45 & 0.50 & 0.106 [0.084, 0.128] & 4 (3.8) \\
\midrule
\multicolumn{11}{l}{\textit{Trivial baselines}} \\
Intensity GFP & 0.79 [0.66, 0.92] & 0.32 & 0.35 & 0.627 [0.609, 0.645] & 27 (3.6) & n/m & n/m & n/m & n/m & n/m \\
Intensity ALL & 0.73 [0.57, 0.96] & 0.30 & 0.23 & 0.697 [0.678, 0.717] & 23 (3.6) & 0.56 [0.16, 0.95] & 0.25 & 0.25 & 0.210 [0.174, 0.246] & 35 (7.6) \\
Intensity context & 0.37 [0.26, 0.62] & 0.12 & 0.00 & 0.621 [0.603, 0.639] & 26 (4.2) & 0.41 [0.06, 0.93] & 0.15 & 0.00 & 0.172 [0.139, 0.207] & 26 (6.1) \\
Cell count (site) & 0.51 [0.39, 0.88] & 0.16 & 0.17 & 0.566 [0.546, 0.587] & 8 (3.6) & -- & -- & -- & -- & -- \\
\bottomrule
\end{tabular*}%
\endgroup

}
\end{table*}

Under supervised XGBoost evaluation, four-channel fine-tuned SubCell achieves the highest gene-balanced AUROC (0.808 for ViT and 0.799 for masked autoencoder, MAE), followed closely by CellProfiler-GFP (0.785; Table~\ref{tab:xgb_hit_rates_t4_gfp}). In contrast, moving from continuous AUROC scores to thresholded, control-calibrated hit rates produces a sharply different ranking: Cytoself calls the most hits (43.1\%) despite the lowest mean AUROC among image representations (0.695), and simple intensity-only baselines flag 23--27\% of variants. Because thresholded hit rates depend heavily on each representation's control-null distribution, we report hit counts for screening reference only and rely on continuous scores to compare representations (Appendix~\ref{app:supp_results:hit_calls}). Continuous AUROC scores correlate strongly across representations (Appendix Figure~\ref{fig:correlation_heatmap_appendix}), whereas calibrated hit rates diverge after control-null thresholding. For CellProfiler, XGBoost feature-importance analysis further shows that high control-null AUROC is driven largely by GFP intensity and cross-channel correlation features, indicating that some supervised CellProfiler signal aligns with technical intensity variation rather than localization-specific morphology (Appendix Figure~\ref{fig:null_classifier_shap}; Appendix~\ref{app:supp_results:null_intensity}). Consistent with this finding, removing all intensity features reduces CellProfiler-ALL's supervised hit rate from 37.4\% to 27.2\% (Appendix Table~\ref{tab:val_intensity_controls}); moreover, the additional hits gained by including non-protein channels rely primarily on DNA and non-GFP intensity features and capture none of the expert-annotated mislocalizations (Appendix~\ref{app:validation:channels}).

The unsupervised \texttt{mAP\_norm} results show a clearer advantage for learned embeddings. Two- and four-channel fine-tuned SubCell models achieve the highest gene-balanced \texttt{mAP\_norm} (0.394--0.402; Table~\ref{tab:xgb_hit_rates_t4_gfp} and Appendix Table~\ref{tab:supp_hits_detail}), with unsupervised hit rates of 27--34\% across SubCell configurations. Protein-channel MorphEM (0.359) and DINOv3 ViT-S (0.357) remain competitive, whereas Cytoself drops to 0.199 and CellProfiler performs poorly (0.076--0.106, with only 3--4\% hits). This supervised--unsupervised asymmetry suggests that CellProfiler contains discriminative variant information that XGBoost can extract, but that this signal is poorly aligned with cosine similarity across the full CellProfiler feature set used by \texttt{mAP\_norm}.

Consistent with this interpretation, restricting CellProfiler-GFP to its top 10--50 features, ranked by XGBoost classifiers trained on the T1--T3 plates of the same variants, raises its held-out gene-balanced \texttt{mAP\_norm} from 0.106 to 0.30--0.31, above all random feature subsets of the same size (Appendix Figure~\ref{fig:supp_axis5_topk}). Thus, the weak unsupervised CellProfiler result does not imply an absence of variant-relevant information; rather, nuisance dimensions dilute this signal in the full engineered feature space. By contrast, SubCell embeddings, and to a lesser extent MorphEM-GFP, separate variant-induced phenotypes directly under cosine similarity, enabling stronger retrieval without per-variant classifier training.

\subsection{Imaging phenotype scores separate pathogenic from benign variants}
\label{sec:results:clinvar}

\textbf{ClinVar.} We next tested whether imaging phenotypes align with clinical variant annotations from ClinVar. Pathogenic variants show higher imaging phenotype scores than benign variants for every image representation under XGBoost, and the difference persists within genes (within-gene ClinVar AUROC 0.67--0.76, $p_\text{BH} \le 0.003$; Table~\ref{tab:predictors}, Appendix Tables~\ref{tab:predictors_pa} and~\ref{tab:supp_hits_detail}, and Appendix Figure~\ref{fig:pb_split}). Under PA, pair-weighted within-gene agreement holds for SubCell, Cytoself, and the protein-channel MorphEM and DINOv3 settings, but not for their all-channel versions, CellProfiler, or the trivial baselines. CellProfiler again shows a supervised--unsupervised asymmetry: pathogenic and benign variants separate under XGBoost, indicating clinically relevant signal in engineered features, but barely separate under unsupervised retrieval (AUROC 0.53--0.59; Appendix Table~\ref{tab:predictors_pa}).

\begin{table*}[t]
\centering
\scriptsize
\caption{\textbf{Agreement between imaging phenotype scores and ClinVar and four sequence-based variant-effect predictors.} Within-gene AUROC of supervised XGBoost scores against ClinVar pathogenic vs.\ benign labels and each predictor's binarized labels across all available variants, with labels permuted within genes and Benjamini--Hochberg (BH) correction across all settings, plus the mean over the four predictors. Unsupervised phenotypic activity (PA) scores are reported in Appendix Table~\ref{tab:predictors_pa}.}
\label{tab:predictors}
\adjustbox{max width=\textwidth}{\begingroup
\setlength{\tabcolsep}{3pt}
\begin{tabular}{l|rr|rr|rr|rr|rr|r}
\toprule
 & \multicolumn{2}{c|}{ClinVar} & \multicolumn{2}{c|}{AlphaMissense} & \multicolumn{2}{c|}{ESM-1b} & \multicolumn{2}{c|}{REVEL} & \multicolumn{2}{c|}{MutPred} & Mean \\
\cmidrule(lr){2-3} \cmidrule(lr){4-5} \cmidrule(lr){6-7} \cmidrule(lr){8-9} \cmidrule(lr){10-11}
Setting & AUROC & $p_\text{BH}$ & AUROC & $p_\text{BH}$ & AUROC & $p_\text{BH}$ & AUROC & $p_\text{BH}$ & AUROC & $p_\text{BH}$ & (4 predictors) \\
\midrule
\multicolumn{12}{l}{\textit{Adapted (trained or fine-tuned on MisLocus images)}} \\
SC ft/ViT & 0.71 & $6.8\times10^{-4}$ & 0.75 & $6.0\times10^{-4}$ & 0.70 & $6.0\times10^{-4}$ & 0.82 & $6.0\times10^{-4}$ & 0.66 & 0.002 & 0.73 \\
SC ft/MAE & 0.71 & $6.8\times10^{-4}$ & 0.75 & $6.0\times10^{-4}$ & 0.69 & $6.0\times10^{-4}$ & 0.80 & $6.0\times10^{-4}$ & 0.66 & 0.002 & 0.73 \\
SC ft 3ch/ViT & 0.75 & $6.8\times10^{-4}$ & 0.77 & $6.0\times10^{-4}$ & 0.70 & $6.0\times10^{-4}$ & 0.81 & $6.0\times10^{-4}$ & 0.66 & 0.002 & 0.73 \\
SC ft 2ch/ViT & 0.76 & $6.8\times10^{-4}$ & 0.75 & $6.0\times10^{-4}$ & 0.70 & $6.0\times10^{-4}$ & 0.81 & $6.0\times10^{-4}$ & 0.69 & 0.002 & 0.74 \\
SC ft 3ch/MAE & 0.76 & $6.8\times10^{-4}$ & 0.76 & $6.0\times10^{-4}$ & 0.71 & $6.0\times10^{-4}$ & 0.82 & $6.0\times10^{-4}$ & 0.67 & 0.002 & 0.74 \\
SC ft 2ch/MAE & 0.75 & $6.8\times10^{-4}$ & 0.74 & $6.0\times10^{-4}$ & 0.70 & $6.0\times10^{-4}$ & 0.79 & $6.0\times10^{-4}$ & 0.69 & 0.002 & 0.73 \\
Cytoself & 0.72 & $6.8\times10^{-4}$ & 0.69 & $6.0\times10^{-4}$ & 0.66 & $6.0\times10^{-4}$ & 0.74 & $6.0\times10^{-4}$ & 0.61 & 0.026 & 0.68 \\
\midrule
\multicolumn{12}{l}{\textit{Frozen (pretrained or engineered, no MisLocus training)}} \\
SC frozen 4ch/ViT & 0.70 & $6.8\times10^{-4}$ & 0.74 & $6.0\times10^{-4}$ & 0.67 & $6.0\times10^{-4}$ & 0.80 & $6.0\times10^{-4}$ & 0.66 & 0.002 & 0.72 \\
SC frozen 4ch/MAE & 0.70 & $6.8\times10^{-4}$ & 0.73 & $6.0\times10^{-4}$ & 0.67 & $6.0\times10^{-4}$ & 0.81 & $6.0\times10^{-4}$ & 0.65 & 0.002 & 0.72 \\
SC frozen 3ch/MAE & 0.75 & $6.8\times10^{-4}$ & 0.76 & $6.0\times10^{-4}$ & 0.69 & $6.0\times10^{-4}$ & 0.79 & $6.0\times10^{-4}$ & 0.66 & 0.002 & 0.73 \\
SC frozen 3ch/ViT & 0.74 & $6.8\times10^{-4}$ & 0.75 & $6.0\times10^{-4}$ & 0.69 & $6.0\times10^{-4}$ & 0.81 & $6.0\times10^{-4}$ & 0.66 & 0.002 & 0.73 \\
SC frozen 2ch/ViT & 0.75 & $6.8\times10^{-4}$ & 0.73 & $6.0\times10^{-4}$ & 0.69 & $6.0\times10^{-4}$ & 0.80 & $6.0\times10^{-4}$ & 0.69 & 0.002 & 0.73 \\
SC frozen 2ch/MAE & 0.75 & $6.8\times10^{-4}$ & 0.73 & $6.0\times10^{-4}$ & 0.68 & $6.0\times10^{-4}$ & 0.79 & $6.0\times10^{-4}$ & 0.69 & 0.002 & 0.72 \\
MorphEM ALL & 0.69 & $6.8\times10^{-4}$ & 0.72 & $6.0\times10^{-4}$ & 0.68 & $6.0\times10^{-4}$ & 0.78 & $6.0\times10^{-4}$ & 0.67 & 0.002 & 0.71 \\
MorphEM GFP & 0.75 & $6.8\times10^{-4}$ & 0.75 & $6.0\times10^{-4}$ & 0.69 & $6.0\times10^{-4}$ & 0.78 & $6.0\times10^{-4}$ & 0.66 & 0.002 & 0.72 \\
DINOv3 ViT-S ALL & 0.67 & 0.002 & 0.72 & $6.0\times10^{-4}$ & 0.67 & $6.0\times10^{-4}$ & 0.77 & $6.0\times10^{-4}$ & 0.66 & 0.002 & 0.71 \\
DINOv3 ViT-S GFP & 0.72 & $6.8\times10^{-4}$ & 0.74 & $6.0\times10^{-4}$ & 0.67 & $6.0\times10^{-4}$ & 0.77 & $6.0\times10^{-4}$ & 0.65 & 0.003 & 0.71 \\
CellProfiler ALL & 0.68 & 0.001 & 0.69 & $6.0\times10^{-4}$ & 0.66 & $6.0\times10^{-4}$ & 0.75 & $6.0\times10^{-4}$ & 0.61 & 0.036 & 0.68 \\
CellProfiler GFP & 0.72 & $6.8\times10^{-4}$ & 0.71 & $6.0\times10^{-4}$ & 0.66 & $6.0\times10^{-4}$ & 0.79 & $6.0\times10^{-4}$ & 0.66 & 0.002 & 0.70 \\
\midrule
\multicolumn{12}{l}{\textit{Trivial baselines}} \\
Intensity GFP & 0.65 & 0.006 & 0.61 & 0.004 & 0.58 & 0.018 & 0.66 & 0.001 & 0.58 & 0.125 & 0.61 \\
Intensity ALL & 0.59 & 0.123 & 0.55 & 0.207 & 0.55 & 0.171 & 0.62 & 0.004 & 0.55 & 0.366 & 0.57 \\
Intensity context & 0.52 & 0.777 & 0.47 & 0.486 & 0.50 & 0.936 & 0.57 & 0.122 & 0.49 & 0.811 & 0.51 \\
Cell count (site) & 0.52 & 0.695 & 0.57 & 0.057 & 0.51 & 0.740 & 0.51 & 0.794 & 0.61 & 0.028 & 0.55 \\
\bottomrule
\end{tabular}
\endgroup
}
\end{table*}

\textbf{Variant-effect predictors.} On the same pathogenic-versus-benign task, we tested binarized predictions from AlphaMissense, ESM-1b, REVEL, and MutPred. Under supervised XGBoost evaluation, every image representation ranks predicted-pathogenic above predicted-benign variants within genes across all four predictors (mean within-gene AUROC 0.68--0.74 across image representations, all $p_\text{BH}<0.05$; Table~\ref{tab:predictors} and Appendix Table~\ref{tab:predictors_pa}), whereas intensity and cell-count baselines remain near chance (0.51--0.61). SubCell achieves the strongest agreement (0.72--0.74) and Cytoself and all-channel CellProfiler the weakest (both 0.68), though all image representations fall within a narrow 0.06 AUROC range (gene-bootstrap 95\% CI 0.05--0.11; Appendix Table~\ref{tab:predictors_pa}).

Under unsupervised \texttt{mAP\_norm} scoring, agreement favors learned embeddings whose cosine distances directly separate variant phenotypes without per-variant classifier training (Appendix Table~\ref{tab:predictors_pa}). SubCell again leads (mean within-gene AUROC 0.65--0.69, significant for all four predictors), followed by MorphEM, DINOv3, and Cytoself (0.62--0.64). CellProfiler drops sharply under unsupervised scoring (0.55--0.57, significant for at most two predictors), widening the spread across image representations to 0.14 (95\% CI 0.07--0.20), roughly twice the XGBoost spread. Together, these results mirror the detection axis: supervised classifiers can recover pathogenicity-relevant signal from several feature spaces, whereas unsupervised retrieval most strongly favors learned embeddings that organize variant-induced phenotypes directly under cosine distance.

\subsection{Reference-protein localization structure}
\label{sec:results:hpa}

On the third evaluation axis, we tested whether each representation organizes held-out T4 reference proteins by curated HPA subcellular localization labels using per-location \texttt{mAP\_norm} (Section~\ref{sec:dataset:evaluation}). Unsupervised retrieval is particularly suited here because HPA labels describe endogenous localization---whereas MisLocus images an overexpression assay that can shift or add compartments---and because multi-label annotations leave too few clean per-class examples for supervised classification.

\begin{figure}[t]
    \centering
    \includegraphics[width=.99\textwidth]{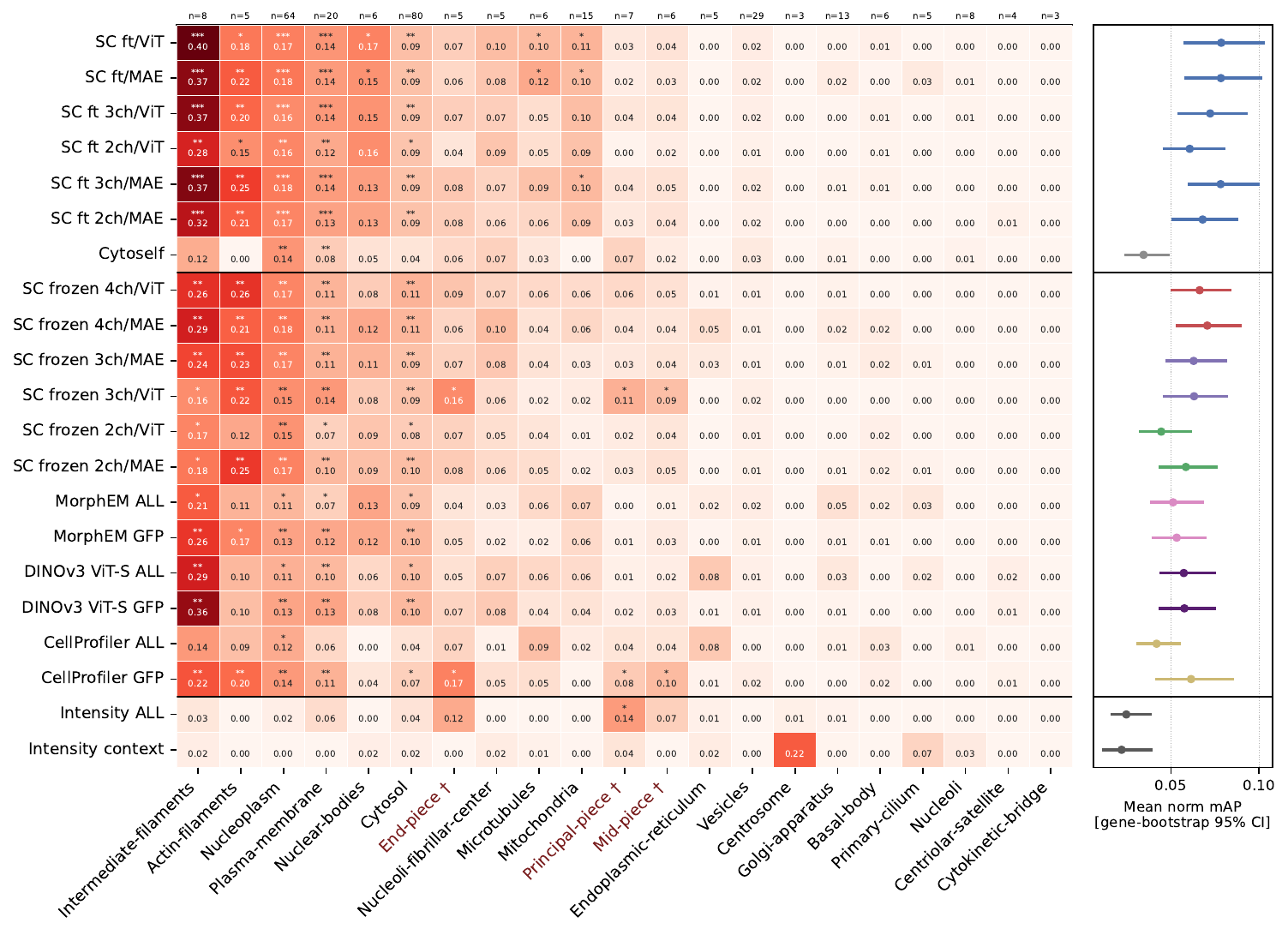}
    \caption{\textbf{Reference-protein similarity by annotated location.} Per-location normalized mAP (\texttt{mAP\_norm}) measures whether each representation places profiles of reference proteins sharing a Human Protein Atlas (HPA) location close together. Rows are representation/channel settings; columns are HPA locations with at least three proteins, sorted by mean signal (counts above columns). Benjamini--Hochberg-corrected significance: ***~\(p<0.001\), **~\(p<0.01\), *~\(p<0.05\). $\dagger$: sperm-tail locations sharing 5--7 genes.}
    \label{fig:axis3_hpa}
\end{figure}

All representation families recover some HPA-consistent structure on held-out T4 reference profiles (Figure~\ref{fig:axis3_hpa}). Four-channel fine-tuned SubCell achieves the strongest overall retrieval (mean \texttt{mAP\_norm} 0.079 [0.057, 0.103], 8/21 locations significant), especially across cytoskeletal, nuclear, and membrane-associated compartments. Frozen SubCell (0.044--0.071 across two to four channels; Appendix Table~\ref{tab:hpa_numbers}), MorphEM (0.051--0.053), and DINOv3 ViT-S (0.057--0.058) perform comparably to protein-channel CellProfiler (0.061 [0.041, 0.086]), whereas Cytoself (0.034) and all-channel CellProfiler (0.042) score lowest. All-channel CellProfiler shows weak overall retrieval, while protein-channel CellProfiler recovers several distinctive localizations (including three sperm-tail labels sharing 5--7 genes; Appendix~\ref{app:supp_results:hpa}). Across representations, broad cytoskeletal and nuclear or plasma-membrane compartments are easiest to retrieve, whereas smaller or more heterogeneous classes with few annotated proteins show weak signal. This orthogonal check confirms that most representations encode coarse localization structure, with fine-tuned SubCell organizing reference proteins most cleanly by subcellular compartment.

\section{Discussion, Limitations, and Conclusion}
\label{sec:discussion}

MisLocus provides a unified benchmark for evaluating image representations across reference--variant mislocalization detection, clinical pathogenicity agreement, and reference-localization structure. Across these axes, per-variant supervised classifiers yield similar agreement with visual and clinical references across all 19 image representations (AUROC within 0.1; Tables~\ref{tab:xgb_hit_rates_t4_gfp} and~\ref{tab:predictors}), whereas direct embedding-space retrieval separates representations sharply, with fine-tuned SubCell leading across tasks. Controlled ablations indicate that these imaging phenotype scores reflect changes in the tagged protein rather than experimental artifacts or allele-label overfitting (Appendix~\ref{app:validation:evidence}): the protein channel carries most of the signal for visual and clinical agreement, and fine-tuned SubCell retains significant within-gene ClinVar agreement after intensity matching. Gene-balanced XGBoost performance in distinguishing variants from their references remains undiminished on 24 unseen genes withheld from representation training (fine-tuned SubCell ViT AUROC 0.796 vs.\ 0.799). Cell-count and non-protein stain intensity baselines perform near chance.

Several limitations define the scope of these conclusions. Available annotations are imperfect proxies for biological ground truth. For visual references, published expert mislocalization calls overlap on only 64 variants (9 strong hits) from a different cell line and tagging assay, while blinded visual ratings on the held-out genes capture only overt compartment changes agreed upon by a majority of three analysts. For external annotations, ClinVar labels are incomplete and clinically biased, sequence-based predictors are not independent experimental labels, and HPA labels describe endogenous localization rather than localization in the MisLocus overexpression assay. Despite these differences, learned representations recover nearly all expert-annotated mislocalizations and the vast majority of blinded visually annotated mislocalizations (recall 0.78--0.93 under XGBoost; Appendix Table~\ref{tab:val_heldout_profile}), demonstrating high sensitivity to clear spatial shifts. Hit-call precision relative to visual annotations is lower because quantitative single-cell comparisons also detect subtler partial redistributions that image analysts cannot score as overt mislocalizations, alongside a calibrated fraction of false positives. In addition, the current benchmark evaluates performance within a single cell line (U2OS), microscope configuration, and overexpression assay; cross-cell-line, cross-instrument, and cross-assay generalization remain future work.

MisLocus is therefore not intended to declare a single universally best representation, but to expose how representations behave under controlled, biologically motivated evaluation tasks. We release the curated cohort, metadata, bundled precomputed feature sets, and evaluation harness so that future representations can be evaluated under the same cell inclusion criteria, replicate structure, control-null calibration, and clinically and biologically relevant tasks. To support future method development, MisLocus defines three standardized evaluation tracks for machine learning (Appendix~\ref{app:benchmark_protocol}): generalization across held-out physical replicate plates, generalization to unseen genes excluded from representation training (162 variants across 24 genes), and confound-controlled evaluation of distribution-shift detection across single-cell populations. Because current methods embed individual cells independently before comparing empirical cell distributions, learning paired population-level representations that directly encode reference--variant shifts while remaining invariant to expression level and technical variation represents an important open challenge. As additional imaging data, variant annotations, and representation models become available, MisLocus can be expanded to better characterize how genetic variation reshapes protein localization in cells.

\subsection*{Reproducibility statement}
The lightweight benchmark package is available at \url{https://github.com/carpenter-shen-lab/mislocus}, the paper reproduction repository is at \url{https://github.com/carpenter-shen-lab/mislocus-paper}, and the versioned dataset bundle is hosted on Hugging Face at \url{https://huggingface.co/datasets/carpenter-shen-lab/MisLocus} (DOI: \url{https://doi.org/10.57967/hf/12509}). The release includes per-batch QC manifests, four-channel single-cell image crops, preprocessed feature matrices for all tested representations, evaluation scores and reports, curated annotations (including majority-of-three blinded visual labels and a script to derive the \citet{Lacoste2024_39353438} expert labels locally from the published supplement), and full evaluation and paper-reproduction code. All released imaging profiles can be joined to the manifest, allowing any new method to compute embeddings for the released crop cohort, write them in the expected schema, and reuse the common downstream aggregation and evaluation pipeline without redefining cells, controls, or training and test splits. Source cell-image TIFFs belong to the public VarChAMP Cell Painting Gallery collection \texttt{cpg0020-varchamp} and are referenced by URI in the released manifests. Representation details are in Appendix~\ref{app:representations}, evaluation protocols and implementation details in Appendix~\ref{app:evaluation_protocols}, and the protocol for evaluating a new representation in Appendix~\ref{app:benchmark_protocol}.

\subsection*{Acknowledgments}

This work was supported by the National Institutes of Health (NIH) through the National Institute of General Medical Sciences (NIGMS; R35GM122547 to AEC) and through the National Human Genome Research Institute (NHGRI) Impact of Genomic Variation on Function (IGVF) Consortium (UM1HG011989 to Marc Vidal). JFH was supported by a postdoctoral scholarship from the Knut and Alice Wallenberg Foundation. CR was supported by funding from the Massachusetts Life Sciences Center (MLSC; Research Infrastructure and Data Science Internship programs).

\bibliographystyle{abbrvnat}
\bibliography{mislocus_refs}

\begin{thebibliography}{36}
\providecommand{\natexlab}[1]{#1}
\providecommand{\url}[1]{\texttt{#1}}
\expandafter\ifx\csname urlstyle\endcsname\relax
  \providecommand{\doi}[1]{doi: #1}\else
  \providecommand{\doi}{doi: \begingroup \urlstyle{rm}\Url}\fi

\bibitem[Agrawal et~al.(2026)Agrawal, Peters, Thompson, Sanian, Pham, Moshkov,
  Kazi, Pillai, Freeman, Kang, Farhi, Fraenkel, Stewart, Paavolainen, Plummer,
  and Caicedo]{Agrawal2026_iclr}
V.~Agrawal, J.~Peters, T.~Thompson, M.~Sanian, C.~Pham, N.~Moshkov, A.~Kazi,
  A.~Pillai, J.~Freeman, B.~Kang, S.~Farhi, E.~Fraenkel, R.~Stewart,
  L.~Paavolainen, B.~Plummer, and J.~Caicedo.
\newblock {CHAMMI-75}: Pre-training multi-channel models with heterogeneous
  microscopy images.
\newblock In C.~Vondrick, B.~Hariharan, C.~Raffel, L.~Pinto, D.~Yang, and
  A.~Faust, editors, \emph{International Conference on Learning
  Representations}, volume 2026, pages 81574--81622, 2026.
\newblock URL
  \url{https://proceedings.iclr.cc/paper_files/paper/2026/file/83eb339ed42297658fa24b5cec939285-Paper-Conference.pdf}.

\bibitem[Bawadekar et~al.(2015)Bawadekar, De~Andrea, Gariglio, and
  Landolfo]{Bawadekar2015IFI16}
M.~Bawadekar, M.~De~Andrea, M.~Gariglio, and S.~Landolfo.
\newblock Mislocalization of the interferon inducible protein {IFI16} by
  environmental insults: {Implications} in autoimmunity.
\newblock \emph{Cytokine \& Growth Factor Reviews}, 26\penalty0 (2):\penalty0
  213--219, April 2015.
\newblock ISSN 13596101.
\newblock \doi{10.1016/j.cytogfr.2014.10.003}.
\newblock URL
  \url{https://linkinghub.elsevier.com/retrieve/pii/S1359610114001312}.

\bibitem[Brandes et~al.(2023)Brandes, Goldman, Wang, Ye, and
  Ntranos]{Brandes2023ESM1b}
N.~Brandes, G.~Goldman, C.~H. Wang, C.~J. Ye, and V.~Ntranos.
\newblock Genome-wide prediction of disease variant effects with a deep protein
  language model.
\newblock \emph{Nature Genetics}, 55\penalty0 (9):\penalty0 1512--1522,
  September 2023.
\newblock ISSN 1061-4036, 1546-1718.
\newblock \doi{10.1038/s41588-023-01465-0}.
\newblock URL \url{https://www.nature.com/articles/s41588-023-01465-0}.

\bibitem[Bray et~al.(2016)Bray, Singh, Han, Davis, Borgeson, Hartland,
  Kost-Alimova, Gustafsdottir, Gibson, and Carpenter]{Bray2016_27560178}
M.-A. Bray, S.~Singh, H.~Han, C.~T. Davis, B.~Borgeson, C.~Hartland,
  M.~Kost-Alimova, S.~M. Gustafsdottir, C.~C. Gibson, and A.~E. Carpenter.
\newblock Cell {Painting}, a high-content image-based assay for morphological
  profiling using multiplexed fluorescent dyes.
\newblock \emph{Nature Protocols}, 11\penalty0 (9):\penalty0 1757--1774,
  September 2016.
\newblock ISSN 1754-2189, 1750-2799.
\newblock \doi{10.1038/nprot.2016.105}.
\newblock URL \url{https://www.nature.com/articles/nprot.2016.105}.

\bibitem[Chandrasekaran et~al.(2024)Chandrasekaran, Cimini, Goodale, Miller,
  Kost-Alimova, Jamali, Doench, Fritchman, Skepner, Melanson, Kalinin, Arevalo,
  Haghighi, Caicedo, Kuhn, Hernandez, Berstler, Shafqat-Abbasi, Root, Swalley,
  Garg, Singh, and Carpenter]{Chandrasekaran2024_38594452}
S.~N. Chandrasekaran, B.~A. Cimini, A.~Goodale, L.~Miller, M.~Kost-Alimova,
  N.~Jamali, J.~G. Doench, B.~Fritchman, A.~Skepner, M.~Melanson, A.~A.
  Kalinin, J.~Arevalo, M.~Haghighi, J.~C. Caicedo, D.~Kuhn, D.~Hernandez,
  J.~Berstler, H.~Shafqat-Abbasi, D.~E. Root, S.~E. Swalley, S.~Garg, S.~Singh,
  and A.~E. Carpenter.
\newblock Three million images and morphological profiles of cells treated with
  matched chemical and genetic perturbations.
\newblock \emph{Nature Methods}, 21\penalty0 (6):\penalty0 1114--1121, June
  2024.
\newblock ISSN 1548-7091, 1548-7105.
\newblock \doi{10.1038/s41592-024-02241-6}.
\newblock URL \url{https://www.nature.com/articles/s41592-024-02241-6}.

\bibitem[Chen and Guestrin(2016)]{Chen2016XGBoost}
T.~Chen and C.~Guestrin.
\newblock {XGBoost}: {A} {Scalable} {Tree} {Boosting} {System}.
\newblock In \emph{Proceedings of the 22nd {ACM} {SIGKDD} {International}
  {Conference} on {Knowledge} {Discovery} and {Data} {Mining}}, pages 785--794,
  San Francisco California USA, August 2016. ACM.
\newblock ISBN 9781450342322.
\newblock \doi{10.1145/2939672.2939785}.
\newblock URL \url{https://dl.acm.org/doi/10.1145/2939672.2939785}.

\bibitem[Cheng et~al.(2023)Cheng, Novati, Pan, Bycroft, \v{Z}emgulyt\.{e},
  Applebaum, Pritzel, Wong, Zielinski, Sargeant, Schneider, Senior, Jumper,
  Hassabis, Kohli, and Avsec]{Cheng2023AlphaMissense}
J.~Cheng, G.~Novati, J.~Pan, C.~Bycroft, A.~\v{Z}emgulyt\.{e}, T.~Applebaum,
  A.~Pritzel, L.~H. Wong, M.~Zielinski, T.~Sargeant, R.~G. Schneider, A.~W.
  Senior, J.~Jumper, D.~Hassabis, P.~Kohli, and {\v{Z}}.~Avsec.
\newblock Accurate proteome-wide missense variant effect prediction with
  {AlphaMissense}.
\newblock \emph{Science}, 381\penalty0 (6664):\penalty0 eadg7492, September
  2023.
\newblock ISSN 0036-8075, 1095-9203.
\newblock \doi{10.1126/science.adg7492}.
\newblock URL \url{https://www.science.org/doi/10.1126/science.adg7492}.

\bibitem[Cho et~al.(2022)Cho, Cheveralls, Brunner, Kim, Michaelis, Raghavan,
  Kobayashi, Savy, Li, Canaj, Kim, Stewart, Gnann, McCarthy, Cabrera, Brunetti,
  Chhun, Dingle, Hein, Huang, Mehta, Weissman, G\'omez-Sj\"oberg, Itzhak,
  Royer, Mann, and Leonetti]{cho_opencell_2021}
N.~H. Cho, K.~C. Cheveralls, A.-D. Brunner, K.~Kim, A.~C. Michaelis,
  P.~Raghavan, H.~Kobayashi, L.~Savy, J.~Y. Li, H.~Canaj, J.~Y.~S. Kim, E.~M.
  Stewart, C.~Gnann, F.~McCarthy, J.~P. Cabrera, R.~M. Brunetti, B.~B. Chhun,
  G.~Dingle, M.~Y. Hein, B.~Huang, S.~B. Mehta, J.~S. Weissman,
  R.~G\'omez-Sj\"oberg, D.~N. Itzhak, L.~A. Royer, M.~Mann, and M.~D. Leonetti.
\newblock {OpenCell}: Endogenous tagging for the cartography of human cellular
  organization.
\newblock \emph{Science}, 375\penalty0 (6585):\penalty0 eabi6983, 2022.
\newblock \doi{10.1126/science.abi6983}.

\bibitem[Dornan and Simpson(2024)]{dornan_lost_2024}
L.~G. Dornan and J.~C. Simpson.
\newblock Lost in translation: {Illuminating} protein mislocalization through
  high-content screening microscopy.
\newblock \emph{Cell Genomics}, 4\penalty0 (11):\penalty0 100695, November
  2024.
\newblock ISSN 2666979X.
\newblock \doi{10.1016/j.xgen.2024.100695}.
\newblock URL
  \url{https://linkinghub.elsevier.com/retrieve/pii/S2666979X24003240}.

\bibitem[Gugliesi et~al.(2013)Gugliesi, Bawadekar, De~Andrea,
  Dell{\textquoteright}Oste, Caneparo, Tincani, Gariglio, and
  Landolfo]{Gugliesi2013IFI16}
F.~Gugliesi, M.~Bawadekar, M.~De~Andrea, V.~Dell{\textquoteright}Oste,
  V.~Caneparo, A.~Tincani, M.~Gariglio, and S.~Landolfo.
\newblock Nuclear {DNA} {Sensor} {IFI16} as {Circulating} {Protein} in
  {Autoimmune} {Diseases} {Is} a {Signal} of {Damage} that {Impairs}
  {Endothelial} {Cells} through {High}-{Affinity} {Membrane} {Binding}.
\newblock \emph{PLoS ONE}, 8\penalty0 (5):\penalty0 e63045, May 2013.
\newblock ISSN 1932-6203.
\newblock \doi{10.1371/journal.pone.0063045}.
\newblock URL \url{https://dx.plos.org/10.1371/journal.pone.0063045}.

\bibitem[Gupta et~al.(2026)Gupta, Wefers, Kahnert, Hansen, Misra, Leineweber,
  Cesnik, Lu, Axelsson, Ballllosera, Altman, Karaletsos, and
  Lundberg]{Gupta2025_biorxiv}
A.~Gupta, Z.~Wefers, K.~Kahnert, J.~N. Hansen, M.~K. Misra, W.~Leineweber,
  A.~Cesnik, D.~Lu, U.~Axelsson, F.~Ballllosera, R.~B. Altman, T.~Karaletsos,
  and E.~Lundberg.
\newblock {SubCell}: {Proteome}-aware vision foundation models for microscopy
  capture single-cell biology.
\newblock bioRxiv, June 2026.
\newblock URL
  \url{https://www.biorxiv.org/content/10.1101/2024.12.06.627299v3}.
\newblock Preprint, version 3.

\bibitem[Hung and Link(2011)]{Hung2011_22010196}
M.-C. Hung and W.~Link.
\newblock Protein localization in disease and therapy.
\newblock \emph{Journal of Cell Science}, 124\penalty0 (20):\penalty0
  3381--3392, October 2011.
\newblock ISSN 1477-9137, 0021-9533.
\newblock \doi{10.1242/jcs.089110}.
\newblock URL
  \url{https://journals.biologists.com/jcs/article/124/20/3381/31946/Protein-localization-in-disease-and-therapy}.

\bibitem[Ioannidis et~al.(2016)Ioannidis, Rothstein, Pejaver, Middha,
  McDonnell, Baheti, Musolf, Li, Holzinger, Karyadi, Cannon-Albright, Teerlink,
  Stanford, Isaacs, Xu, Cooney, Lange, Schleutker, Carpten, Powell, Cussenot,
  Cancel-Tassin, Giles, MacInnis, Maier, Hsieh, Wiklund, Catalona, Foulkes,
  Mandal, Eeles, Kote-Jarai, Bustamante, Schaid, Hastie, Ostrander,
  Bailey-Wilson, Radivojac, Thibodeau, Whittemore, and
  Sieh]{Ioannidis2016REVEL}
N.~M. Ioannidis, J.~H. Rothstein, V.~Pejaver, S.~Middha, S.~K. McDonnell,
  S.~Baheti, A.~Musolf, Q.~Li, E.~Holzinger, D.~Karyadi, L.~A. Cannon-Albright,
  C.~C. Teerlink, J.~L. Stanford, W.~B. Isaacs, J.~Xu, K.~A. Cooney, E.~M.
  Lange, J.~Schleutker, J.~D. Carpten, I.~J. Powell, O.~Cussenot,
  G.~Cancel-Tassin, G.~G. Giles, R.~J. MacInnis, C.~Maier, C.-L. Hsieh,
  F.~Wiklund, W.~J. Catalona, W.~D. Foulkes, D.~Mandal, R.~A. Eeles,
  Z.~Kote-Jarai, C.~D. Bustamante, D.~J. Schaid, T.~Hastie, E.~A. Ostrander,
  J.~E. Bailey-Wilson, P.~Radivojac, S.~N. Thibodeau, A.~S. Whittemore, and
  W.~Sieh.
\newblock {REVEL}: {An} {Ensemble} {Method} for {Predicting} the
  {Pathogenicity} of {Rare} {Missense} {Variants}.
\newblock \emph{The American Journal of Human Genetics}, 99\penalty0
  (4):\penalty0 877--885, October 2016.
\newblock ISSN 00029297.
\newblock \doi{10.1016/j.ajhg.2016.08.016}.
\newblock URL
  \url{https://linkinghub.elsevier.com/retrieve/pii/S0002929716303706}.

\bibitem[Isselmann et~al.(2026)Isselmann, G\"oksu, Neumann, and
  Weinmann]{Isselmann2026SSLProteinLocalization}
B.~Isselmann, D.~G\"oksu, H.~Neumann, and A.~Weinmann.
\newblock Using {Deep} {Learning} {Models} {Pretrained} by {Self}-{Supervised}
  {Learning} for {Protein} {Localization}.
\newblock arXiv, September 2026.
\newblock URL \url{https://arxiv.org/abs/2604.10970v2}.
\newblock Preprint, version 2.

\bibitem[Kalinin et~al.(2025)Kalinin, Arevalo, Serrano, Vulliard, Tsang,
  Bornholdt, Mu\~noz, Sivagurunathan, Rajwa, Carpenter, Way, and
  Singh]{Kalinin2025Copairs}
A.~A. Kalinin, J.~Arevalo, E.~Serrano, L.~Vulliard, H.~Tsang, M.~Bornholdt,
  A.~F. Mu\~noz, S.~Sivagurunathan, B.~Rajwa, A.~E. Carpenter, G.~P. Way, and
  S.~Singh.
\newblock A versatile information retrieval framework for evaluating profile
  strength and similarity.
\newblock \emph{Nature Communications}, 16\penalty0 (1):\penalty0 5181, June
  2025.
\newblock ISSN 2041-1723.
\newblock \doi{10.1038/s41467-025-60306-2}.
\newblock URL \url{https://www.nature.com/articles/s41467-025-60306-2}.

\bibitem[Kartner et~al.(1992)Kartner, Augustinas, Jensen, Naismith, and
  Riordan]{Kartner1992CFTR}
N.~Kartner, O.~Augustinas, T.~J. Jensen, A.~L. Naismith, and J.~R. Riordan.
\newblock Mislocalization of \ensuremath{\Delta}{F508} {CFTR} in cystic
  fibrosis sweat gland.
\newblock \emph{Nature Genetics}, 1\penalty0 (5):\penalty0 321--327, August
  1992.
\newblock ISSN 1061-4036, 1546-1718.
\newblock \doi{10.1038/ng0892-321}.
\newblock URL \url{https://www.nature.com/articles/ng0892-321}.

\bibitem[Kobayashi et~al.(2022)Kobayashi, Cheveralls, Leonetti, and
  Royer]{Kobayashi2022_35879608}
H.~Kobayashi, K.~C. Cheveralls, M.~D. Leonetti, and L.~A. Royer.
\newblock Self-supervised deep learning encodes high-resolution features of
  protein subcellular localization.
\newblock \emph{Nature Methods}, 19\penalty0 (8):\penalty0 995--1003, August
  2022.
\newblock ISSN 1548-7091, 1548-7105.
\newblock \doi{10.1038/s41592-022-01541-z}.
\newblock URL \url{https://www.nature.com/articles/s41592-022-01541-z}.

\bibitem[Kornienko et~al.(2023)Kornienko, Rodr{\'\i}guez-Mart{\'\i}nez, Fenzl,
  Hinze, Schraivogel, Grosch, Tunaj, Lindenhofer, Schraft, Kueblbeck, Smith,
  Mao, Brown, Owens, Saguner, Meder, Parikh, Gotthardt, and
  Steinmetz]{Kornienko2023RBM20}
J.~Kornienko, M.~Rodr{\'\i}guez-Mart{\'\i}nez, K.~Fenzl, F.~Hinze,
  D.~Schraivogel, M.~Grosch, B.~Tunaj, D.~Lindenhofer, L.~Schraft,
  M.~Kueblbeck, E.~Smith, C.~Mao, E.~Brown, A.~Owens, A.~M. Saguner, B.~Meder,
  V.~Parikh, M.~Gotthardt, and L.~M. Steinmetz.
\newblock Mislocalization of pathogenic {RBM20} variants in dilated
  cardiomyopathy is caused by loss-of-interaction with {Transportin}-3.
\newblock \emph{Nature Communications}, 14\penalty0 (1):\penalty0 4312, July
  2023.
\newblock ISSN 2041-1723.
\newblock \doi{10.1038/s41467-023-39965-6}.
\newblock URL \url{https://www.nature.com/articles/s41467-023-39965-6}.

\bibitem[Lacoste et~al.(2024)Lacoste, Haghighi, Haider, Reno, Lin, Segal, Qian,
  Xiong, Teelucksingh, Miglietta, Shafqat-Abbasi, Ryder, Senft, Cimini, Murray,
  Nyirakanani, Hao, McClain, Roth, Calderwood, Hill, Vidal, Yi, Sahni, Peng,
  Gingras, Singh, Carpenter, and Taipale]{Lacoste2024_39353438}
J.~Lacoste, M.~Haghighi, S.~Haider, C.~Reno, Z.-Y. Lin, D.~Segal, W.~W. Qian,
  X.~Xiong, T.~Teelucksingh, E.~Miglietta, H.~Shafqat-Abbasi, P.~V. Ryder,
  R.~Senft, B.~A. Cimini, R.~R. Murray, C.~Nyirakanani, T.~Hao, G.~G. McClain,
  F.~P. Roth, M.~A. Calderwood, D.~E. Hill, M.~Vidal, S.~S. Yi, N.~Sahni,
  J.~Peng, A.-C. Gingras, S.~Singh, A.~E. Carpenter, and M.~Taipale.
\newblock Pervasive mislocalization of pathogenic coding variants underlying
  human disorders.
\newblock \emph{Cell}, 187\penalty0 (23):\penalty0 6725--6741.e13, November
  2024.
\newblock ISSN 00928674.
\newblock \doi{10.1016/j.cell.2024.09.003}.
\newblock URL
  \url{https://linkinghub.elsevier.com/retrieve/pii/S0092867424010213}.

\bibitem[Landrum et~al.(2018)Landrum, Lee, Benson, Brown, Chao, Chitipiralla,
  Gu, Hart, Hoffman, Jang, Karapetyan, Katz, Liu, Maddipatla, Malheiro,
  McDaniel, Ovetsky, Riley, Zhou, Holmes, Kattman, and
  Maglott]{Landrum2018ClinVar}
M.~J. Landrum, J.~M. Lee, M.~Benson, G.~R. Brown, C.~Chao, S.~Chitipiralla,
  B.~Gu, J.~Hart, D.~Hoffman, W.~Jang, K.~Karapetyan, K.~Katz, C.~Liu,
  Z.~Maddipatla, A.~Malheiro, K.~McDaniel, M.~Ovetsky, G.~Riley, G.~Zhou, J.~B.
  Holmes, B.~L. Kattman, and D.~R. Maglott.
\newblock {ClinVar}: improving access to variant interpretations and supporting
  evidence.
\newblock \emph{Nucleic Acids Research}, 46\penalty0 (D1):\penalty0
  D1062--D1067, January 2018.
\newblock ISSN 0305-1048, 1362-4962.
\newblock \doi{10.1093/nar/gkx1153}.
\newblock URL \url{http://academic.oup.com/nar/article/46/D1/D1062/4641904}.

\bibitem[Li et~al.(2009)Li, Krishnan, Mort, Xin, Kamati, Cooper, Mooney, and
  Radivojac]{Li2009MutPred}
B.~Li, V.~G. Krishnan, M.~E. Mort, F.~Xin, K.~K. Kamati, D.~N. Cooper, S.~D.
  Mooney, and P.~Radivojac.
\newblock Automated inference of molecular mechanisms of disease from amino
  acid substitutions.
\newblock \emph{Bioinformatics}, 25\penalty0 (21):\penalty0 2744--2750,
  November 2009.
\newblock \doi{10.1093/bioinformatics/btp528}.
\newblock URL \url{https://doi.org/10.1093/bioinformatics/btp528}.

\bibitem[Liu et~al.(2011)Liu, Jian, and Boerwinkle]{Liu2011dbNSFP}
X.~Liu, X.~Jian, and E.~Boerwinkle.
\newblock {dbNSFP}: {A} lightweight database of human nonsynonymous {SNPs} and
  their functional predictions.
\newblock \emph{Human Mutation}, 32\penalty0 (8):\penalty0 894--899, August
  2011.
\newblock \doi{10.1002/humu.21517}.
\newblock URL \url{https://doi.org/10.1002/humu.21517}.

\bibitem[Liu et~al.(2020)Liu, Li, Mou, Dong, and Tu]{Liu2020dbNSFP}
X.~Liu, C.~Li, C.~Mou, Y.~Dong, and Y.~Tu.
\newblock {dbNSFP} v4: a comprehensive database of transcript-specific
  functional predictions and annotations for human nonsynonymous and
  splice-site {SNVs}.
\newblock \emph{Genome Medicine}, 12\penalty0 (1):\penalty0 103, December 2020.
\newblock ISSN 1756-994X.
\newblock \doi{10.1186/s13073-020-00803-9}.
\newblock URL
  \url{https://genomemedicine.biomedcentral.com/articles/10.1186/s13073-020-00803-9}.

\bibitem[Lundberg et~al.(2020)Lundberg, Erion, Chen, DeGrave, Prutkin, Nair,
  Katz, Himmelfarb, Bansal, and Lee]{Lundberg2020TreeSHAP}
S.~M. Lundberg, G.~Erion, H.~Chen, A.~DeGrave, J.~M. Prutkin, B.~Nair, R.~Katz,
  J.~Himmelfarb, N.~Bansal, and S.-I. Lee.
\newblock From local explanations to global understanding with explainable {AI}
  for trees.
\newblock \emph{Nature Machine Intelligence}, 2\penalty0 (1):\penalty0 56--67,
  January 2020.
\newblock ISSN 2522-5839.
\newblock \doi{10.1038/s42256-019-0138-9}.
\newblock URL \url{https://www.nature.com/articles/s42256-019-0138-9}.

\bibitem[Moutakanni et~al.(2025)Moutakanni, Couprie, Yi, Doron, Chen, Moshkov,
  Gardes, Caron, Touvron, Joulin, Bojanowski, Pernice, and
  Caicedo]{Moutakanni2025CellDINO}
T.~Moutakanni, C.~Couprie, S.~Yi, M.~Doron, Z.~S. Chen, N.~Moshkov, E.~Gardes,
  M.~Caron, H.~Touvron, A.~Joulin, P.~Bojanowski, W.~M. Pernice, and J.~C.
  Caicedo.
\newblock Cell-{DINO}: {Self}-supervised image-based embeddings for cell
  fluorescent microscopy.
\newblock \emph{PLOS Computational Biology}, 21\penalty0 (12):\penalty0
  e1013828, December 2025.
\newblock ISSN 1553-7358.
\newblock \doi{10.1371/journal.pcbi.1013828}.
\newblock URL \url{https://dx.plos.org/10.1371/journal.pcbi.1013828}.

\bibitem[Pendyala et~al.(2026)Pendyala, Partington, Bradley, McEwen, Straub,
  Kim, Fayer, Holmes, Sitko, Garge, Wang, Wheelock, Vandi, Powell, Friedman,
  McDermot, Kishore, Roth, Rubin, Yang, Starita, Noble, and
  Fowler]{Pendyala2025_biorxiv}
S.~Pendyala, K.~Partington, N.~Bradley, A.~E. McEwen, G.~Straub, H.-J. Kim,
  S.~Fayer, D.~L. Holmes, K.~A. Sitko, R.~K. Garge, Z.~R. Wang, M.~K. Wheelock,
  A.~J. Vandi, R.~L. Powell, C.~E. Friedman, E.~McDermot, N.~Kishore, F.~P.
  Roth, A.~F. Rubin, K.-C. Yang, L.~M. Starita, W.~S. Noble, and D.~M. Fowler.
\newblock Image-based, pooled phenotyping reveals multidimensional,
  disease-specific variant effects.
\newblock \emph{Cell}, 189\penalty0 (13):\penalty0 4040--4058.e31, June 2026.
\newblock \doi{10.1016/j.cell.2026.04.031}.

\bibitem[Serrano et~al.(2025)Serrano, Chandrasekaran, Bunten, Brewer,
  Tomkinson, Kern, Bornholdt, Fleming, Pei, Arevalo, Tsang, Rubinetti,
  Tromans-Coia, Becker, Weisbart, Bunne, Kalinin, Senft, Taylor, Jamali,
  Adeboye, Abbasi, Goodman, Caicedo, Carpenter, Cimini, Singh, and
  Way]{Serrano2025}
E.~Serrano, S.~N. Chandrasekaran, D.~Bunten, K.~I. Brewer, J.~Tomkinson,
  R.~Kern, M.~Bornholdt, S.~J. Fleming, R.~Pei, J.~Arevalo, H.~Tsang,
  V.~Rubinetti, C.~Tromans-Coia, T.~Becker, E.~Weisbart, C.~Bunne, A.~A.
  Kalinin, R.~Senft, S.~J. Taylor, N.~Jamali, A.~Adeboye, H.~S. Abbasi,
  A.~Goodman, J.~C. Caicedo, A.~E. Carpenter, B.~A. Cimini, S.~Singh, and G.~P.
  Way.
\newblock Reproducible image-based profiling with {Pycytominer}.
\newblock \emph{Nature Methods}, 22\penalty0 (4):\penalty0 677--680, April
  2025.
\newblock ISSN 1548-7091, 1548-7105.
\newblock \doi{10.1038/s41592-025-02611-8}.
\newblock URL \url{https://www.nature.com/articles/s41592-025-02611-8}.

\bibitem[Sigaeva et~al.(2026)Sigaeva, Hutchings, Cesnik, Lilley, and
  Lundberg]{Sigaeva2026_41709002}
A.~Sigaeva, C.~Hutchings, A.~Cesnik, K.~S. Lilley, and E.~Lundberg.
\newblock Subcellular localization as a driver of protein function.
\newblock \emph{Nature Reviews Molecular Cell Biology}, 27\penalty0
  (7):\penalty0 493--510, July 2026.
\newblock ISSN 1471-0072, 1471-0080.
\newblock \doi{10.1038/s41580-026-00947-3}.
\newblock URL \url{https://www.nature.com/articles/s41580-026-00947-3}.

\bibitem[Sim\'eoni et~al.(2026)Sim\'eoni, Vo, Seitzer, Baldassarre, Oquab,
  Jose, Khalidov, Szafraniec, Yi, Ramamonjisoa, Massa, Haziza, Wehrstedt, Wang,
  Darcet, Moutakanni, Sentana, Roberts, Vedaldi, Tolan, Brandt, Couprie,
  Mairal, J\'egou, Labatut, and Bojanowski]{simeoni2025dinov3}
O.~Sim\'eoni, H.~V. Vo, M.~Seitzer, F.~Baldassarre, M.~Oquab, C.~Jose,
  V.~Khalidov, M.~Szafraniec, S.~Yi, M.~Ramamonjisoa, F.~Massa, D.~Haziza,
  L.~Wehrstedt, J.~Wang, T.~Darcet, T.~Moutakanni, L.~Sentana, C.~Roberts,
  A.~Vedaldi, J.~Tolan, J.~Brandt, C.~Couprie, J.~Mairal, H.~J\'egou,
  P.~Labatut, and P.~Bojanowski.
\newblock {DINOv3}.
\newblock \emph{Transactions on Machine Learning Research}, 2026.
\newblock URL \url{https://openreview.net/forum?id=2NlGyqNjns}.

\bibitem[Stirling et~al.(2021)Stirling, Swain-Bowden, Lucas, Carpenter, Cimini,
  and Goodman]{Stirling2021_34507520}
D.~R. Stirling, M.~J. Swain-Bowden, A.~M. Lucas, A.~E. Carpenter, B.~A. Cimini,
  and A.~Goodman.
\newblock {CellProfiler} 4: improvements in speed, utility and usability.
\newblock \emph{BMC Bioinformatics}, 22\penalty0 (1):\penalty0 433, September
  2021.
\newblock ISSN 1471-2105.
\newblock \doi{10.1186/s12859-021-04344-9}.
\newblock URL
  \url{https://bmcbioinformatics.biomedcentral.com/articles/10.1186/s12859-021-04344-9}.

\bibitem[Suk and Rousseaux(2020)]{Suk2020TDP43Mislocalization}
T.~R. Suk and M.~W.~C. Rousseaux.
\newblock The role of {TDP}-43 mislocalization in amyotrophic lateral
  sclerosis.
\newblock \emph{Molecular Neurodegeneration}, 15\penalty0 (1):\penalty0 45,
  August 2020.
\newblock ISSN 1750-1326.
\newblock \doi{10.1186/s13024-020-00397-1}.
\newblock URL
  \url{https://molecularneurodegeneration.biomedcentral.com/articles/10.1186/s13024-020-00397-1}.

\bibitem[Tejura et~al.(2026)Tejura, Chen, McEwen, Stewart, Sverchkov, Laval,
  Woo, Zeiberg, Shen, Fayer, Stone, Smith, Casadei, Wang, Snyder, Capodanno,
  Gupta, Benazouz, Jain, Heidl, Muffley, Dong, Hitz, Gabdank, Lin, Da, Best,
  Grindstaff, Reinhart, Rodriguez-Salas, Seid, Vandi, Wenman, Wheelock,
  Pendyala, Holmes, Xu, Hosokai, Tixhon, Reno, Ewald, Spirohn-Fitzgerald,
  Teelucksingh, Hao, Chen, Haghighi, Hamid, Miglietta, Weisbart, Coppin,
  Lambourne, Gebbia, Cot\'e, van Loggerenberg, Fawcett, Steiner, Johnsen,
  Stergachis, Iakoucheva, Singh, Cimini, Roth, James, {the IGVF Coding Variants
  Focus Group}, Vidal, Taipale, Carpenter, Calderwood, Craven, Pejaver, Rubin,
  Radivojac, Fowler, and Starita]{Tejura2026_biorxiv}
M.~Tejura, Y.~Chen, A.~E. McEwen, R.~Stewart, Y.~Sverchkov, F.~Laval, I.~Woo,
  D.~Zeiberg, R.~Shen, S.~Fayer, J.~Stone, N.~Smith, S.~Casadei, Z.~R. Wang,
  M.~W. Snyder, B.~J. Capodanno, P.~Gupta, M.~Benazouz, S.~Jain, S.~Heidl,
  L.~Muffley, S.~Dong, B.~C. Hitz, I.~Gabdank, K.~Lin, E.~Y. Da, S.~Best,
  S.~Grindstaff, D.~Reinhart, L.~Rodriguez-Salas, O.~Seid, A.~J. Vandi,
  C.~Wenman, M.~K. Wheelock, S.~Pendyala, D.~Holmes, A.~Xu, A.~Hosokai,
  M.~Tixhon, C.~Reno, J.~D. Ewald, K.~Spirohn-Fitzgerald, T.~Teelucksingh,
  T.~Hao, Z.~S. Chen, M.~Haghighi, A.~K. Hamid, E.~A. Miglietta, E.~Weisbart,
  G.~Coppin, L.~Lambourne, M.~Gebbia, A.~G. Cot\'e, W.~van Loggerenberg, K.~M.
  Fawcett, R.~D. Steiner, J.~M. Johnsen, A.~B. Stergachis, L.~M. Iakoucheva,
  S.~Singh, B.~A. Cimini, F.~P. Roth, R.~G. James, {the IGVF Coding Variants
  Focus Group}, M.~Vidal, M.~Taipale, A.~E. Carpenter, M.~A. Calderwood,
  M.~Craven, V.~Pejaver, A.~F. Rubin, P.~Radivojac, D.~M. Fowler, and L.~M.
  Starita.
\newblock A scalable approach to resolving variants of uncertain significance.
\newblock bioRxiv, February 2026.
\newblock URL \url{http://biorxiv.org/lookup/doi/10.64898/2026.02.14.705848}.
\newblock Preprint.

\bibitem[Thul et~al.(2017)Thul, \r{A}kesson, Wiking, Mahdessian, Geladaki,
  Ait~Blal, Alm, Asplund, Bj\"ork, Breckels, B\"ackstr\"om, Danielsson,
  Fagerberg, Fall, Gatto, Gnann, Hober, Hjelmare, Johansson, Lee, Lindskog,
  Mulder, Mulvey, Nilsson, Oksvold, Rockberg, Schutten, Schwenk, Sivertsson,
  Sj\"ostedt, Skogs, Stadler, Sullivan, Tegel, Winsnes, Zhang, Zwahlen,
  Mardinoglu, Pont\'en, von Feilitzen, Lilley, Uhl\'en, and
  Lundberg]{Thul2017CellAtlas}
P.~J. Thul, L.~\r{A}kesson, M.~Wiking, D.~Mahdessian, A.~Geladaki, H.~Ait~Blal,
  T.~Alm, A.~Asplund, L.~Bj\"ork, L.~M. Breckels, A.~B\"ackstr\"om,
  F.~Danielsson, L.~Fagerberg, J.~Fall, L.~Gatto, C.~Gnann, S.~Hober,
  M.~Hjelmare, F.~Johansson, S.~Lee, C.~Lindskog, J.~Mulder, C.~M. Mulvey,
  P.~Nilsson, P.~Oksvold, J.~Rockberg, R.~Schutten, J.~M. Schwenk,
  {\r{A}}.~Sivertsson, E.~Sj\"ostedt, M.~Skogs, C.~Stadler, D.~P. Sullivan,
  H.~Tegel, C.~Winsnes, C.~Zhang, M.~Zwahlen, A.~Mardinoglu, F.~Pont\'en,
  K.~von Feilitzen, K.~S. Lilley, M.~Uhl\'en, and E.~Lundberg.
\newblock A subcellular map of the human proteome.
\newblock \emph{Science}, 356\penalty0 (6340):\penalty0 eaal3321, May 2017.
\newblock ISSN 0036-8075, 1095-9203.
\newblock \doi{10.1126/science.aal3321}.
\newblock URL \url{https://www.science.org/doi/10.1126/science.aal3321}.

\bibitem[Uhl\'en et~al.(2015)Uhl\'en, Fagerberg, Hallstr\"om, Lindskog,
  Oksvold, Mardinoglu, Sivertsson, Kampf, Sj\"ostedt, Asplund, Olsson, Edlund,
  Lundberg, Navani, Szigyarto, Odeberg, Djureinovic, Takanen, Hober, Alm,
  Edqvist, Berling, Tegel, Mulder, Rockberg, Nilsson, Schwenk, Hamsten, von
  Feilitzen, Forsberg, Persson, Johansson, Zwahlen, von Heijne, Nielsen, and
  Pont\'en]{Uhlen2015HumanProteinAtlas}
M.~Uhl\'en, L.~Fagerberg, B.~M. Hallstr\"om, C.~Lindskog, P.~Oksvold,
  A.~Mardinoglu, {\r{A}}.~Sivertsson, C.~Kampf, E.~Sj\"ostedt, A.~Asplund,
  I.~Olsson, K.~Edlund, E.~Lundberg, S.~Navani, C.~A.-K. Szigyarto, J.~Odeberg,
  D.~Djureinovic, J.~O. Takanen, S.~Hober, T.~Alm, P.-H. Edqvist, H.~Berling,
  H.~Tegel, J.~Mulder, J.~Rockberg, P.~Nilsson, J.~M. Schwenk, M.~Hamsten,
  K.~von Feilitzen, M.~Forsberg, L.~Persson, F.~Johansson, M.~Zwahlen, G.~von
  Heijne, J.~Nielsen, and F.~Pont\'en.
\newblock Tissue-based map of the human proteome.
\newblock \emph{Science}, 347\penalty0 (6220):\penalty0 1260419, January 2015.
\newblock ISSN 0036-8075, 1095-9203.
\newblock \doi{10.1126/science.1260419}.
\newblock URL \url{https://www.science.org/doi/10.1126/science.1260419}.

\bibitem[Van~Goor et~al.(2011)Van~Goor, Hadida, Grootenhuis, Burton, Stack,
  Straley, Decker, Miller, McCartney, Olson, Wine, Frizzell, Ashlock, and
  Negulescu]{VanGoor2011CFTR}
F.~Van~Goor, S.~Hadida, P.~D.~J. Grootenhuis, B.~Burton, J.~H. Stack, K.~S.
  Straley, C.~J. Decker, M.~Miller, J.~McCartney, E.~R. Olson, J.~J. Wine,
  R.~A. Frizzell, M.~Ashlock, and P.~A. Negulescu.
\newblock Correction of the {F508del}-{CFTR} protein processing defect in vitro
  by the investigational drug {VX}-809.
\newblock \emph{Proceedings of the National Academy of Sciences}, 108\penalty0
  (46):\penalty0 18843--18848, November 2011.
\newblock ISSN 0027-8424, 1091-6490.
\newblock \doi{10.1073/pnas.1105787108}.
\newblock URL \url{https://pnas.org/doi/full/10.1073/pnas.1105787108}.

\bibitem[Wang and Li(2014)]{Wang2014_24709009}
X.~Wang and S.~Li.
\newblock Protein mislocalization: {Mechanisms}, functions and clinical
  applications in cancer.
\newblock \emph{Biochimica et Biophysica Acta (BBA) - Reviews on Cancer},
  1846\penalty0 (1):\penalty0 13--25, August 2014.
\newblock ISSN 0304419X.
\newblock \doi{10.1016/j.bbcan.2014.03.006}.
\newblock URL
  \url{https://linkinghub.elsevier.com/retrieve/pii/S0304419X14000274}.

\end{thebibliography}

\appendix

\newpage
\section{Appendix}
\label{sec:Appendix}

This appendix provides the methodological and experimental details needed to reproduce the MisLocus benchmark and to evaluate future image representations on the same single-cell cohort. All representations are applied to the same quality-controlled single-cell crops, matched reference--variant comparisons, control-null comparisons, and replicate-aware splits, so differences in reported performance primarily reflect the representation rather than upstream filtering, cell selection, or data partitioning.

We first describe dataset curation, site- and cell-level quality control, crop extraction, and allele inventory construction (Appendix~\ref{app:dataset_preprocessing}). We then describe the extraction of image representations, training and fine-tuning splits, embedding preprocessing, and compute requirements (Appendix~\ref{app:representations}), followed by the replicate-aware evaluation protocols and guide for evaluating new representations (Appendix~\ref{app:evaluation_protocols}). Next, we present supplementary benchmark results ordered along the three evaluation axes: calibrated hit calls and rule sensitivity, control-null calibration and CellProfiler feature attributions, representation agreement, top-$K$ feature retrieval, clinical and variant-effect predictor agreement, and reference-localization retrieval (Appendix~\ref{app:supplementary_results}). Finally, Appendix~\ref{app:validation} reports validation and robustness analyses: agreement with expert and blinded visual calls, protein-channel and context-stain ablations alongside trivial baselines and DINOv3, fine-tuning across input channels, intensity and normalization controls, generalization to 24 held-out genes, and a decomposition of what mislocalization hits capture.

\subsection{Dataset curation and single-cell crop preprocessing}
\label{app:dataset_preprocessing}
\subsubsection{Dataset curation}
\label{app:dataset_preprocessing:data_curation}

\paragraph{Source imaging.}
The benchmark derives from six publicly released VarChAMP imaging batches (Cell Painting Gallery collection \texttt{cpg0020-varchamp})~\citep{Tejura2026_biorxiv}, organized as three biological-replicate pairs (B7/B8, B13/B14, B15/B16). Batches within each pair share the same plate design and experimental setup; acquisition dates differed within B7/B8 and B13/B14 and overlapped for B15 and B16. The source batches were imaged in U2OS cells on a spinning-disk Opera Phenix using a 20$\times$ water-immersion objective (numerical aperture 1.0; $0.598\,\mu$m/pixel with $2\times2$ binning). Each batch contains arrayed 384-well plates, with each well expressing one mNeonGreen-tagged reference or variant protein. All six batches share the same four fluorescence imaging channels---DNA, GFP (protein), AGP (actin/Golgi/plasma membrane), and Mito (mitochondria)---with nine imaging sites (fields of view) per well. MisLocus newly applies the quality-control (QC), crop-extraction, preprocessing, and benchmark procedures below to these source images.

The imaging hierarchy is batch $\rightarrow$ plate $\rightarrow$ well $\rightarrow$ site $\rightarrow$ single cell. Each retained single-cell record is assigned metadata linking it to its batch, physical plate, well, imaging site, object identifier, protein identity, and control category. This metadata defines the shared QC-passed cell manifest used by all image crops, CellProfiler profiles, and learned embeddings. Table~\ref{tab:batch_counts} gives the plates, cells, and alleles retained in each batch.

\begin{table}[!htbp]\centering\small
\caption{\textbf{Retained plates, cells, and alleles per batch.} Cells: all quality-control (QC)-passed cells, including controls. Cohort: reference and variant proteins, excluding controls. Alleles (tested reference and variant proteins) in the total row are counted once across batches.}
\label{tab:batch_counts}
\begin{tabular}{lrrrr}
\toprule
Batch & Plates & Cells & Cohort cells & Alleles \\
\midrule
B7 & 16 & 854,268 & 753,134 & 897 \\
B8 & 16 & 273,935 & 242,833 & 816 \\
B13 & 8 & 724,082 & 663,624 & 586 \\
B14 & 8 & 683,557 & 629,782 & 584 \\
B15 & 4 & 368,801 & 331,155 & 226 \\
B16 & 4 & 427,666 & 382,309 & 227 \\
\midrule
Total & 56 & 3,332,309 & 3,002,837 & 1,541 \\
\bottomrule
\end{tabular}
\end{table}

\paragraph{Protein inventory and paired structure.}
MisLocus is organized around matched reference and variant proteins. We define the gene symbol for a protein by parsing the field \texttt{gene\_variant}: entries without an underscore are treated as reference proteins, whereas entries with an underscore are treated as coding variants. Counts reported for the benchmark exclude technical, negative, and positive controls. Across the designed platemaps, the non-control portion of the dataset contains 1,623 tested proteins, including 281 reference proteins and 1,342 variants, across 310 genes. After imaging and single-cell quality control, the released crop manifest retains 1,541 tested proteins, including 250 reference proteins and 1,291 variants, across 282 genes. Among these, 125 genes retain both a reference protein and at least one variant protein, yielding 1,055 paired reference--variant comparisons for mislocalization analysis (Table~\ref{tab:allele_inventory}).

Retained proteins and paired proteins serve different roles in the benchmark. Some variant proteins remain in the manifest without a retained reference protein after quality control; these ``orphan'' variants are useful for representation learning and embedding extraction but are excluded from paired reference--variant evaluation. Conversely, reference-only genes provide additional reference-protein diversity for representation learning and reference-localization analyses but do not define variant-pair tasks.

\begin{figure}[t]
    \centering   
    \includegraphics[width=1.\textwidth]{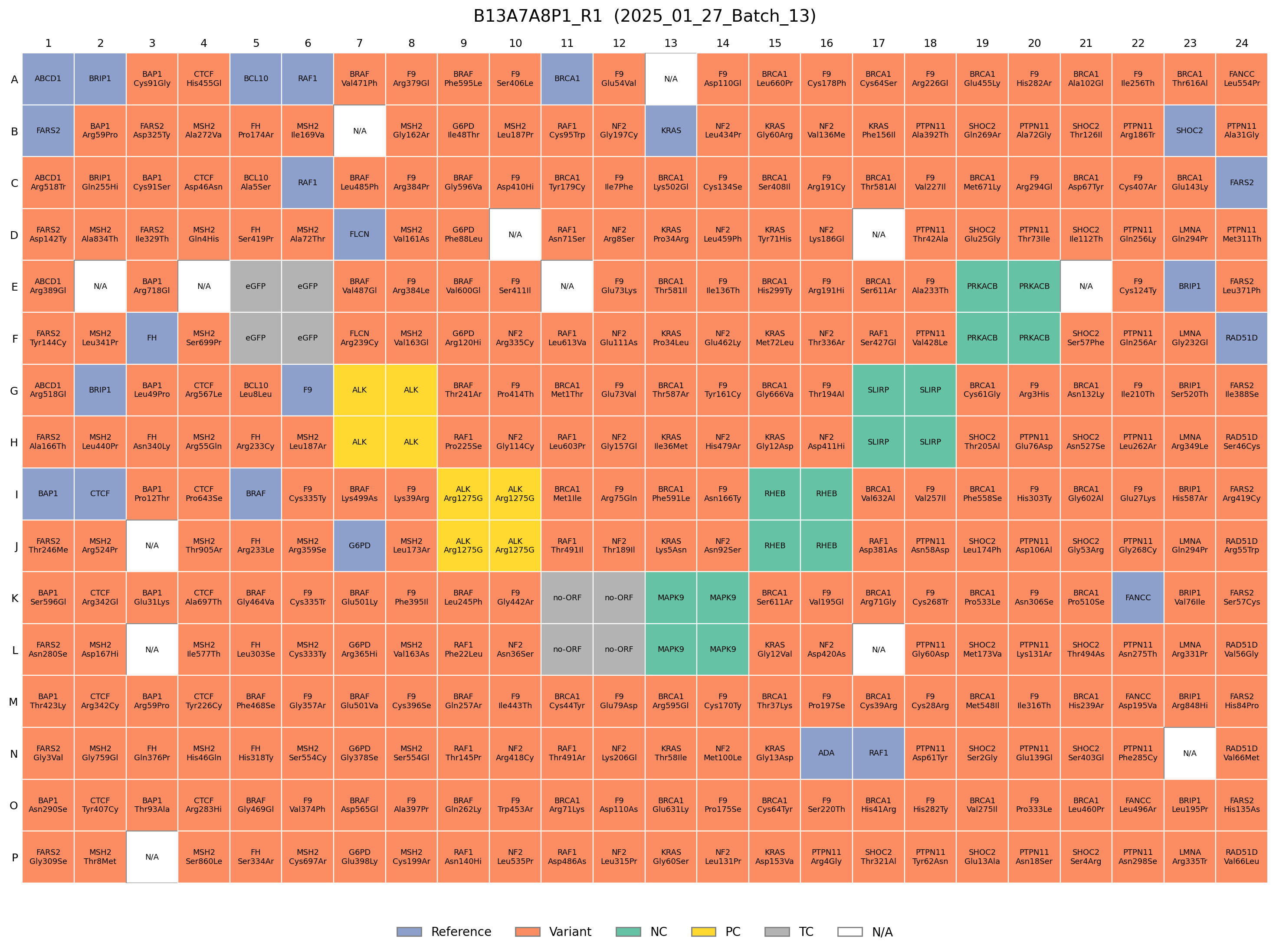}
    \caption{\textbf{Example 384-well plate layout for a MisLocus imaging plate.}
The layout of an imaging plate from Batch~13, with columns numbered 1--24 and rows A--P. Each well contains cells expressing one mNeonGreen-tagged protein and is colored by assay role: reference or variant proteins, negative controls (NC), positive controls (PC), technical controls (TC), and unassigned wells (N/A).}
\label{fig:plate_layout}
\end{figure}

\paragraph{Control conditions.}
In addition to experimental reference and variant proteins, each batch contains control conditions used to quantify technical variation. Technical controls (TC) include fluorescent-protein-only or empty-vector conditions that are not part of the paired protein inventory. Negative-control (NC) proteins include RHEB, MAPK9, PRKACB, and SLIRP, which are reference proteins screened in multiple wells per plate. Positive controls (PC) include the ALK reference protein and the ALK Arg1275Gln variant protein, a control pair expected to produce a reproducible localization-related phenotype. These control conditions remain in the release manifest for training, testing, and technical-null calibration, but are excluded from biological cohort counts (Table~\ref{tab:batch_counts}).

In B13--B16, each of the six NC and PC alleles (from five genes) is screened with four replicates arranged in a quadrant square on every 384-well imaging plate (Figure~\ref{fig:plate_layout}); B7--B8 plates omit reference ALK and screen the remaining five controls across three to four wells per plate. Replicate comparisons among wells of the same control allele are used to construct empirical control-null distributions for downstream hit calling (Appendix~\ref{app:evaluation:variant}).

\subsubsection{Image quality control}
\label{app:dataset_preprocessing:img_qc}

We screen out failed acquisitions at the site level before cell-level analysis. For every imaging site and channel, we compute nine image-quality metrics: focus score (normalized variance), tile-averaged local focus score, signal-to-noise ratio (difference between the 95th-percentile and median pixel intensities divided by the background pixel standard deviation), foreground-to-background ratio (mean intensity above the 75th percentile divided by mean below the 25th percentile), log--log power spectrum slope, Shannon entropy, coefficient of variation, and percentages of saturated and minimal pixels. Within each plate and channel, we apply a five median-absolute-deviation (MAD) outlier band, flagging any channel that is empty, unreadable, or outside five MADs on at least two metrics. A site is flagged if any of its four channels is flagged; a well is dropped entirely if at least three of its nine sites are flagged, and otherwise only the flagged sites are removed. These thresholds remove obvious focus and contamination failures without rejecting plate-to-plate biological variability.

\subsubsection{Single-cell quality control}
\label{app:dataset_preprocessing:cell_qc}

\paragraph{Cell-level quality control.}
We filter per-cell records through five cell-level quality-control gates in fixed order. We first restrict to wells with valid protein annotations and propagate the site-level image-quality verdicts above. We then retain cells whose nucleus-to-cell area ratio falls in $[0.08, 0.40]$ (removing debris on the low end and merged segmentation errors on the high end) and whose nuclear centroid leaves room for a complete $128\times128$ crop within the imaging site. Within each well, we discard cells whose mean protein-channel intensity deviates from the well median by more than five MADs, with the well median computed only on good-quality sites so failed sites do not distort it. Finally, we drop proteins with fewer than 100 retained cells. Although these gates use CellProfiler-derived compartment areas, centroids, and intensities, the resulting QC-passed cell manifest is shared across every representation in the benchmark.

\paragraph{Single-cell crop extraction.}
For image-based representations, we extract one $128\times128$ four-channel crop around each retained nuclear centroid directly from the raw 16-bit TIFFs and store it as a \texttt{uint16} NumPy array without per-image normalization, illumination correction, or background subtraction. Preserving raw intensities allows each representation family to apply its own expected preprocessing (e.g., native-scale crops for Cytoself versus Human Protein Atlas (HPA)-scale resizing for SubCell) without irreversible extraction-time choices favoring any method.

\begin{table}[!htbp]
\centering
\small
\caption{\textbf{Reference and variant inventory before and after single-cell quality control.} Counts exclude technical, negative, and positive controls.}
\label{tab:allele_inventory}
\begin{tabular}{lrr}
\toprule
Quantity & Designed platemaps & QC-passed manifest \\
\midrule
Tested proteins & 1,623 & 1,541 \\
Reference proteins & 281 & 250 \\
Variant proteins & 1,342 & 1,291 \\
Unique genes & 310 & 282 \\
Paired reference proteins & 135 & 125 \\
Paired variant proteins & 1,157 & 1,055 \\
Median variants per paired reference protein & 4.0 & 4.0 \\
Maximum variants per paired reference protein & 164 & 161 \\
\bottomrule
\end{tabular}
\end{table}

\subsection{Image representations and embedding preprocessing}
\label{app:representations}
MisLocus evaluates 19 image representations across five model families---CellProfiler handcrafted features, Cytoself trained from scratch on the cohort, frozen and fine-tuned SubCell microscopy encoders, the frozen microscopy foundation model MorphEM, and the frozen general-purpose encoder DINOv3---together with four trivial intensity and cell-count baselines. Each representation outputs a per-cell feature matrix keyed to the shared QC-passed cell manifest and raw $128\times128$ four-channel \texttt{uint16} crops (Appendix~\ref{app:dataset_preprocessing:cell_qc}), applying model-specific preprocessing only after crop extraction.

\subsubsection{Shared training split for retrained representations}
\label{app:representations:training_split}

Only Cytoself and the fine-tuned SubCell models are trained or fine-tuned on MisLocus images. For these models, we apply a deterministic technical-replicate split across the four physical replicate plates of each platemap: T1 and T2 for representation training, T3 for validation and model selection, and T4 held out from representation learning. Because the split operates within each platemap, the same allele identities appear across train, validation, and test plates, while cells from the held-out T4 physical plate never enter training. Downstream T4 evaluation---applied identically to trained, fine-tuned, frozen, CellProfiler, and baseline representations---is detailed in Appendix~\ref{app:evaluation:heldout_split}.

\subsubsection{Held-out-gene split}
\label{app:representations:heldout_genes}

To test generalization to unseen proteins, we also retrained fine-tuned SubCell Vision Transformer (ViT) and masked autoencoder (MAE) models (with two, three, and four channels) and Cytoself with every cell of 24 genes (162 variants, containing all 9 expert-called mislocalizations) removed from the training and validation plates. These genes were selected before training by a fixed stratified rule: from the 120 genes in the XGBoost cohort when the split was fixed, we sampled 20\% per stratum (variant count $\times$ presence of a benign ClinVar variant) with seed 2026, forcing the four genes with expert-called mislocalizations (PMP22, RPS19, RP2, and NR0B1) into the held-out set and the largest gene (CCM2) into training. The post-QC inventory retains 125 genes with paired reference and variant proteins, of which 121 contribute to the XGBoost evaluation. The resulting 24 held-out genes are BRCA1, BRIP1, CTH, DOLK, FA2H, FGD4, G6PD, HGD, IRAK4, KRT8, MVK, NCF2, NFU1, NR0B1, PLP1, PMP22, POLR1C, PYGL, RP2, RPS19, SDC3, SFTPA2, SHOC2, and TTPA. Models were retrained on the remaining genes using the released recipes (Cytoself with the released seed) and the same T3 checkpoint-selection rule; results are reported in Appendix~\ref{app:validation:heldout_genes}.

\subsubsection{CellProfiler}
\label{app:representations:cellprofiler}

\paragraph{Image analysis and raw features.}
CellProfiler~\citep{Stirling2021_34507520} provides an interpretable handcrafted feature baseline. We inherit raw CellProfiler profiles from the upstream VarChAMP image-analysis workflow~\citep{Lacoste2024_39353438,Tejura2026_biorxiv}, which applies illumination correction before segmentation, identifies nuclei from the DNA channel, and estimates whole-cell boundaries from AGP using CellProfiler's Propagation method. Standard fluorescence intensity, texture, granularity, radial distribution, neighbor, and shape/location features are measured across three compartments (Cells, Cytoplasm, and Nuclei) and four channels (DNA, GFP/protein, AGP, and Mito). We align columns by name within each batch and exclude brightfield measurements, leaving up to 3,194 raw features per cell.

\paragraph{Profile filtering and normalization.}
We restrict raw profiles to the shared QC-passed cell manifest and remove wells with fewer than 20 retained cells. We convert infinities to nulls, drop features with more than 100 null values, and remove cells with any remaining nulls. Within each batch, we retain features only if they exhibit non-zero MAD and sufficient absolute coefficient of variation on every plate. Each retained feature is RobustMAD-normalized within plate as
\[
x' = \frac{x - \mathrm{median}_{\mathrm{plate}}}{\mathrm{MAD}_{\mathrm{plate}}},
\]
and capped at $\pm 100$ MAD units to reduce systematic staining, illumination, and acquisition differences while preserving within-plate biological variation~\citep{Serrano2025}.

\paragraph{Feature selection and channel groups.}
After normalization, we remove neighbor features (which primarily capture local cell density and spatial arrangement within an imaging site), known unstable correlation and high-frequency granularity features, and near-zero-variance features. We apply correlation filtering in a channel-aware manner---decorrelating GFP/protein-channel features separately from non-GFP features before recombining---so protein-channel features are not discarded for correlating with morphology features. Processed profiles retain 903--1,091 features per batch (mean 990). For downstream evaluation, the \texttt{GFP} group comprises all features involving the protein channel, including cross-channel correlations. We also evaluate single non-protein stains (\texttt{DNA}, \texttt{AGP}, and \texttt{Mito}), combined non-protein morphology (\texttt{Morph}), and all retained features (\texttt{ALL}); all non-protein groups exclude features referencing the GFP channel.

\subsubsection{Cytoself}
\label{app:representations:cytoself}

\paragraph{Model rationale and input construction.}
Cytoself~\citep{Kobayashi2022_35879608} is a self-supervised vector-quantized variational autoencoder (VQ-VAE) developed for protein-localization imaging. Rather than transferring published OpenCell weights---whose protein-identity pretext objective would collapse distinct alleles of the same gene---we train Cytoself from scratch on MisLocus using the allele identifier as the classification pretext label. Following the original Cytoself protocol, we use native-scale $128\times128$ crops of GFP and DNA stacked with a derived nuclear-distance image (Euclidean distance transform of an Otsu-thresholded DNA mask scaled by $0.01$; nonnegative and zero outside the mask, rather than signed as in the original paper). We apply no per-crop intensity normalization or illumination correction before the encoder and restrict augmentation to $90^\circ$ rotations and horizontal or vertical flips.

\paragraph{Training and embedding extraction.}
We train Cytoself across all six batches on the shared T1/T2/T3 split (Appendix~\ref{app:representations:training_split}) using a two-stage hierarchical VQ-VAE, Adam optimization (learning rate $10^{-3}$), batch size 64, up to 20 epochs, early stopping on T3 validation, and learning-rate reduction on plateau (converging before the epoch cap). After freezing the encoder, we extract per-cell embeddings across all QC-passed cells: the 1,024-dimensional flattened second-stage vector code (\texttt{global}, capturing coarse spatial organization), the 512-dimensional first-stage codebook-index histogram (\texttt{spectrum}, capturing local texture), and their 1,536-dimensional concatenation (\texttt{combined}). All reported Cytoself results use \texttt{combined}.

\subsubsection{Frozen SubCell}
\label{app:representations:subcell_portable}

\paragraph{Model variants and channel mapping.}
SubCell is a Vision Transformer pretrained on Human Protein Atlas (HPA) microscopy images using masked-image modeling (MAE) and protein-supervised contrastive (ViT) objectives~\citep{Gupta2025_biorxiv}; each checkpoint outputs a 1,536-dimensional cell embedding via attention pooling. SubCell expects HPA's RYBG channel convention: red (microtubules), yellow (endoplasmic reticulum), blue (nuclei), and green (protein). We map MisLocus stains to their closest functional analogs---AGP to red, Mito to yellow, DNA to blue, and GFP to green---and reuse this exact mapping for both frozen and fine-tuned SubCell so the two regimes differ only by weight adaptation.

\paragraph{Shared SubCell inference preprocessing.}
Because SubCell was pretrained at a finer physical pixel size than MisLocus, each $128\times128$ crop is cast to floating point, bilinearly resized to $955\times955$ (matching the MisLocus-to-HPA pixel-size ratio), center-cropped to $448\times448$, and min--max normalized jointly across supplied channels and spatial positions per cell (Appendix~\ref{app:validation:intensity} compares this per-cell scaling against a fixed per-plate scale). This preserves the pretrained patch-level physical scale rather than directly resizing $128\times128$ to $448\times448$.

\paragraph{Evaluated frozen checkpoints.}
We extract frozen embeddings across all QC-passed cells for the three-channel (RBG: AGP, DNA, GFP) ViT and MAE checkpoints---the best-performing protein-localization configuration reported for SubCell---as well as the two-channel (DNA, GFP) and four-channel (RYBG) ViT and MAE checkpoints to isolate channel effects.

\subsubsection{Fine-tuned SubCell}
\label{app:representations:subcell_finetuned}

\paragraph{Objectives and training data.}
To adapt SubCell to MisLocus imaging conditions under matched input conventions, we fine-tune four-channel ViT and MAE models initialized from their HPA-pretrained encoder and gated-attention pool on the shared T1/T2/T3 split (Appendix~\ref{app:representations:training_split}), grouping cells by allele identity (reference or variant protein) for the allele-supervised contrastive objective. The MAE model combines masked patch-normalized reconstruction (25\% patch masking on the first view, unmasked second view), cell-level contrastive loss, and allele-supervised contrastive loss; the ViT model uses allele-supervised contrastive loss without masking or reconstruction. Both models also train a detached auxiliary cross-entropy allele probe whose loss does not backpropagate through the encoder or pool; decoders, projectors, and probes are initialized anew. We fine-tune two-channel (DNA, GFP) and three-channel (AGP, DNA, GFP) ViT and MAE models with the identical recipe and seed.

\paragraph{Augmentation, optimization, and extraction.}
For each cell, we sample two views with independent flips and affine or perspective transforms, applying intensity augmentations (random non-GFP channel drop, GFP rescaling, brightness/contrast jitter, blur or sharpen, Gaussian noise, and random erasing, without post-clipping or renormalization) to the second view for MAE and both views for ViT. Both models train in single-precision floating point (FP32) using AdamW with a peak learning rate of $5\times10^{-5}$, a 5-pass warmup, and linear decay over 100 sampling passes (9,700 updates). Weight decay is $0.05$ on eligible encoder and decoder parameters, $0$ on biases and one-dimensional parameters, and $0.01$ on the pool, projectors, and probe, with global gradient-norm clipping at 1 and no cell or object masking. Every 10 passes, we select checkpoints by macro one-versus-rest average precision for allele identity on a fixed T3 validation subset (seed-42 checkpoints chosen before T4 extraction). We then freeze the selected encoder and gated-attention pool and apply the shared SubCell inference preprocessing above (without augmentation or masking) to all 3,332,309 QC-passed cells across T1--T4, exporting one 1,536-dimensional FP32 embedding per cell.

\subsubsection{MorphEM}
\label{app:representations:morphem}

MorphEM~\citep{Agrawal2026_iclr} is a frozen ViT-S/16 foundation model pretrained with DINO on single-channel microscopy images. We embed each channel of a crop independently (bag of channels) using MorphEM's preprocessing---per-crop scaling to $[0,255]$, saturation noise, per-image standardization, and bilinear resizing to $224\times224$---and concatenate the four 384-dimensional class (CLS) tokens. We evaluate the GFP-only block (384 dimensions, isolating protein-channel signal), the full four-channel concatenation (\texttt{ALL}, 1,536 dimensions), and the non-GFP concatenation (DNA, AGP, and Mito; context-only setting of Appendix~\ref{app:validation:channels}).

\subsubsection{DINOv3}
\label{app:representations:dinov3}

DINOv3~\citep{simeoni2025dinov3} is a frozen general-purpose encoder pretrained on natural images. We evaluate the public \texttt{timm} checkpoint \texttt{vit\_small\_patch16\_dinov3.lvd1689m} (ViT-S/16, 21.6M parameters) under the same bag-of-channels protocol as MorphEM. Each channel is scaled to $[0,1]$ by its per-crop maximum, replicated across three RGB channels, bilinearly resized to $224\times224$, and ImageNet-normalized, yielding GFP-only (384 dimensions), \texttt{ALL}-channel (1,536 dimensions), and context-only (DNA, AGP, and Mito) embeddings from the CLS tokens.

\subsubsection{Trivial baselines}
\label{app:representations:baselines}

Two non-image-representation baselines test what can be detected without morphology or localization features. The intensity-only baseline uses per-cell mean stain intensity (\texttt{Cells\_Intensity\_MeanIntensity\_<channel>}, restored from per-plate RobustMAD-normalized CellProfiler features before feature selection) for the protein channel (GFP, one feature), context stains (DNA, AGP, and Mito), or all four channels (ALL). The cell-count baseline is the number of QC-passed cells in each cell's imaging site. Neither baseline undergoes learned-embedding preprocessing. For GFP intensity alone and for cell count, we report only XGBoost results because cosine retrieval on a single scalar feature is uninformative.

\subsubsection{Shared preprocessing for learned embeddings}
\label{app:representations:embedding_preprocessing}

All learned embeddings (Cytoself, frozen and fine-tuned SubCell, MorphEM, and DINOv3) pass through a unified post-extraction pipeline mirroring CellProfiler preprocessing (minimum 20 cells per well, missing-value filtering, and per-plate RobustMAD normalization clipped to $\pm 100$) with two adaptations for learned feature geometry. First, instead of MAD or coefficient-of-variation filters---which would discard sparse yet informative dimensions such as Cytoself codebook histograms whose median and MAD can be zero---we remove dead dimensions with a batch-wide standard-deviation threshold. Second, we prune redundant dimensions with a single-pass correlation filter across all embedding dimensions. Applying identical post-processing across all learned models ensures downstream differences are not driven by representation-specific normalization; we also retain unprocessed variants for sensitivity analyses.

\subsubsection{Compute resources}
\label{app:compute_resources}

All representation training, embedding extraction, and downstream benchmarking ran on a single compute node with 4 NVIDIA H100 NVL GPUs (93~GiB each), starting from QC-passed single-cell crops. Training Cytoself from scratch on the $\sim$1.66 million T1+T2 crops (batch size 64, up to 20 epochs) converged at epoch~10 in $\sim$7 hours on 1 GPU. The two four-channel SubCell fine-tuning runs (ViT and MAE) each took $\sim$3.8 hours on 2 GPUs with distributed data parallelism (3.8 hours wall-clock when run concurrently). Extracting frozen SubCell embeddings across all 3,332,309 QC-passed cells (half-precision FP16, $448\times448$, batch size 128) took $\sim$2 hours sharded across 4 GPUs for the evaluated checkpoints. Downstream XGBoost sweeps (fold-parallel across 4 GPUs) required 1--25 minutes per batch (median $\sim$14 minutes, or $\sim$1.5 hours across all six batches per representation). Full end-to-end reproduction from single-cell crops takes roughly 1--2 days on this node, whereas \texttt{mislocus-paper} reproduces all manuscript figures and tables directly from the released results.

\subsection{Evaluation protocols}
\label{app:evaluation_protocols}
\subsubsection{Overview of evaluation protocols}
\label{app:evaluation}

This section defines the shared evaluation protocols along the three axes introduced in Section~\ref{sec:dataset:evaluation}: reference--variant mislocalization detection, clinical agreement, and reference-protein localization structure. All evaluations operate on the shared QC-passed cell manifest, curated pairs, control conditions, and replicate-aware splits (Appendix~\ref{app:dataset_preprocessing}), and we run each evaluation independently for every feature channel or embedding configuration exposed by a representation (Appendix~\ref{app:representations}).

\paragraph{Benchmark output and evaluation.}
For each representation, MisLocus computes a continuous imaging phenotype score for every reference--variant pair: held-out XGBoost AUROC (supervised) or copairs \texttt{mAP\_norm} (unsupervised phenotypic activity, PA). We evaluate these continuous scores with threshold-free metrics against independent references: expert mislocalization calls for the 64 overlapping variants visually annotated by \citet{Lacoste2024_39353438} (9 mislocalized, scored by AUROC and average precision, AP), blinded visual mislocalization labels on 24 held-out genes (Appendix~\ref{app:validation:blinded_scoring}), and within-gene ClinVar and sequence-based variant-effect predictor labels. We report these variant-level evaluations alongside HPA reference-localization retrieval as a unified profile rather than a single ranking (Tables~\ref{tab:xgb_hit_rates_t4_gfp} and~\ref{tab:predictors}, Figure~\ref{fig:axis3_hpa}). Replicate-matched controls also calibrate binary hit calls at a specified false-positive rate (Table~\ref{tab:xgb_hit_rates_t4_gfp}); because hit counts conflate signal with control noise and thresholding, they are reported for screening reference rather than model comparison (Appendix~\ref{app:supp_results:hit_calls}).

\paragraph{Scope of the mislocalization phenotype.}
The imaging phenotype score captures any reproducible, variant-induced change in the tagged protein's image profile relative to its paired reference beyond technical variation across replicate control wells. We refer to this phenotype as \textit{mislocalization} because the signal is biological rather than technical, is primarily carried by the protein channel, and most clearly reflects shifts in subcellular distribution (Appendix~\ref{app:validation:evidence}). Accompanying changes in protein abundance, aggregation, and general cell morphology can also contribute and are not separated in this benchmark.

\subsubsection{Held-out technical-replicate evaluation}
\label{app:evaluation:heldout_split}

The standard MisLocus track benchmarks whether image representations capture reproducible reference--variant imaging phenotypes across independently prepared physical plates (generalization to unseen genes is evaluated separately in Appendix~\ref{app:validation:heldout_genes}). Building on the deterministic T1--T4 technical-replicate split (Appendix~\ref{app:representations:training_split}), we use T1--T3 for classifier training and T4 for testing. In retrieval, T4 supplies the queries.

In the supervised paradigm, an XGBoost classifier~\citep{Chen2016XGBoost} serves solely as a downstream evaluator. For each reference--variant pair and representation channel, we train the classifier on the non-T4 replicate plates (T1--T3) of the same platemap and evaluate it on cells from the matched T4 plate, testing whether separation learned on replicate plates generalizes to an independently prepared and imaged replicate.

In the unsupervised paradigm, no classifier is trained. For parity with the supervised held-out split, we compute \texttt{mAP\_norm} over T4 queries only: each query is a T4 variant profile, its positives are profiles of the same variant on the other plates of the batch (including T1--T3), and its negatives are paired reference profiles on the query's T4 plate.

\subsubsection{Reference--variant mislocalization detection}
\label{app:evaluation:variant}

Only variants retaining a matched reference protein in the same imaging batch after quality control are eligible for paired evaluation; variants without a same-batch retained reference are excluded here but remain available for representation learning and non-paired analyses.

\paragraph{Supervised XGBoost imaging phenotype score.}
For each eligible reference--variant pair, representation channel, batch, and fold, we train a binary XGBoost classifier on single-cell profiles using a logistic objective, 150 boosted trees, learning rate 0.05, the histogram tree method, and \texttt{scale\_pos\_weight} set to the training negative-to-positive class ratio.

Each pair requires at least 50 cells per side in a batch. We train each T4 classifier on all available T1--T3 plates of its platemap (requiring at least two) and test on T4, requiring both classes in each split and at least 50 training and 10 test cells overall. We skip folds whose training imbalance exceeds $100{:}1$ and average held-out T4 AUROC over classifiers with training imbalance at most $5{:}1$ to limit cell-count and sampling artifacts. We apply identical eligibility filters to the control comparisons setting hit thresholds. Sensitivity to a $3{:}1$ imbalance cap, requiring all three training plates, and unfiltered controls is reported in Appendix~\ref{app:supp_results:hit_rules}.

\paragraph{Unsupervised \texttt{mAP\_norm} imaging phenotype score.}
Unsupervised PA retrieval requires at least 50 cells per variant and a paired reference in the same batch. To test whether variant and reference profiles separate directly by cosine similarity without per-variant classifier training, we aggregate single-cell profiles to per-imaging-site median profiles (reducing single-cell noise while preserving well and plate structure) and rank profiles by cosine similarity in the copairs retrieval framework~\citep{Kalinin2025Copairs}. Using the T4 query, positive, and negative rules above, we assign unique reference indices so copairs does not construct reference--reference positives.

For each query, copairs rescales average precision so that its analytical expectation under random ranking is 0 and perfect retrieval scores 1. We use 10,000 permutations (\texttt{seed=42}) to estimate variant $p$-values and apply the Benjamini--Hochberg (BH) correction at $\alpha=0.05$. The per-variant score is the mean \texttt{mAP\_norm} across the variant's T4 queries per batch, averaged across scored batches; the BH-corrected $p$-value supplies the significance criterion for unsupervised hits below. When averaging \texttt{mAP\_norm} across variants (or HPA locations), we floor each per-variant (or per-location) value at 0 so below-random retrieval counts as no signal rather than negative signal; a null representation therefore averages slightly above 0. Rank-based metrics (expert AUROC and AP, within-gene ClinVar) use unfloored scores, which flooring would only tie.

\paragraph{Control-null calibration and hit calling.}
A high imaging phenotype score from either the supervised or unsupervised regime does not by itself establish variant-induced mislocalization, because both classifiers and nearest-neighbor retrieval can separate replicate wells through technical variation. We therefore calibrate hit calls against batch-, representation-, and channel-matched empirical control-null distributions constructed from same-allele replicate control wells (Appendix~\ref{app:dataset_preprocessing:data_curation}), which preserve plate, well-position, and staining variation without a variant-induced localization change. For PA control calibration, we retain negative- and positive-control alleles with at least three eligible well positions on the same platemap (each having at least 50 cells pooled across T1--T4 in the batch); each position serves in turn as the pseudo-variant against the remaining positions of the same allele, averaged over its supported T4 queries. We apply BH correction jointly to variants within each batch, representation, and channel; each control unit is evaluated in its own single-test family, so its adjusted $p$-value equals its raw $p$-value.

For a variant scored in $k$ batches, we set the per-batch hit threshold to the $0.95^{1/k}$ quantile of the batch control-null distribution (\v{S}id\'ak correction; $0.9747$ for $k=2$, targeting a 5\% per-variant false-hit rate), computed separately for AUROC and \texttt{mAP\_norm}:

\emph{Supervised hit:} a reference--variant pair passes in a batch when its held-out AUROC exceeds the batch control-null AUROC threshold.

\emph{Unsupervised hit:} a variant passes in a batch when (i) its \texttt{mAP\_norm} exceeds the batch control-null \texttt{mAP\_norm} threshold \emph{and} (ii) its BH-corrected \texttt{mAP\_norm} permutation $p$-value is below $0.05$.

Reporting both definitions distinguishes discriminative signal recoverable by a classifier from signal already separated directly by cosine similarity in embedding space. Under the primary \v{S}id\'ak rule, a variant is called a hit if it passes in at least one scored batch (observed rates in Appendix~\ref{app:supp_results:hit_calls}); a stricter rule requiring a pass in both batches of every complete replicate pair is evaluated as a sensitivity analysis (Appendix~\ref{app:supp_results:hit_rules}). Validating calibration directly on control units yields in-sample false-hit rates of 3.6--4.2\% under XGBoost and 3.8--7.6\% under PA across image settings, and 7.8--11.4\% (15 settings) when holding out each of the five control genes in turn.

\paragraph{Gene-balanced reporting.}
Because one reference gene can contribute many variants (CCM2 alone contributes 16\%), we report each metric both pooled over variants and macro-averaged over reference genes, with 95\% confidence intervals from 2,000 gene-bootstrap resamples (1,000 resamples with seed 0 for blinded-label AUROC). Clinical agreement is measured within genes (Appendix~\ref{app:evaluation:clinical}) and reported both pooled over all pathogenic--benign pairs and as the mean of per-gene AUROCs.

\paragraph{Variant sets.}
Unless stated otherwise, all analyses use all available variants (980 XGBoost, 993 PA). We report gene-balanced imaging scores and pool same-gene pairs for the ClinVar comparison (511 XGBoost and 522 PA variants labeled pathogenic or benign; 32 genes with both classes) and the sequence-predictor comparison. The strict both-batch rule (Table~\ref{tab:supp_hit_rules}, Appendix~\ref{app:supp_results:hit_rules}) uses variants scored in both batches of a biological-replicate pair (892 XGBoost, 912 PA). Intensity-matched analyses use variants retaining enough cells after matching (929/924 for GFP matching, or 707/686 for four-channel matching, XGBoost/PA).

\subsubsection{Clinical agreement}
\label{app:evaluation:clinical}

The clinical-agreement axis tests whether continuous imaging phenotype scores are larger for variants annotated or predicted to be pathogenic than for benign variants, without using clinical labels to set hit thresholds.

\paragraph{ClinVar grouping and continuous-score comparison.}
We require duplicate annotations for each variant to agree on the cleaned ClinVar label. We collapse ClinVar assertions into two classes by merging Pathogenic and Likely Pathogenic into Pathogenic and Benign and Likely Benign into Benign, excluding conflicting, uncertain, and missing assertions. Treating Pathogenic as the positive class, we compare per-variant XGBoost AUROC or PA \texttt{mAP\_norm} between groups via two-sided Mann--Whitney $U$ tests with BH correction across settings.

\paragraph{Within-gene AUROC.}
Because pathogenic and benign variants are unevenly distributed across genes, our primary clinical metric compares variants only within the same gene: the within-gene AUROC is the fraction of same-gene pathogenic--benign pairs in which the pathogenic variant receives the higher imaging score (ties count 0.5), pooled over all genes containing both classes. We assess significance by permuting labels within each gene with BH correction across settings. Table~\ref{tab:supp_hits_detail} also reports the gene-balanced mean of per-gene AUROCs tested under the same permutations.

\paragraph{Variant-effect predictor agreement.}
We repeated the within-gene analysis using four sequence-based variant-effect predictors from dbNSFP v5.0a. For each predictor, we required all annotation rows for a variant to agree on the raw value before binarization. We excluded missing or conflicting values. We grouped AlphaMissense P and LP calls as pathogenic and B and LB calls as benign, excluding ambiguous calls. For ESM-1b, we used the damaging (D) and tolerated (T) calls. For REVEL and MutPred (\texttt{MutPred\_score}), we classified scores $\geq 0.5$ as predicted pathogenic and lower scores as predicted benign. These analyses measure agreement with sequence-based predictions.

\subsubsection{Reference-localization structure}
\label{app:evaluation:hpa}

Using reference proteins only (excluding variant alleles), this axis tests whether each representation places reference proteins sharing a canonical Human Protein Atlas (HPA) subcellular localization closer in feature space than proteins sharing none.

\paragraph{Reference-protein consensus profiles.}
For each representation and channel, we pool QC-passed T4 reference cells across all six batches and take the feature-wise median per protein to construct one consensus profile per reference protein. For CellProfiler, where feature selection varies slightly by batch, we retain only feature columns present across the relevant batches before constructing consensus profiles.

\paragraph{HPA label curation.}
We retain reference proteins with at least one HPA location annotation of reliability Approved or higher and score every location annotated to at least two reference proteins. Because HPA annotations reflect endogenous localization whereas MisLocus uses overexpression, we treat these labels as coarse compartment references rather than exact single-label ground truth.

\paragraph{Multi-label \texttt{mAP\_norm} retrieval.}
We evaluate reference-localization structure using multi-label \texttt{mAP\_norm} retrieval on the reference-protein consensus matrix: positive pairs are distinct proteins sharing at least one HPA location label, and negative pairs share no HPA label. We compute average precision per reference protein and aggregate by HPA location, assessing significance via 10,000 permutations (seed 42) and BH correction across all 27 HPA locations annotated to at least two reference proteins. The primary HPA heatmap and summary table report the 21 locations annotated to at least three reference proteins.

\subsubsection{Implementation and reproducibility}
\label{app:evaluation:implementation}

Permutation tests use 10,000 draws (\texttt{seed=42}) for variant PA and HPA retrieval, 1,000 draws (\texttt{seed=42}) per PA control, and 2,000 draws (\texttt{seed=0}) for within-gene ClinVar and sequence-predictor tests, with BH correction at $\alpha=0.05$ within each stated family of tests (uncorrected tests in Table~\ref{tab:val_heldout_profile} are explicitly marked). Hit thresholds use the \v{S}id\'ak adjustment across batches. All evaluation code, configurations, and file-level checksums are provided in the released \texttt{mislocus} package, \texttt{mislocus-paper} repository, and Hugging Face dataset (Reproducibility statement).

\subsubsection{Evaluating a new representation}
\label{app:benchmark_protocol}

A new representation is evaluated in three standardized tracks, each with fixed splits, metrics, and reference baselines.

\textbf{(1) Standard evaluation.} The representation embeds all QC-passed cells; if trained on MisLocus images, it uses only T1 and T2 for training and T3 for validation (Appendix~\ref{app:representations:training_split}). Supervised XGBoost classifiers train on T1--T3 and test on T4, and PA retrieval queries T4 variant profiles (Appendix~\ref{app:evaluation:heldout_split}). The reported profile matches Tables~\ref{tab:xgb_hit_rates_t4_gfp} and~\ref{tab:predictors} and Figure~\ref{fig:axis3_hpa}: gene-balanced score, AUROC and AP against the 64 expert-labeled variants, within-gene AUROC against ClinVar and the four sequence-based predictors, HPA localization retrieval on T4 reference cells, and calibrated hit calls with their control hit rate.

\textbf{(2) Held-out genes.} A representation trained on MisLocus images is retrained without any cell of the 24 held-out genes (162 variants, containing all 9 expert-called mislocalizations; full gene list and stratified selection rule in Appendix~\ref{app:representations:heldout_genes}). The profile is reported separately on held-out and seen genes alongside agreement with the blinded visual labels on these genes (Appendix~\ref{app:validation:blinded_scoring}). Frozen representations are evaluated on the same genes for comparison.

\textbf{(3) Confound-controlled evaluation.} Reference and variant cells are matched on plate-normalized GFP intensity, and the same comparisons are repeated on random subsets of equal size (Appendix~\ref{app:validation:intensity}); any shift appearing under matching but not random subsampling reflects intensity. Representations using channels beyond GFP also report GFP-based and context-only ablations (Appendix~\ref{app:validation:channels}).

\textbf{Reference baselines.} Each evaluation also reports the intensity-only baselines (protein channel, all channels, and context stains) and the cell-count baseline where defined (Appendix~\ref{app:representations:baselines}). In MisLocus, these baselines reach hit rates comparable to learned representations while agreeing with expert, clinical, and sequence-based labels no better than the weakest image representation (Tables~\ref{tab:xgb_hit_rates_t4_gfp} and~\ref{tab:predictors}).

\subsection{Supplementary analyses}
\label{app:supplementary_results}
This section provides supplementary analyses ordered along the three evaluation axes in the main text. We first expand Axis~1 (reference--variant mislocalization detection) with calibrated hit calls and scores across all settings, sensitivity to the hit rule, empirical control-null distributions, CellProfiler feature-attribution diagnostics, cross-representation agreement, and top-$K$ feature retrieval. We then expand Axis~2 (clinical and sequence-based variant-effect predictor agreement) and Axis~3 (reference-localization structure).

\subsubsection{Hit calls and scores for all settings}
\label{app:supp_results:hit_calls}

For screening, continuous variant-effect scores are converted into binary hit calls using the batch-matched \v{S}id\'ak control-null rule (Appendix~\ref{app:evaluation:variant}; Batch~13 distributions in Appendix~\ref{app:supp_results:control_null}). Across image settings, 3.6--4.2\% of XGBoost control comparisons and 3.8--7.6\% of PA control comparisons are called hits in-sample; with 24--72 controls per batch, one or two always lie above the 97.5th percentile ($k=2$), so PA in-sample rates slightly exceed the nominal 5\% and out-of-sample rates are higher (Appendix~\ref{app:evaluation:variant}). Table~\ref{tab:supp_hits_detail} reports pooled and gene-balanced hit rates, continuous scores, and within-gene ClinVar agreement for every setting (hit precision against expert calls is in Table~\ref{tab:xgb_hit_rates_t4_gfp}). Weighting each reference gene equally rather than each pathogenic--benign comparison gives within-gene ClinVar AUROC of 0.71--0.83 for image settings under XGBoost while keeping the trivial baselines lower (0.48--0.62).

We do not use hit counts to compare representations: they conflate variant signal with each representation's control noise and threshold, intensity-only features reach hit rates comparable to learned representations (23--27\% under XGBoost), and across the 19 image settings XGBoost hit-rate rankings correlate with neither expert-label agreement, clinical agreement, nor localization structure ($|\rho|\le 0.26$). PA hit rates track external agreement more closely but fall near zero for CellProfiler, reflecting retrieval geometry as much as variant signal.

\begin{table*}[!htbp]
\centering
\tiny
\caption{\textbf{Calibrated hit calls and scores, pooled and gene-balanced.} All available variants (980 XGBoost, 993 PA). \emph{Hits}: \v{S}id\'ak any-batch hit rate, pooled and gene-balanced with gene-bootstrap 95\% CI, and hit rate of control comparisons. \emph{Score}: AUROC (XGBoost) or \texttt{mAP\_norm} floored at 0 (PA), pooled and gene-balanced (Appendix~\ref{app:evaluation:variant}). \emph{ClinVar}: within-gene AUROC on all available variants, weighted by pathogenic-versus-benign comparisons as in Table~\ref{tab:predictors_pa} / gene-balanced (mean of per-gene AUROCs over the 32 genes with both classes); $^{*}$two-sided within-gene permutation test, BH $q<0.05$ over all settings of the task, separately for each weighting. n/m: not meaningful (retrieval on a single feature); --: no PA score.}
\label{tab:supp_hits_detail}
\begingroup
\setlength{\tabcolsep}{3pt}
\resizebox{\textwidth}{!}{%
\begin{tabular}{l|rrrrrr|rrrrrr}
\toprule
 & \multicolumn{6}{c|}{XGBoost} & \multicolumn{6}{c}{PA} \\
\cmidrule(lr){2-7} \cmidrule(lr){8-13}
 & \multicolumn{3}{c}{Hits (\%)} & \multicolumn{2}{c}{Score (AUROC)} & ClinVar within gene & \multicolumn{3}{c}{Hits (\%)} & \multicolumn{2}{c}{Score (\texttt{mAP\_norm})} & ClinVar within gene \\
\cmidrule(lr){2-4} \cmidrule(lr){5-6} \cmidrule(lr){8-10} \cmidrule(lr){11-12}
Setting & Pooled [CI] & Gene-balanced [CI] & Control & Pooled & Gene-balanced & weighted / gene-balanced & Pooled [CI] & Gene-balanced [CI] & Control & Pooled & Gene-balanced & weighted / gene-balanced \\
\midrule
\multicolumn{13}{l}{\textit{Adapted (trained or fine-tuned on MisLocus images)}} \\
SC ft/ViT & 33 [25--43] & 32 [25--38] & 4.2 & 0.810 & 0.808 & 0.71$^{*}$ / 0.75$^{*}$ & 29 [23--36] & 31 [24--38] & 6.1 & 0.444 & 0.398 & 0.69$^{*}$ / 0.80$^{*}$ \\
SC ft/MAE & 37 [29--46] & 34 [27--41] & 4.2 & 0.803 & 0.799 & 0.71$^{*}$ / 0.78$^{*}$ & 31 [24--39] & 34 [27--40] & 6.1 & 0.434 & 0.394 & 0.68$^{*}$ / 0.74$^{*}$ \\
SC ft 3ch/ViT & 27 [19--37] & 31 [24--38] & 4.2 & 0.777 & 0.772 & 0.75$^{*}$ / 0.82$^{*}$ & 27 [21--35] & 32 [25--39] & 6.1 & 0.405 & 0.366 & 0.67$^{*}$ / 0.77$^{*}$ \\
SC ft 2ch/ViT & 38 [27--51] & 46 [39--53] & 4.2 & 0.759 & 0.752 & 0.76$^{*}$ / 0.77$^{*}$ & 34 [25--45] & 40 [33--46] & 6.8 & 0.426 & 0.401 & 0.69$^{*}$ / 0.75$^{*}$ \\
SC ft 3ch/MAE & 26 [18--36] & 31 [24--38] & 4.2 & 0.776 & 0.767 & 0.76$^{*}$ / 0.83$^{*}$ & 28 [22--36] & 32 [25--38] & 6.1 & 0.416 & 0.374 & 0.69$^{*}$ / 0.78$^{*}$ \\
SC ft 2ch/MAE & 40 [29--53] & 46 [40--53] & 4.2 & 0.766 & 0.757 & 0.75$^{*}$ / 0.79$^{*}$ & 34 [26--45] & 41 [34--48] & 6.1 & 0.437 & 0.402 & 0.67$^{*}$ / 0.75$^{*}$ \\
Cytoself & 43 [33--55] & 51 [44--59] & 4.2 & 0.698 & 0.695 & 0.72$^{*}$ / 0.74$^{*}$ & 16 [13--20] & 17 [13--22] & 4.5 & 0.232 & 0.199 & 0.67$^{*}$ / 0.69$^{*}$ \\
\midrule
\multicolumn{13}{l}{\textit{Frozen (pretrained or engineered, no MisLocus training)}} \\
SC frozen 4ch/ViT & 27 [18--37] & 28 [22--35] & 4.2 & 0.783 & 0.784 & 0.70$^{*}$ / 0.74$^{*}$ & 28 [22--35] & 30 [23--37] & 6.8 & 0.379 & 0.352 & 0.67$^{*}$ / 0.72$^{*}$ \\
SC frozen 4ch/MAE & 25 [18--35] & 27 [21--34] & 4.2 & 0.769 & 0.770 & 0.70$^{*}$ / 0.81$^{*}$ & 27 [21--35] & 29 [23--36] & 6.8 & 0.367 & 0.344 & 0.66$^{*}$ / 0.72$^{*}$ \\
SC frozen 3ch/MAE & 23 [15--33] & 28 [21--34] & 4.2 & 0.742 & 0.742 & 0.75$^{*}$ / 0.81$^{*}$ & 30 [23--37] & 33 [26--40] & 6.8 & 0.362 & 0.340 & 0.68$^{*}$ / 0.75$^{*}$ \\
SC frozen 3ch/ViT & 19 [13--29] & 24 [18--31] & 4.2 & 0.743 & 0.743 & 0.74$^{*}$ / 0.74$^{*}$ & 29 [22--35] & 30 [23--36] & 6.8 & 0.354 & 0.317 & 0.67$^{*}$ / 0.80$^{*}$ \\
SC frozen 2ch/ViT & 35 [24--47] & 42 [36--50] & 4.2 & 0.729 & 0.728 & 0.75$^{*}$ / 0.77$^{*}$ & 34 [27--42] & 36 [30--43] & 6.8 & 0.390 & 0.353 & 0.68$^{*}$ / 0.76$^{*}$ \\
SC frozen 2ch/MAE & 37 [27--49] & 43 [36--50] & 4.2 & 0.737 & 0.736 & 0.75$^{*}$ / 0.79$^{*}$ & 31 [23--41] & 38 [32--45] & 6.8 & 0.390 & 0.367 & 0.68$^{*}$ / 0.73$^{*}$ \\
MorphEM ALL & 19 [12--28] & 22 [16--28] & 4.2 & 0.760 & 0.762 & 0.69$^{*}$ / 0.80$^{*}$ & 15 [8--24] & 17 [12--22] & 7.6 & 0.253 & 0.255 & 0.59 / 0.61 \\
MorphEM GFP & 37 [26--50] & 46 [39--54] & 4.2 & 0.715 & 0.728 & 0.75$^{*}$ / 0.78$^{*}$ & 27 [18--39] & 35 [28--42] & 7.6 & 0.339 & 0.359 & 0.65$^{*}$ / 0.74$^{*}$ \\
DINOv3 ViT-S ALL & 25 [17--35] & 30 [23--37] & 4.2 & 0.760 & 0.756 & 0.67$^{*}$ / 0.77$^{*}$ & 14 [8--22] & 19 [14--25] & 5.3 & 0.272 & 0.268 & 0.59 / 0.59 \\
DINOv3 ViT-S GFP & 41 [30--54] & 50 [43--57] & 4.2 & 0.725 & 0.728 & 0.72$^{*}$ / 0.76$^{*}$ & 26 [16--37] & 33 [27--40] & 6.1 & 0.346 & 0.357 & 0.65$^{*}$ / 0.75$^{*}$ \\
CellProfiler ALL & 37 [30--46] & 35 [29--41] & 3.6 & 0.800 & 0.768 & 0.68$^{*}$ / 0.73$^{*}$ & 3 [0--7] & 1 [0--3] & 3.8 & 0.102 & 0.076 & 0.53 / 0.63$^{*}$ \\
CellProfiler GFP & 22 [17--29] & 24 [18--30] & 4.2 & 0.801 & 0.785 & 0.72$^{*}$ / 0.71$^{*}$ & 4 [1--8] & 4 [2--6] & 3.8 & 0.116 & 0.106 & 0.59 / 0.64$^{*}$ \\
\midrule
\multicolumn{13}{l}{\textit{Trivial baselines}} \\
Intensity GFP & 27 [20--37] & 36 [29--42] & 3.6 & 0.622 & 0.627 & 0.65$^{*}$ / 0.61 & n/m & n/m & n/m & n/m & n/m & n/m \\
Intensity ALL & 23 [16--32] & 20 [15--26] & 3.6 & 0.700 & 0.697 & 0.59 / 0.62 & 35 [22--47] & 17 [13--22] & 7.6 & 0.289 & 0.210 & 0.55 / 0.62$^{*}$ \\
Intensity context & 26 [18--34] & 18 [13--23] & 4.2 & 0.629 & 0.621 & 0.52 / 0.60 & 26 [16--33] & 15 [11--20] & 6.1 & 0.202 & 0.172 & 0.48 / 0.57 \\
Cell count (site) & 8 [5--12] & 13 [9--18] & 3.6 & 0.556 & 0.566 & 0.52 / 0.48 & -- & -- & -- & -- & -- & -- \\
\bottomrule
\end{tabular}}
\endgroup

\end{table*}

\subsubsection{Sensitivity to the hit rule}
\label{app:supp_results:hit_rules}

We compared three hit-calling rules evaluated from the same underlying classifier and retrieval records (Table~\ref{tab:supp_hit_rules}): (i) the primary \emph{\v{S}id\'ak rule} (any-batch pass above the $0.95^{1/k}$ control quantile, XGBoost imbalance cap $5{:}1$, at least two of T1--T3 training plates, controls filtered identically to variants); (ii) a \emph{lenient rule} (any-batch pass above the 95th control percentile, $3{:}1$ imbalance cap, all three training plates required, unfiltered controls); and (iii) a \emph{strict rule} restricted to variants scored in both batches of at least one biological-replicate pair (892 XGBoost and 912 PA variants). A strict hit must exceed the 95th percentile of the batch control distribution in both batches of every complete pair. PA also requires within-batch BH significance in each of these batches.

Comparing the lenient and \v{S}id\'ak rules shows that continuous scores are essentially independent of the hit rule. The \v{S}id\'ak rule expands XGBoost coverage from 931--932 to 980 variants while changing gene-balanced XGBoost scores by at most 0.003, and PA scores are unchanged. Control hit rates tighten from 6--10\% (lenient) to 3.6--4.2\% (\v{S}id\'ak) under XGBoost and from 5--13\% to 4--8\% under PA, while hit-rate rankings across settings barely shift (Kendall $\tau = 0.94$ under XGBoost and $0.89$ under PA across the nine settings of Table~\ref{tab:val_intensity_controls}; $0.85$ and $0.87$ across all settings). Hit rates, precision, and---through the scored variant set---expert AUROC (by up to 0.04 across image settings) do depend on the rule.

Under the strict both-batch rule, hit rates decrease for every representation due to both paired availability and the stricter criterion, but the decline is strongly representation-dependent (Table~\ref{tab:supp_hit_rules}). On complete pairs, CellProfiler retains only 49--53\% of its \v{S}id\'ak-rule XGBoost hits under the strict rule, compared with 54--85\% for the learned representations, indicating that a larger share of CellProfiler hit calls are batch-specific under control-null calibration.

\begin{table*}[!htbp]\centering\tiny
\caption{\textbf{Lenient, \v{S}id\'ak, and strict hit rules across all settings.} Each cell gives the lenient / \v{S}id\'ak value on all available variants, and for hits and control hits also the strict value (a hit in both batches of every complete pair, evaluated on 892 XGBoost and 912 PA variants). XGBoost: variants scored, gene-balanced mean AUROC, hit rate, control hit rate under the same rule, share of \v{S}id\'ak hits on complete pairs retained under the strict rule (Kept), AUROC against the expert calls of \citet{Lacoste2024_39353438}, positives called (of 9), and within-gene ClinVar AUROC. PA scores are identical under both rules, so only hit rate and control hit rate change. n/m: not meaningful (retrieval on a single feature); --: no PA score.}
\label{tab:supp_hit_rules}
\resizebox{\textwidth}{!}{\begingroup
\setlength{\tabcolsep}{3pt}
\begin{tabular}{l|llllllll|ll}
\toprule
 & \multicolumn{8}{c|}{XGBoost} & \multicolumn{2}{c}{PA} \\
Setting & Variants & Score & Hits \% & Ctrl \% & Kept \% & Expert AUROC & Called & ClinVar & Hits \% & Ctrl \% \\
\midrule
\multicolumn{11}{l}{\textit{Adapted (trained or fine-tuned on MisLocus images)}} \\
SC ft/ViT & 932 / 980 & 0.809 / 0.808 & 25 / 33 / 22 & 9.2 / 4.2 / 0.0 & 63 & 0.90 / 0.90 & 8 / 9 & 0.71 / 0.71 & 36 / 29 / 19 & 12.1 / 6.1 / 0.8 \\
SC ft/MAE & 932 / 980 & 0.800 / 0.799 & 27 / 37 / 22 & 9.2 / 4.2 / 0.0 & 58 & 0.92 / 0.90 & 8 / 9 & 0.71 / 0.71 & 34 / 31 / 19 & 12.1 / 6.1 / 0.8 \\
SC ft 3ch/ViT & 932 / 980 & 0.771 / 0.772 & 24 / 27 / 20 & 9.2 / 4.2 / 0.0 & 73 & 0.88 / 0.91 & 7 / 9 & 0.74 / 0.75 & 33 / 27 / 18 & 11.4 / 6.1 / 1.5 \\
SC ft 2ch/ViT & 932 / 980 & 0.751 / 0.752 & 34 / 38 / 27 & 9.9 / 4.2 / 0.0 & 73 & 0.91 / 0.92 & 8 / 9 & 0.76 / 0.76 & 36 / 34 / 20 & 11.4 / 6.8 / 0.8 \\
SC ft 3ch/MAE & 932 / 980 & 0.768 / 0.767 & 23 / 26 / 20 & 9.2 / 4.2 / 0.0 & 79 & 0.89 / 0.90 & 8 / 9 & 0.75 / 0.76 & 34 / 28 / 19 & 12.1 / 6.1 / 0.8 \\
SC ft 2ch/MAE & 932 / 980 & 0.757 / 0.757 & 35 / 40 / 27 & 9.9 / 4.2 / 0.6 & 68 & 0.89 / 0.91 & 8 / 9 & 0.74 / 0.75 & 36 / 34 / 20 & 11.4 / 6.1 / 0.8 \\
Cytoself & 931 / 980 & 0.693 / 0.695 & 37 / 43 / 23 & 7.9 / 4.2 / 0.6 & 57 & 0.83 / 0.83 & 5 / 9 & 0.72 / 0.72 & 20 / 16 / 5 & 5.3 / 4.5 / 0.8 \\
\midrule
\multicolumn{11}{l}{\textit{Frozen (pretrained or engineered, no MisLocus training)}} \\
SC frozen 4ch/ViT & 932 / 980 & 0.786 / 0.784 & 23 / 27 / 19 & 9.2 / 4.2 / 0.0 & 70 & 0.87 / 0.91 & 7 / 9 & 0.70 / 0.70 & 33 / 28 / 14 & 12.9 / 6.8 / 0.8 \\
SC frozen 4ch/MAE & 932 / 980 & 0.772 / 0.770 & 22 / 25 / 18 & 9.9 / 4.2 / 0.6 & 71 & 0.89 / 0.91 & 8 / 9 & 0.69 / 0.70 & 31 / 27 / 13 & 12.1 / 6.8 / 0.8 \\
SC frozen 3ch/MAE & 931 / 980 & 0.743 / 0.742 & 22 / 23 / 17 & 9.0 / 4.2 / 0.6 & 74 & 0.90 / 0.91 & 8 / 9 & 0.75 / 0.75 & 32 / 30 / 15 & 11.4 / 6.8 / 1.5 \\
SC frozen 3ch/ViT & 931 / 980 & 0.743 / 0.743 & 19 / 19 / 16 & 8.4 / 4.2 / 0.6 & 85 & 0.90 / 0.91 & 6 / 8 & 0.75 / 0.74 & 31 / 29 / 14 & 11.4 / 6.8 / 0.8 \\
SC frozen 2ch/ViT & 932 / 980 & 0.727 / 0.728 & 33 / 35 / 25 & 9.9 / 4.2 / 0.6 & 76 & 0.89 / 0.91 & 8 / 9 & 0.75 / 0.75 & 37 / 34 / 17 & 11.4 / 6.8 / 0.8 \\
SC frozen 2ch/MAE & 932 / 980 & 0.735 / 0.736 & 32 / 37 / 25 & 9.9 / 4.2 / 0.6 & 69 & 0.90 / 0.91 & 8 / 9 & 0.75 / 0.75 & 34 / 31 / 17 & 10.6 / 6.8 / 1.5 \\
MorphEM ALL & 931 / 980 & 0.765 / 0.762 & 16 / 19 / 11 & 8.4 / 4.2 / 0.0 & 59 & 0.88 / 0.89 & 6 / 9 & 0.68 / 0.69 & 19 / 15 / 7 & 11.4 / 7.6 / 2.3 \\
MorphEM GFP & 931 / 980 & 0.728 / 0.728 & 34 / 37 / 25 & 9.9 / 4.2 / 0.6 & 72 & 0.89 / 0.89 & 6 / 9 & 0.75 / 0.75 & 28 / 27 / 16 & 11.4 / 7.6 / 0.8 \\
DINOv3 ViT-S ALL & 931 / 980 & 0.757 / 0.756 & 19 / 25 / 14 & 9.2 / 4.2 / 0.6 & 54 & 0.84 / 0.85 & 5 / 8 & 0.67 / 0.67 & 16 / 14 / 7 & 9.1 / 5.3 / 2.3 \\
DINOv3 ViT-S GFP & 931 / 980 & 0.727 / 0.728 & 39 / 41 / 26 & 9.9 / 4.2 / 0.6 & 69 & 0.85 / 0.87 & 5 / 8 & 0.72 / 0.72 & 27 / 26 / 13 & 9.8 / 6.1 / 1.5 \\
CellProfiler ALL & 932 / 980 & 0.768 / 0.768 & 30 / 37 / 18 & 8.4 / 3.6 / 1.2 & 49 & 0.86 / 0.87 & 5 / 8 & 0.68 / 0.68 & 3 / 3 / 0 & 5.3 / 3.8 / 0.8 \\
CellProfiler GFP & 932 / 980 & 0.784 / 0.785 & 20 / 22 / 12 & 8.4 / 4.2 / 0.6 & 53 & 0.85 / 0.86 & 5 / 8 & 0.72 / 0.72 & 4 / 4 / 1 & 6.1 / 3.8 / 0.8 \\
\midrule
\multicolumn{11}{l}{\textit{Trivial baselines}} \\
Intensity GFP & 932 / 980 & 0.624 / 0.627 & 27 / 27 / 11 & 8.6 / 3.6 / 0.0 & 43 & 0.73 / 0.79 & 5 / 8 & 0.65 / 0.65 & n/m & n/m \\
Intensity ALL & 932 / 980 & 0.698 / 0.697 & 19 / 23 / 11 & 7.9 / 3.6 / 1.2 & 46 & 0.66 / 0.73 & 1 / 3 & 0.56 / 0.59 & 38 / 35 / 14 & 12.1 / 7.6 / 1.5 \\
Intensity context & 932 / 980 & 0.624 / 0.621 & 28 / 26 / 14 & 9.9 / 4.2 / 1.8 & 53 & 0.31 / 0.37 & 0 / 0 & 0.49 / 0.52 & 26 / 26 / 4 & 11.4 / 6.1 / 1.5 \\
Cell count (site) & 932 / 980 & 0.567 / 0.566 & 8 / 8 / 1 & 5.9 / 3.6 / 0.0 & 16 & 0.44 / 0.51 & 0 / 1 & 0.49 / 0.52 & -- & -- \\
\bottomrule
\end{tabular}
\endgroup
}
\end{table*}

% ------------------------------------------------------------------
\subsubsection{Control-null distributions and threshold robustness}
\label{app:supp_results:control_null}

\begin{figure}[!htbp]
    \centering
    \begin{minipage}[t]{0.66\textwidth}
        \centering
        \begin{tikzpicture}
            \node[anchor=north west, inner sep=0] (img) at (0,0)
                {\includegraphics[width=\textwidth]{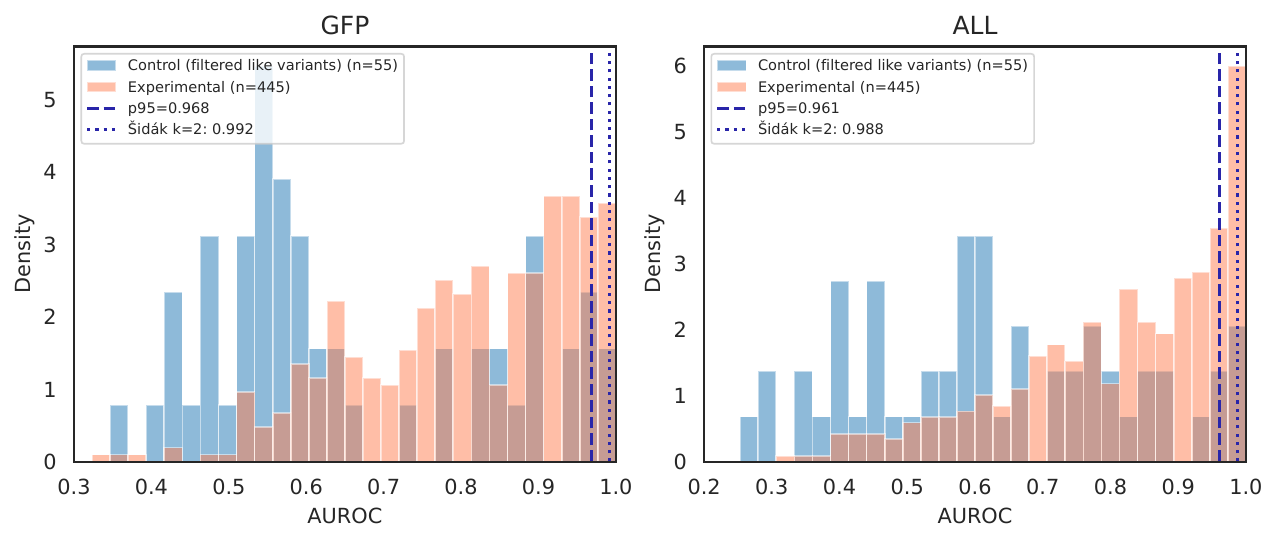}};
            \node[anchor=north west, font=\bfseries\small, inner sep=0pt, xshift=0pt, yshift=5pt] at (img.north west) {(A)};
        \end{tikzpicture}
    \end{minipage}\hfill
    \begin{minipage}[t]{0.32\textwidth}
        \centering
        \begin{tikzpicture}
            \node[anchor=north west, inner sep=0] (img) at (0,0)
                {\includegraphics[width=\textwidth]{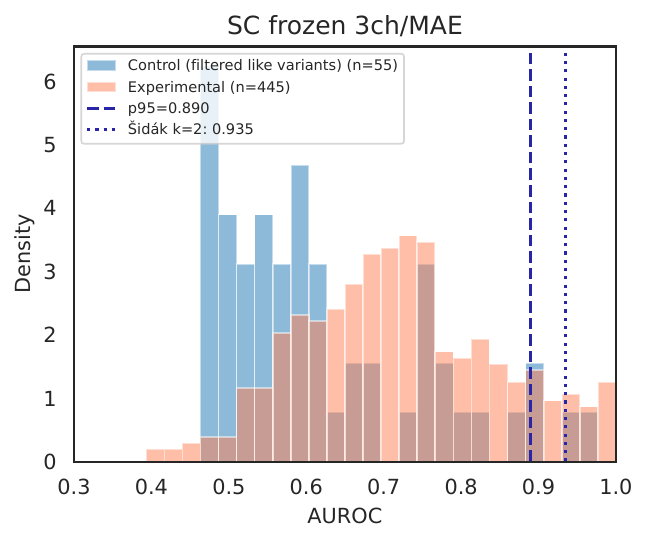}};
           \node[anchor=north west, font=\bfseries\small, inner sep=0pt, xshift=2pt, yshift=2pt] at (img.north west) {(B)};
        \end{tikzpicture}
    \end{minipage} \vfill
    \begin{minipage}[t]{0.66\textwidth}
        \centering
        \begin{tikzpicture}
            \node[anchor=north west, inner sep=0] (img) at (0,0)
                {\includegraphics[width=\textwidth]{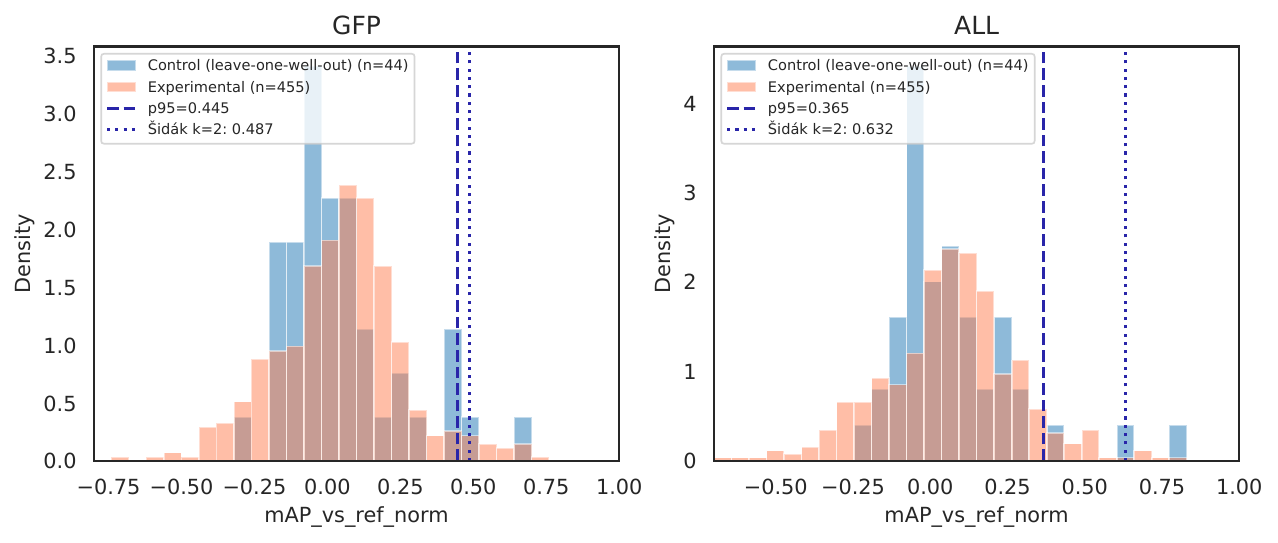}};
            \node[anchor=north west, font=\bfseries\small, inner sep=0pt, xshift=0pt, yshift=5pt] at (img.north west) {(C)};
        \end{tikzpicture}
    \end{minipage}\hfill
    \begin{minipage}[t]{0.33\textwidth}
        \centering
        \begin{tikzpicture}
            \node[anchor=north west, inner sep=0] (img) at (0,0)
                {\includegraphics[width=\textwidth]{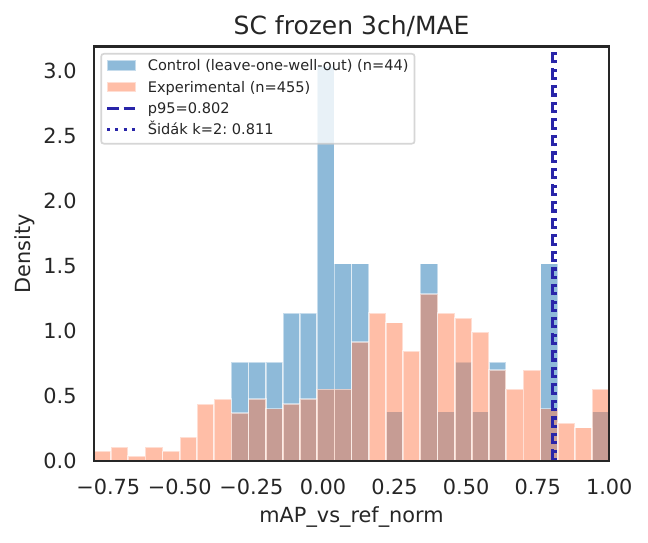}};
           \node[anchor=north west, font=\bfseries\small, inner sep=0pt, xshift=3.5pt, yshift=2pt] at (img.north west) {(D)};
        \end{tikzpicture}
    \end{minipage}
    \caption{\textbf{Control-null imaging phenotype score distributions used for batch-specific hit calling (Batch~13).} Supervised held-out XGBoost AUROC (A--B) and unsupervised PA \texttt{mAP\_norm} (C--D; axis label \texttt{mAP\_vs\_ref\_norm}) are shown for replicate control--control well pairs of the same protein (blue, empirical technical null) and reference--variant pairs (orange). Dashed vertical lines mark the 95th percentile of the control null, and dotted lines mark the $k=2$ \v{S}id\'ak hit threshold ($0.95^{1/2}$ quantile, 97.5th percentile). Control comparisons follow the same eligibility filters as variants (Appendix~\ref{app:evaluation:variant}: for XGBoost, training on at least two of T1--T3, training imbalance at most $5{:}1$, and finite AUROC; for PA, leave-one-well-out over control alleles with at least three platemap positions of at least 50 pooled cells). \textbf{(A)} CellProfiler XGBoost AUROC (GFP and ALL). \textbf{(B)} SC frozen 3ch/MAE XGBoost AUROC. \textbf{(C)} CellProfiler PA \texttt{mAP\_norm} (GFP and ALL). \textbf{(D)} SC frozen 3ch/MAE PA \texttt{mAP\_norm}.}
    \label{fig:auroc_null_dist}
\end{figure}

Because imaging phenotype scores capture both variant effects and technical well-to-well variation, we calibrate hits per batch against each representation's own empirical control-null distribution rather than a fixed cutoff (Appendix~\ref{app:evaluation:variant}). Figure~\ref{fig:auroc_null_dist} illustrates this calibration for imaging Batch~13 under both supervised XGBoost (panels A--B) and unsupervised PA retrieval (panels C--D). Under XGBoost, CellProfiler produces broad, high-valued control-null distributions---especially for GFP-based and all-channel features---yielding conservative thresholds near AUROC $\approx 1$, whereas the learned SubCell embedding exhibits a narrower control-null distribution and lower empirical threshold while assigning high AUROC values to a subset of reference--variant pairs. Calibrating each representation against its own control null therefore accounts for representation-specific sensitivity to technical variation.

\subsubsection{CellProfiler control-null signal is dominated by intensity and correlation features}
\label{app:supp_results:null_intensity}

\begin{figure}[!htbp]
    \centering
    \begin{minipage}[t]{0.49\textwidth}
        \centering
        \begin{tikzpicture}
            \node[anchor=north west, inner sep=0] (img) at (0,0)
                {\includegraphics[width=\textwidth]{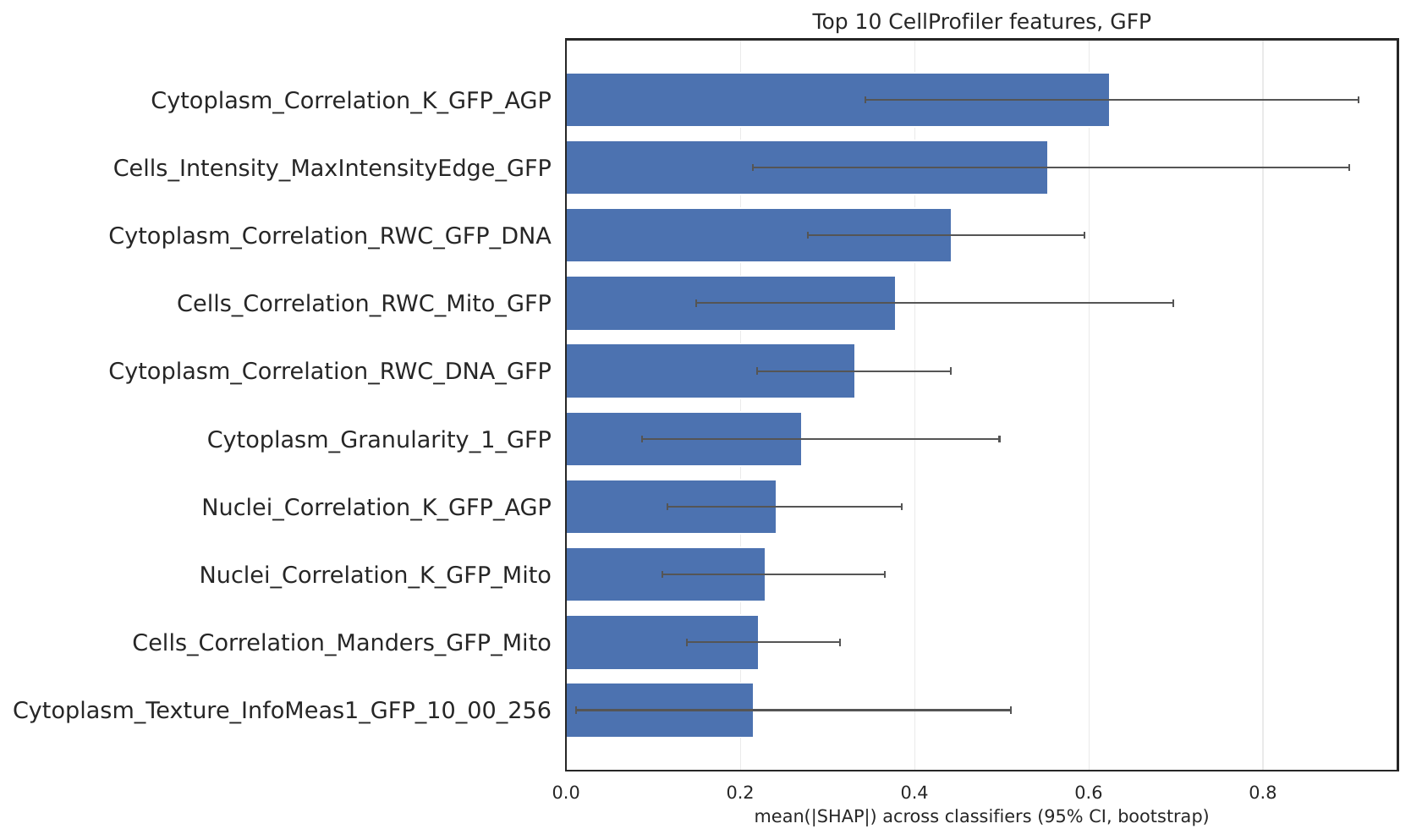}};
            \node[anchor=north west, font=\bfseries\small, inner sep=0pt, xshift=0pt, yshift=5pt] at (img.north west) {(A)};
        \end{tikzpicture}
    \end{minipage}\hfill
    \begin{minipage}[t]{0.49\textwidth}
        \centering
        \begin{tikzpicture}
            \node[anchor=north west, inner sep=0] (img) at (0,0)
                {\includegraphics[width=\textwidth]{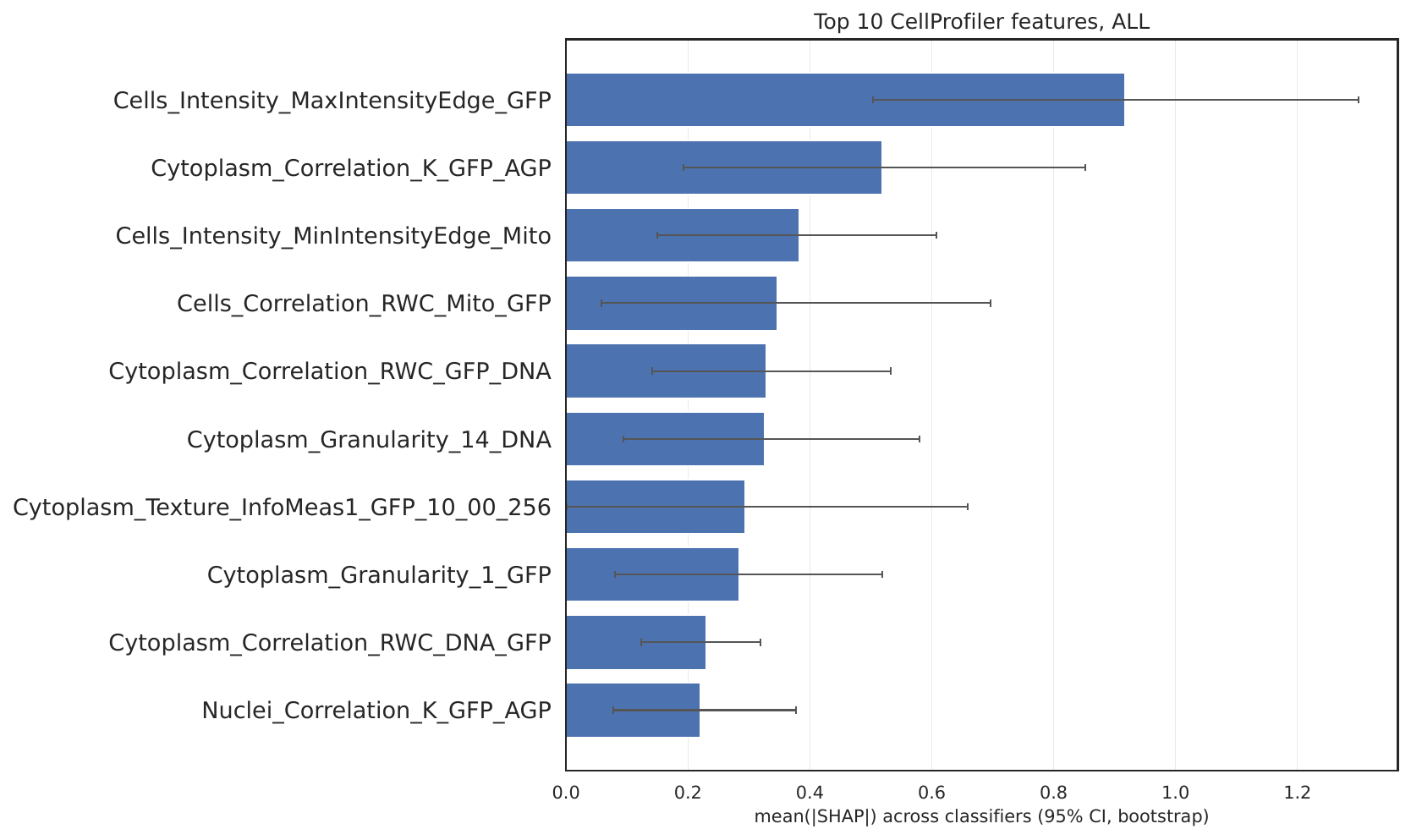}};
           \node[anchor=north west, font=\bfseries\small, inner sep=0pt, xshift=2pt, yshift=2pt] at (img.north west) {(B)};
        \end{tikzpicture}
    \end{minipage}
   \caption{\textbf{CellProfiler control-null classifiers are dominated by protein-channel intensity and correlation features.} Top ten CellProfiler features ranked by mean absolute TreeSHAP value across Batch~13 held-out T4 control well-pair XGBoost classifiers with $\mathrm{AUROC} \ge 0.90$ (9 GFP and 6 ALL classifiers, filtered identically to variants); whiskers show 95\% bootstrap confidence intervals over classifiers. \textbf{(A)} Features involving GFP, including cross-channel correlations. \textbf{(B)} Full feature set (ALL). In both feature spaces, \texttt{Cells\_\allowbreak Intensity\_\allowbreak MaxIntensityEdge\_\allowbreak GFP} is one of the two strongest drivers and most top features involve the GFP channel, indicating reliance on reproducible well-level intensity and correlation variation.}
    \label{fig:null_classifier_shap}
\end{figure}

{\emergencystretch=1.5em To identify which CellProfiler measurements drive high control-null AUROC values, we computed TreeSHAP attributions~\citep{Lundberg2020TreeSHAP} for Batch~13 T4-held-out XGBoost classifiers separating replicate control wells of the same protein. Aggregating mean absolute SHAP values across high-AUROC control classifiers ($\mathrm{AUROC} \ge 0.90$), the two top drivers in both protein-channel (\texttt{GFP}) and full (\texttt{ALL}) feature sets were \texttt{Cells\_\allowbreak Intensity\_\allowbreak MaxIntensityEdge\_\allowbreak GFP} and \texttt{Cytoplasm\_\allowbreak Correlation\_\allowbreak K\_\allowbreak GFP\_\allowbreak AGP}, followed by \texttt{Cytoplasm\_\allowbreak Correlation\_\allowbreak RWC\_\allowbreak GFP\_\allowbreak DNA} for \texttt{GFP} and \texttt{Cells\_\allowbreak Intensity\_\allowbreak MinIntensityEdge\_\allowbreak Mito} for \texttt{ALL} (Figure~\ref{fig:null_classifier_shap}). High-AUROC CellProfiler control-null classifiers thus rely primarily on intensity and cross-channel correlation features, consistent with reproducible well-level intensity confounders rather than biological localization shifts.\par}

\subsubsection{Representation agreement across phenotype scores}
\label{app:supp_results:agreement}

\begin{figure}[!htbp]
    \centering
    \includegraphics[width=0.49\textwidth]{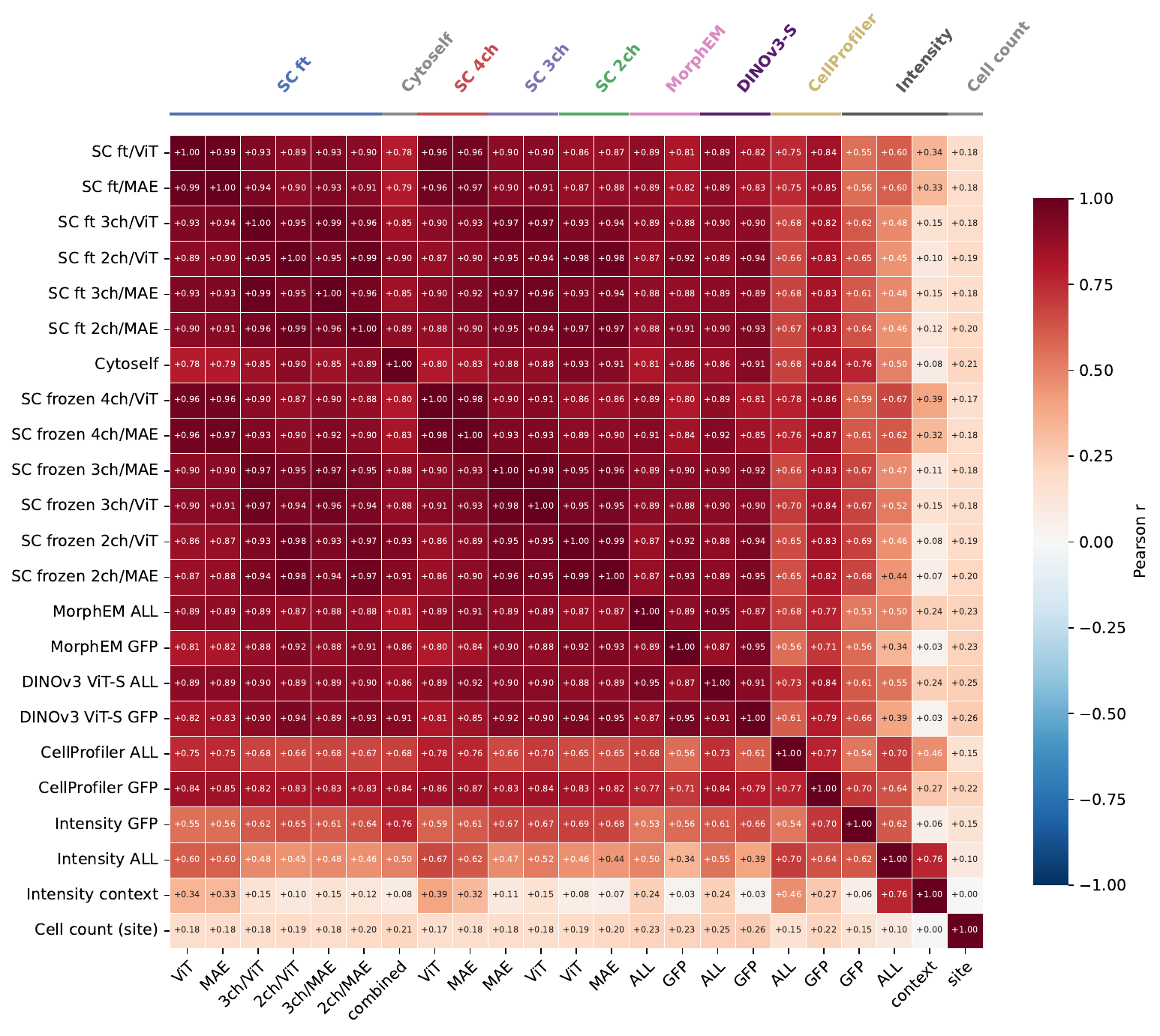}\hfill
    \includegraphics[width=0.49\textwidth]{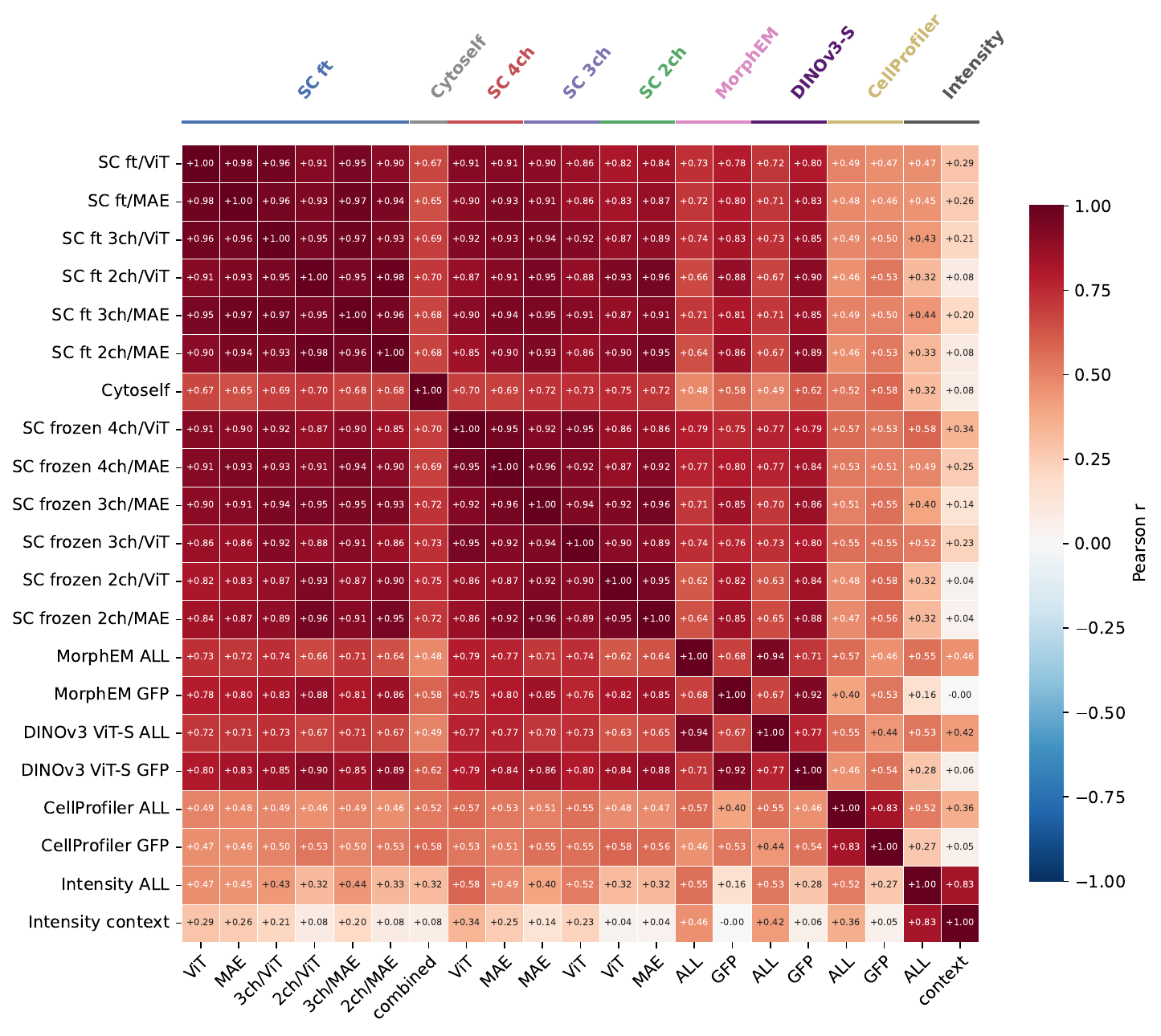}
    \caption{\textbf{Variant detection correlation across image representations.} Pairwise Pearson correlation across all settings on all available variants (980 XGBoost, 993 PA) for \textbf{Left:} per-variant XGBoost AUROC discriminating variant from paired reference single cells, and \textbf{Right:} per-variant \texttt{mAP\_norm} retrieving same-variant imaging-site profiles over paired reference profiles.}
    \label{fig:correlation_heatmap_appendix}
\end{figure}

To assess whether distinct representations recover consistent variant phenotypes, we computed pairwise Pearson correlations of per-variant scores across all settings (Figure~\ref{fig:correlation_heatmap_appendix}). Supervised XGBoost AUROC scores correlate positively across representations, with especially strong agreement among SubCell embeddings and substantial concordance between learned models and CellProfiler (left), confirming that high-scoring reference--variant shifts reflect a shared biological signal rather than single-model artifacts. Agreement is lower, though still broadly positive, for unsupervised \texttt{mAP\_norm} (right), reflecting the stronger dependence of cosine-similarity retrieval on how directly each representation's cosine distances separate phenotypes.

% ------------------------------------------------------------------
\subsubsection{\texorpdfstring{Retrieval on top-$K$ features}{Retrieval on top-K features}}
\label{app:supp_results:topk}

\begin{figure}[!htbp]
    \centering
    \includegraphics[width=0.7\textwidth]{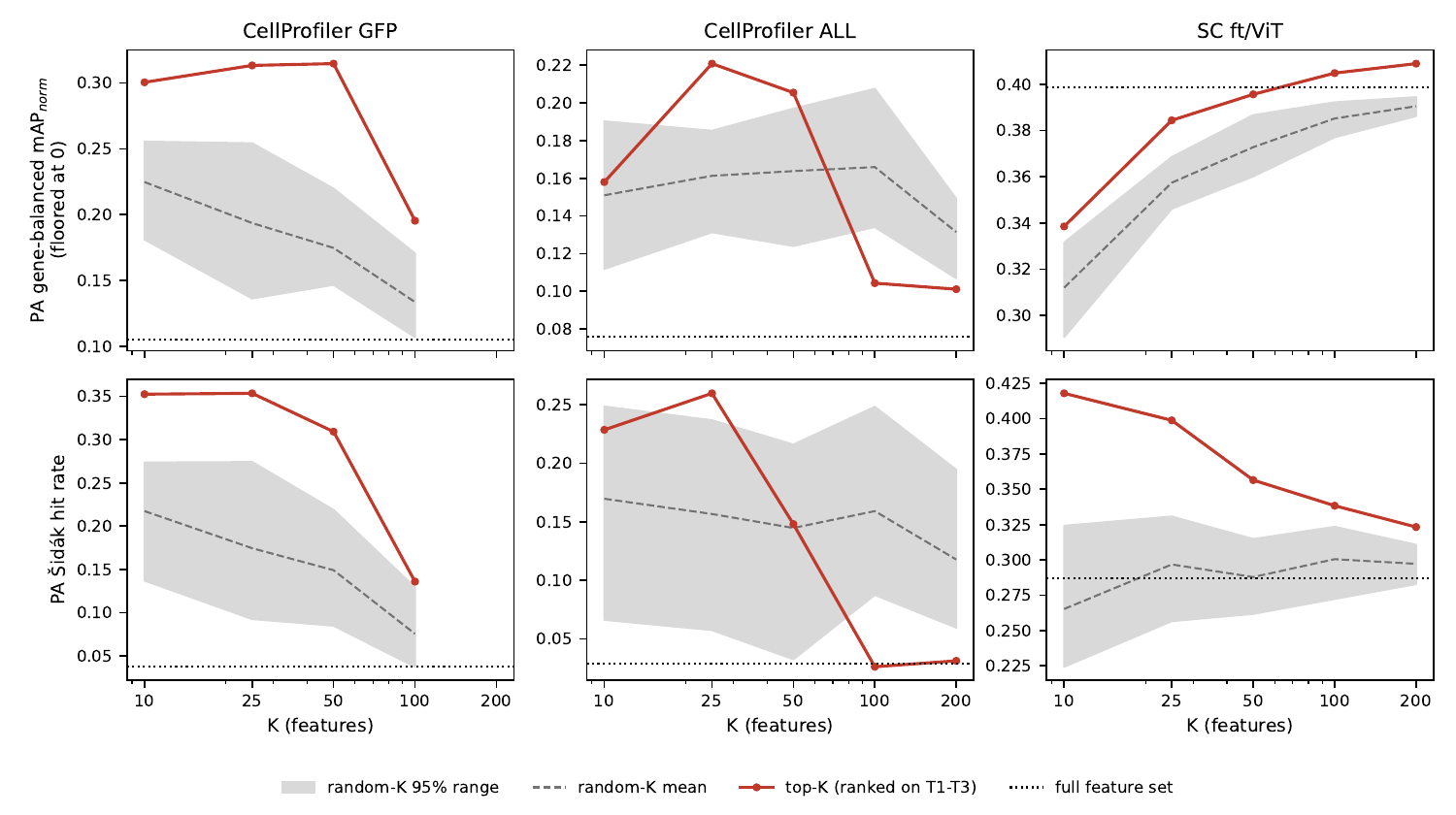}
    \caption{\textbf{Retrieval on a supervised selection of top-$K$ features.} Gene-balanced PA \texttt{mAP\_norm} (top row, floored at 0 per variant) and PA \v{S}id\'ak hit rate (bottom row) on T4 when each representation is restricted to its $K$ most important features ranked by XGBoost classifiers trained and validated on T1--T3 only (red). Because ranking uses T1--T3 labels of the same variants, this diagnoses how retrieval responds to uninformative dimensions rather than providing an unsupervised benchmark score. Dashed line and gray band: mean and 95\% range of 20 random feature subsets of size $K$; dotted line: full feature set. Columns: CellProfiler-GFP, CellProfiler-ALL, and fine-tuned SubCell ViT (SC ft/ViT).}
    \label{fig:supp_axis5_topk}
\end{figure}

Because CellProfiler performs much more strongly under supervised XGBoost than under full-space unsupervised retrieval (Section~\ref{sec:results:hits}), we tested whether its variant-relevant signal is absent or merely diluted by uninformative dimensions. To keep feature ranking independent of the test plate, we ranked features by importance across the eligible XGBoost classifiers ($\sim$5,390) trained and validated strictly on T1--T3, then scored the top $K$ features on T4 with the standard PA pipeline alongside 20 random subsets of size $K$ (Figure~\ref{fig:supp_axis5_topk}; gene-balanced \texttt{mAP\_norm} floored at 0 per variant as in Table~\ref{tab:xgb_hit_rates_t4_gfp}).

For CellProfiler-GFP, restricting to the top 10--50 features raises \texttt{mAP\_norm} from 0.106 to 0.30--0.31 and the \v{S}id\'ak hit rate from 3.8\% to 31--35\%, exceeding all 20 random subsets (random mean 0.17--0.22). For CellProfiler-ALL, random subsets already raise \texttt{mAP\_norm} from 0.076 to 0.13--0.17, and the top-$K$ gain over random is limited to $K=25$ and $50$ (0.21--0.22), with top-ranked features dominated by DNA, AGP, and mitochondrial granularity and intensity rather than GFP. Fine-tuned SubCell stays near its full-feature score (0.398; top 25--200 features 0.38--0.41) and ahead of selected CellProfiler-GFP. Because feature selection uses T1--T3 labels of the same variants, this analysis diagnoses supervision-recoverable signal rather than providing an unsupervised benchmark score (with 20 random subsets, the smallest attainable uncorrected $p$ is 0.048).

\FloatBarrier
% ------------------------------------------------------------------
\subsubsection{Clinical and variant-effect predictor agreement}
\label{app:supp_results:clinvar}
% ------------------------------------------------------------------

\begin{figure}[!htbp]
    \centering
    \includegraphics[width=0.49\textwidth]{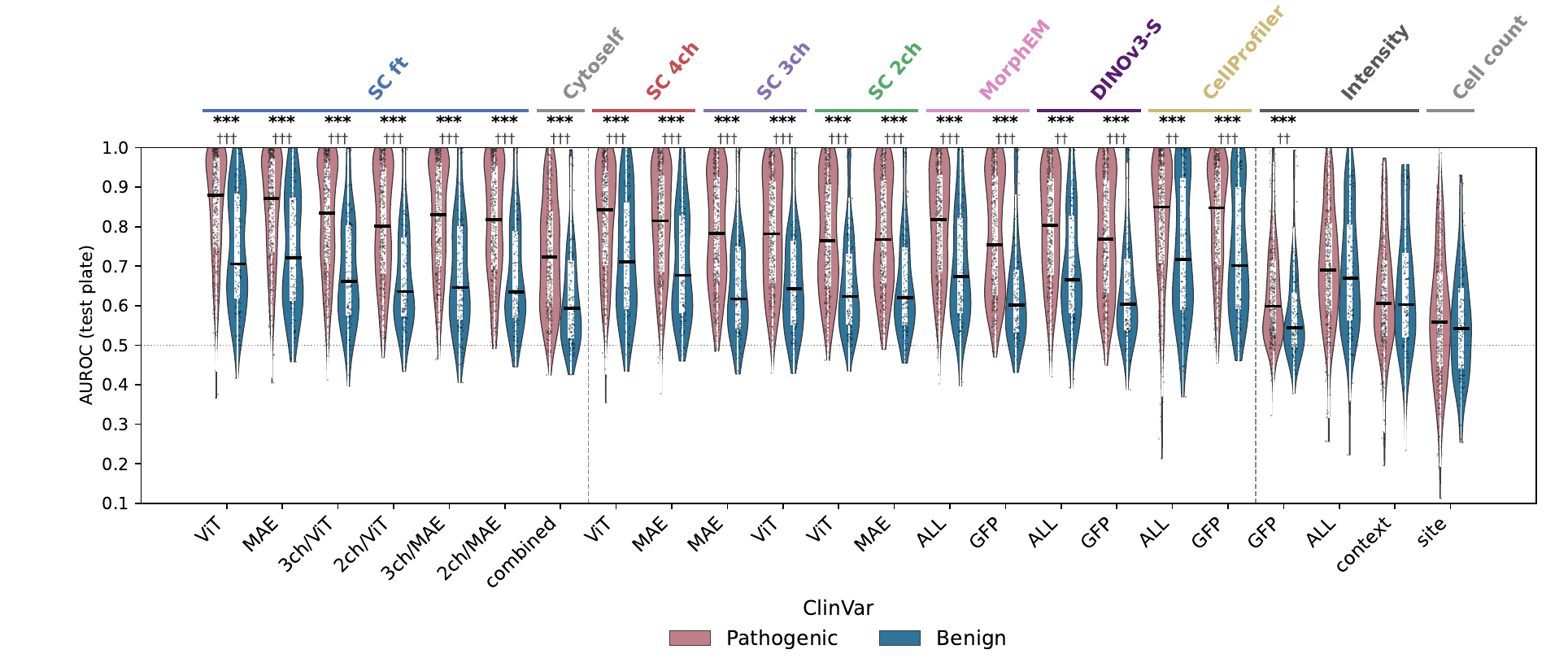}\hfill
    \includegraphics[width=0.49\textwidth]{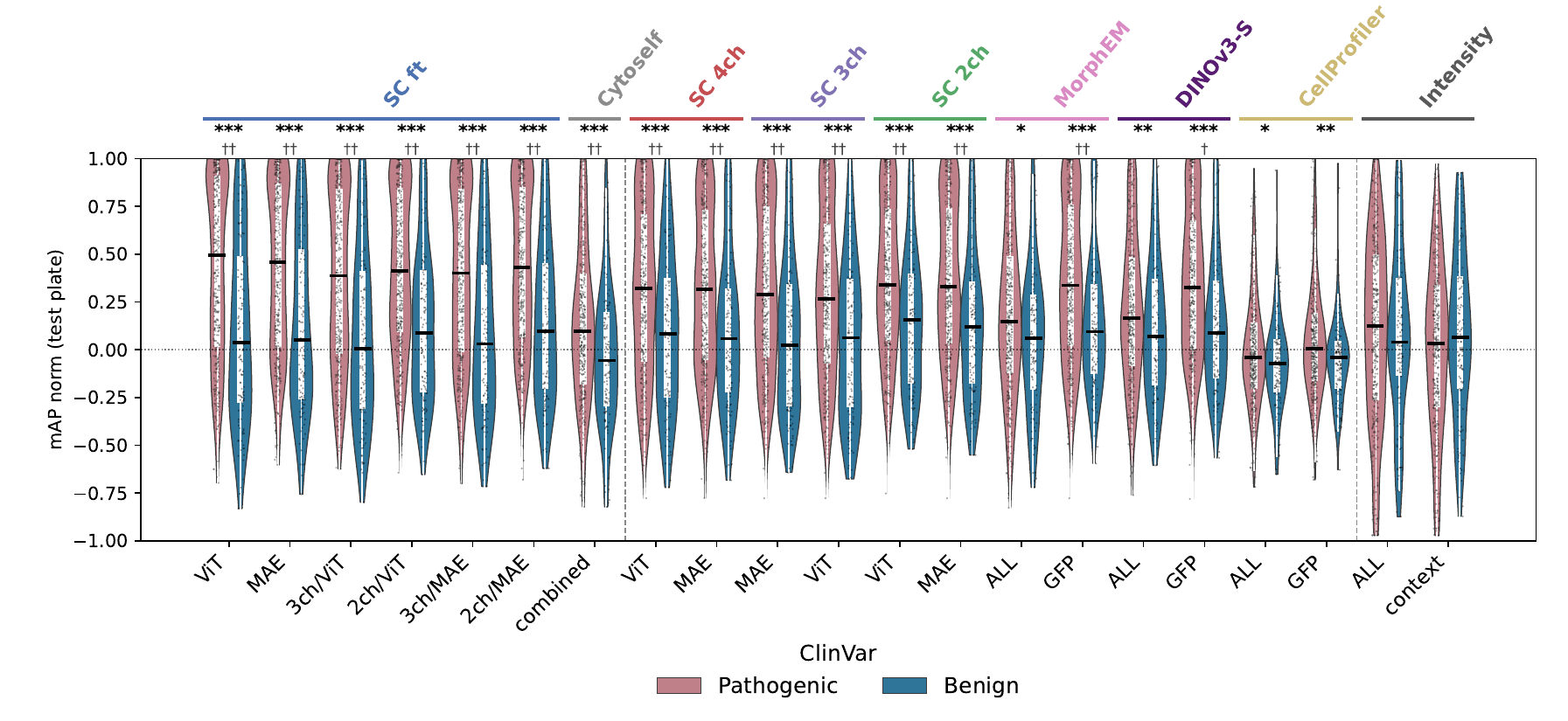}
    \caption{\textbf{Per-variant imaging phenotype scores by ClinVar label.} Violin distributions compare pathogenic and benign variants across representation/channel settings for supervised held-out XGBoost AUROC (left) and unsupervised copairs \texttt{mAP\_norm} (right). Stars mark Benjamini--Hochberg (BH)-corrected Mann--Whitney $U$ tests (***~$p<0.001$, **~$p<0.01$, *~$p<0.05$), and daggers mark within-gene permutation tests (BH $q<0.05$, $0.01$, $0.001$ for \dag, \dag\dag, \dag\dag\dag). All available variants, all settings.}
    \label{fig:pb_split}
\end{figure}

To expand on the clinical-agreement results in Section~\ref{sec:results:clinvar}, Figure~\ref{fig:pb_split} shows per-variant score distributions by ClinVar pathogenicity across every setting under both supervised XGBoost AUROC and unsupervised PA \texttt{mAP\_norm}. Table~\ref{tab:predictors_pa} complements main Table~\ref{tab:predictors} by reporting within-gene AUROC for all settings under both XGBoost and PA against ClinVar and four sequence-based variant-effect predictors (AlphaMissense, REVEL, MutPred, and ESM-1b; protocol in Appendix~\ref{app:evaluation:clinical}), alongside paired gene-bootstrap comparisons against the top-scoring image setting.

Under supervised XGBoost, every image representation separates pathogenic from benign variants within genes across ClinVar and all four sequence-based predictors, falling within a narrow 0.06 mean predictor AUROC range (0.68--0.74; paired bootstrap uncertainty means the top-ranked image setting varies across gene resamples). Under unsupervised PA retrieval, agreement separates sharply in favor of learned embeddings whose cosine distances directly separate phenotypes without classifier training: SubCell leads (mean predictor AUROC 0.65--0.69, significant for all four predictors), followed by MorphEM, DINOv3, and Cytoself (0.62--0.64), whereas CellProfiler drops to 0.55--0.57 and loses significant pair-weighted ClinVar agreement alongside all-channel MorphEM, all-channel DINOv3, and the trivial baselines.

\begin{table}[!htbp]
\centering
\tiny
\caption{\textbf{Agreement between imaging phenotype scores and ClinVar and four sequence-based variant-effect predictors, all settings.} Companion to main Table~\ref{tab:predictors}, adding all settings and unsupervised retrieval (PA). Columns as in Table~\ref{tab:predictors}, plus the mean within-gene AUROC over the four predictors and its difference from the best image setting, both with gene-bootstrap 95\% CIs (2,000 draws over genes, shared across settings so differences are paired). The top setting is not stable across draws: under XGBoost, fine-tuned three-channel SubCell MAE ranks first in 47\% of draws, fine-tuned two-channel SubCell ViT in 31\%, and fine-tuned three-channel SubCell ViT in 10\%. n/m: not meaningful (retrieval on a single feature); --: no PA score.}
\label{tab:predictors_pa}
\textbf{Supervised (XGBoost)}\\
\adjustbox{max width=\textwidth}{\begingroup
\setlength{\tabcolsep}{3pt}
\begin{tabular}{l|rr|rr|rr|rr|rr|ll}
\toprule
 & \multicolumn{2}{c|}{ClinVar}& \multicolumn{2}{c|}{AlphaMissense} & \multicolumn{2}{c|}{ESM-1b} & \multicolumn{2}{c|}{REVEL} & \multicolumn{2}{c|}{MutPred} & \multicolumn{2}{c}{Mean over the four predictors} \\
\cmidrule(lr){2-3} \cmidrule(lr){4-5} \cmidrule(lr){6-7} \cmidrule(lr){8-9} \cmidrule(lr){10-11} \cmidrule(lr){12-13}
Setting & AUROC & $p_\text{BH}$ & AUROC & $p_\text{BH}$ & AUROC & $p_\text{BH}$ & AUROC & $p_\text{BH}$ & AUROC & $p_\text{BH}$ & Mean [CI] & Difference to best [CI] \\
\midrule
\multicolumn{13}{l}{\textit{Adapted (trained or fine-tuned on MisLocus images)}} \\
SC ft/ViT & 0.71 & $6.8\times10^{-4}$ & 0.75 & $6.0\times10^{-4}$ & 0.70 & $6.0\times10^{-4}$ & 0.82 & $6.0\times10^{-4}$ & 0.66 & 0.002 & 0.731 [0.644, 0.783] & $-0.010$ [$-0.021$, $+0.005$] \\
SC ft/MAE & 0.71 & $6.8\times10^{-4}$ & 0.75 & $6.0\times10^{-4}$ & 0.69 & $6.0\times10^{-4}$ & 0.80 & $6.0\times10^{-4}$ & 0.66 & 0.002 & 0.726 [0.647, 0.776] & $-0.015$ [$-0.034$, $+0.010$] \\
SC ft 3ch/ViT & 0.75 & $6.8\times10^{-4}$ & 0.77 & $6.0\times10^{-4}$ & 0.70 & $6.0\times10^{-4}$ & 0.81 & $6.0\times10^{-4}$ & 0.66 & 0.002 & 0.735 [0.647, 0.787] & $-0.006$ [$-0.019$, $+0.011$] \\
SC ft 2ch/ViT & 0.76 & $6.8\times10^{-4}$ & 0.75 & $6.0\times10^{-4}$ & 0.70 & $6.0\times10^{-4}$ & 0.81 & $6.0\times10^{-4}$ & 0.69 & 0.002 & 0.737 [0.634, 0.797] & $-0.003$ [$-0.030$, $+0.016$] \\
SC ft 3ch/MAE & 0.76 & $6.8\times10^{-4}$ & 0.76 & $6.0\times10^{-4}$ & 0.71 & $6.0\times10^{-4}$ & 0.82 & $6.0\times10^{-4}$ & 0.67 & 0.002 & 0.741 [0.651, 0.793] & best \\
SC ft 2ch/MAE & 0.75 & $6.8\times10^{-4}$ & 0.74 & $6.0\times10^{-4}$ & 0.70 & $6.0\times10^{-4}$ & 0.79 & $6.0\times10^{-4}$ & 0.69 & 0.002 & 0.731 [0.640, 0.784] & $-0.010$ [$-0.023$, $+0.008$] \\
Cytoself & 0.72 & $6.8\times10^{-4}$ & 0.69 & $6.0\times10^{-4}$ & 0.66 & $6.0\times10^{-4}$ & 0.74 & $6.0\times10^{-4}$ & 0.61 & 0.026 & 0.678 [0.589, 0.731] & $-0.063$ [$-0.093$, $-0.026$] \\
\midrule
\multicolumn{13}{l}{\textit{Frozen (pretrained or engineered, no MisLocus training)}} \\
SC frozen 4ch/ViT & 0.70 & $6.8\times10^{-4}$ & 0.74 & $6.0\times10^{-4}$ & 0.67 & $6.0\times10^{-4}$ & 0.80 & $6.0\times10^{-4}$ & 0.66 & 0.002 & 0.719 [0.640, 0.769] & $-0.021$ [$-0.033$, $-0.001$] \\
SC frozen 4ch/MAE & 0.70 & $6.8\times10^{-4}$ & 0.73 & $6.0\times10^{-4}$ & 0.67 & $6.0\times10^{-4}$ & 0.81 & $6.0\times10^{-4}$ & 0.65 & 0.002 & 0.717 [0.635, 0.769] & $-0.024$ [$-0.047$, $+0.004$] \\
SC frozen 3ch/MAE & 0.75 & $6.8\times10^{-4}$ & 0.76 & $6.0\times10^{-4}$ & 0.69 & $6.0\times10^{-4}$ & 0.79 & $6.0\times10^{-4}$ & 0.66 & 0.002 & 0.727 [0.622, 0.790] & $-0.014$ [$-0.038$, $+0.002$] \\
SC frozen 3ch/ViT & 0.74 & $6.8\times10^{-4}$ & 0.75 & $6.0\times10^{-4}$ & 0.69 & $6.0\times10^{-4}$ & 0.81 & $6.0\times10^{-4}$ & 0.66 & 0.002 & 0.728 [0.623, 0.787] & $-0.013$ [$-0.034$, $-0.001$] \\
SC frozen 2ch/ViT & 0.75 & $6.8\times10^{-4}$ & 0.73 & $6.0\times10^{-4}$ & 0.69 & $6.0\times10^{-4}$ & 0.80 & $6.0\times10^{-4}$ & 0.69 & 0.002 & 0.726 [0.632, 0.781] & $-0.014$ [$-0.031$, $+0.001$] \\
SC frozen 2ch/MAE & 0.75 & $6.8\times10^{-4}$ & 0.73 & $6.0\times10^{-4}$ & 0.68 & $6.0\times10^{-4}$ & 0.79 & $6.0\times10^{-4}$ & 0.69 & 0.002 & 0.721 [0.625, 0.777] & $-0.020$ [$-0.037$, $-0.004$] \\
MorphEM ALL & 0.69 & $6.8\times10^{-4}$ & 0.72 & $6.0\times10^{-4}$ & 0.68 & $6.0\times10^{-4}$ & 0.78 & $6.0\times10^{-4}$ & 0.67 & 0.002 & 0.714 [0.614, 0.774] & $-0.027$ [$-0.053$, $-0.003$] \\
MorphEM GFP & 0.75 & $6.8\times10^{-4}$ & 0.75 & $6.0\times10^{-4}$ & 0.69 & $6.0\times10^{-4}$ & 0.78 & $6.0\times10^{-4}$ & 0.66 & 0.002 & 0.721 [0.617, 0.780] & $-0.020$ [$-0.049$, $+0.003$] \\
DINOv3 ViT-S ALL & 0.67 & 0.002 & 0.72 & $6.0\times10^{-4}$ & 0.67 & $6.0\times10^{-4}$ & 0.77 & $6.0\times10^{-4}$ & 0.66 & 0.002 & 0.706 [0.608, 0.764] & $-0.035$ [$-0.060$, $-0.013$] \\
DINOv3 ViT-S GFP & 0.72 & $6.8\times10^{-4}$ & 0.74 & $6.0\times10^{-4}$ & 0.67 & $6.0\times10^{-4}$ & 0.77 & $6.0\times10^{-4}$ & 0.65 & 0.003 & 0.707 [0.615, 0.765] & $-0.034$ [$-0.056$, $-0.008$] \\
CellProfiler ALL & 0.68 & 0.001 & 0.69 & $6.0\times10^{-4}$ & 0.66 & $6.0\times10^{-4}$ & 0.75 & $6.0\times10^{-4}$ & 0.61 & 0.036 & 0.677 [0.597, 0.722] & $-0.064$ [$-0.106$, $-0.011$] \\
CellProfiler GFP & 0.72 & $6.8\times10^{-4}$ & 0.71 & $6.0\times10^{-4}$ & 0.66 & $6.0\times10^{-4}$ & 0.79 & $6.0\times10^{-4}$ & 0.66 & 0.002 & 0.704 [0.609, 0.757] & $-0.037$ [$-0.057$, $-0.020$] \\
\midrule
\multicolumn{13}{l}{\textit{Trivial baselines}} \\
Intensity GFP & 0.65 & 0.006 & 0.61 & 0.004 & 0.58 & 0.018 & 0.66 & 0.001 & 0.58 & 0.125 & 0.605 [0.530, 0.644] & $-0.135$ [$-0.180$, $-0.085$] \\
Intensity ALL & 0.59 & 0.123 & 0.55 & 0.207 & 0.55 & 0.171 & 0.62 & 0.004 & 0.55 & 0.366 & 0.566 [0.531, 0.623] & $-0.174$ [$-0.241$, $-0.052$] \\
Intensity context & 0.52 & 0.777 & 0.47 & 0.486 & 0.50 & 0.936 & 0.57 & 0.122 & 0.49 & 0.811 & 0.507 [0.473, 0.571] & $-0.233$ [$-0.307$, $-0.091$] \\
Cell count (site) & 0.52 & 0.695 & 0.57 & 0.057 & 0.51 & 0.740 & 0.51 & 0.794 & 0.61 & 0.028 & 0.551 [0.481, 0.596] & $-0.190$ [$-0.259$, $-0.111$] \\
\midrule
\multicolumn{11}{l}{Image settings, best minus worst mean (gene-bootstrap 95\% CI)} & \multicolumn{2}{l}{0.064 [0.048, 0.112]} \\
\bottomrule
\end{tabular}
\endgroup
}\\[4pt]
\textbf{Unsupervised retrieval (PA)}\\
\adjustbox{max width=\textwidth}{\begingroup
\setlength{\tabcolsep}{3pt}
\begin{tabular}{l|rr|rr|rr|rr|rr|ll}
\toprule
 & \multicolumn{2}{c|}{ClinVar}& \multicolumn{2}{c|}{AlphaMissense} & \multicolumn{2}{c|}{ESM-1b} & \multicolumn{2}{c|}{REVEL} & \multicolumn{2}{c|}{MutPred} & \multicolumn{2}{c}{Mean over the four predictors} \\
\cmidrule(lr){2-3} \cmidrule(lr){4-5} \cmidrule(lr){6-7} \cmidrule(lr){8-9} \cmidrule(lr){10-11} \cmidrule(lr){12-13}
Setting & AUROC & $p_\text{BH}$ & AUROC & $p_\text{BH}$ & AUROC & $p_\text{BH}$ & AUROC & $p_\text{BH}$ & AUROC & $p_\text{BH}$ & Mean [CI] & Difference to best [CI] \\
\midrule
\multicolumn{13}{l}{\textit{Adapted (trained or fine-tuned on MisLocus images)}} \\
SC ft/ViT & 0.69 & 0.003 & 0.71 & $7.0\times10^{-4}$ & 0.67 & $7.0\times10^{-4}$ & 0.74 & $7.5\times10^{-4}$ & 0.63 & 0.031 & 0.688 [0.619, 0.739] & best \\
SC ft/MAE & 0.68 & 0.003 & 0.69 & $7.0\times10^{-4}$ & 0.66 & $7.0\times10^{-4}$ & 0.72 & $7.5\times10^{-4}$ & 0.64 & 0.031 & 0.678 [0.614, 0.726] & $-0.010$ [$-0.020$, $+0.002$] \\
SC ft 3ch/ViT & 0.67 & 0.003 & 0.70 & $7.0\times10^{-4}$ & 0.66 & $7.0\times10^{-4}$ & 0.72 & $7.5\times10^{-4}$ & 0.62 & 0.031 & 0.675 [0.606, 0.726] & $-0.013$ [$-0.035$, $+0.013$] \\
SC ft 2ch/ViT & 0.69 & 0.003 & 0.70 & $7.0\times10^{-4}$ & 0.67 & $7.0\times10^{-4}$ & 0.72 & $7.5\times10^{-4}$ & 0.61 & 0.035 & 0.674 [0.604, 0.723] & $-0.015$ [$-0.034$, $+0.005$] \\
SC ft 3ch/MAE & 0.69 & 0.003 & 0.69 & $7.0\times10^{-4}$ & 0.66 & $7.0\times10^{-4}$ & 0.73 & $7.5\times10^{-4}$ & 0.63 & 0.031 & 0.677 [0.606, 0.727] & $-0.012$ [$-0.034$, $+0.011$] \\
SC ft 2ch/MAE & 0.67 & 0.004 & 0.69 & $7.0\times10^{-4}$ & 0.66 & $7.0\times10^{-4}$ & 0.70 & $7.5\times10^{-4}$ & 0.62 & 0.031 & 0.665 [0.598, 0.712] & $-0.024$ [$-0.041$, $-0.005$] \\
Cytoself & 0.67 & 0.004 & 0.66 & $7.0\times10^{-4}$ & 0.62 & $7.0\times10^{-4}$ & 0.66 & $7.5\times10^{-4}$ & 0.56 & 0.196 & 0.626 [0.552, 0.681] & $-0.062$ [$-0.101$, $-0.021$] \\
\midrule
\multicolumn{13}{l}{\textit{Frozen (pretrained or engineered, no MisLocus training)}} \\
SC frozen 4ch/ViT & 0.67 & 0.003 & 0.67 & $7.0\times10^{-4}$ & 0.64 & $7.0\times10^{-4}$ & 0.72 & $7.5\times10^{-4}$ & 0.61 & 0.036 & 0.659 [0.583, 0.715] & $-0.030$ [$-0.066$, $+0.003$] \\
SC frozen 4ch/MAE & 0.66 & 0.004 & 0.67 & $7.0\times10^{-4}$ & 0.64 & $7.0\times10^{-4}$ & 0.68 & $7.5\times10^{-4}$ & 0.61 & 0.031 & 0.649 [0.582, 0.701] & $-0.039$ [$-0.073$, $-0.008$] \\
SC frozen 3ch/MAE & 0.68 & 0.003 & 0.67 & $7.0\times10^{-4}$ & 0.65 & $7.0\times10^{-4}$ & 0.70 & $7.5\times10^{-4}$ & 0.60 & 0.044 & 0.658 [0.588, 0.709] & $-0.031$ [$-0.060$, $-0.004$] \\
SC frozen 3ch/ViT & 0.67 & 0.004 & 0.67 & $7.0\times10^{-4}$ & 0.64 & $7.0\times10^{-4}$ & 0.72 & $7.5\times10^{-4}$ & 0.61 & 0.031 & 0.660 [0.588, 0.704] & $-0.029$ [$-0.066$, $+0.009$] \\
SC frozen 2ch/ViT & 0.68 & 0.003 & 0.67 & $7.0\times10^{-4}$ & 0.64 & $7.0\times10^{-4}$ & 0.72 & $7.5\times10^{-4}$ & 0.63 & 0.031 & 0.664 [0.594, 0.715] & $-0.024$ [$-0.049$, $+0.002$] \\
SC frozen 2ch/MAE & 0.68 & 0.003 & 0.68 & $7.0\times10^{-4}$ & 0.66 & $7.0\times10^{-4}$ & 0.71 & $7.5\times10^{-4}$ & 0.62 & 0.031 & 0.668 [0.602, 0.717] & $-0.020$ [$-0.048$, $+0.008$] \\
MorphEM ALL & 0.59 & 0.127 & 0.63 & 0.001 & 0.61 & 0.001 & 0.65 & 0.001 & 0.62 & 0.031 & 0.627 [0.557, 0.672] & $-0.061$ [$-0.113$, $-0.015$] \\
MorphEM GFP & 0.65 & 0.007 & 0.66 & $7.0\times10^{-4}$ & 0.63 & $7.0\times10^{-4}$ & 0.66 & 0.001 & 0.62 & 0.031 & 0.641 [0.589, 0.681] & $-0.048$ [$-0.070$, $-0.015$] \\
DINOv3 ViT-S ALL & 0.59 & 0.127 & 0.62 & 0.005 & 0.60 & 0.002 & 0.64 & 0.003 & 0.61 & 0.031 & 0.619 [0.556, 0.673] & $-0.070$ [$-0.130$, $-0.011$] \\
DINOv3 ViT-S GFP & 0.65 & 0.010 & 0.67 & $7.0\times10^{-4}$ & 0.62 & $7.0\times10^{-4}$ & 0.68 & $7.5\times10^{-4}$ & 0.60 & 0.043 & 0.643 [0.585, 0.688] & $-0.045$ [$-0.077$, $-0.010$] \\
CellProfiler ALL & 0.53 & 0.600 & 0.52 & 0.673 & 0.53 & 0.363 & 0.59 & 0.057 & 0.58 & 0.123 & 0.553 [0.512, 0.613] & $-0.136$ [$-0.188$, $-0.042$] \\
CellProfiler GFP & 0.59 & 0.118 & 0.55 & 0.240 & 0.56 & 0.048 & 0.60 & 0.022 & 0.55 & 0.305 & 0.566 [0.502, 0.652] & $-0.122$ [$-0.199$, $-0.017$] \\
\midrule
\multicolumn{13}{l}{\textit{Trivial baselines}} \\
Intensity GFP & n/m & n/m & n/m & n/m & n/m & n/m & n/m & n/m & n/m & n/m & n/m & n/m \\
Intensity ALL & 0.55 & 0.364 & 0.49 & 0.753 & 0.51 & 0.867 & 0.59 & 0.053 & 0.52 & 0.706 & 0.526 [0.477, 0.575] & $-0.163$ [$-0.238$, $-0.072$] \\
Intensity context & 0.48 & 0.670 & 0.45 & 0.181 & 0.48 & 0.611 & 0.53 & 0.491 & 0.49 & 0.877 & 0.488 [0.448, 0.550] & $-0.200$ [$-0.269$, $-0.093$] \\
\midrule
\multicolumn{11}{l}{Image settings, best minus worst mean (gene-bootstrap 95\% CI)} & \multicolumn{2}{l}{0.136 [0.065, 0.204]} \\
\bottomrule
\end{tabular}
\endgroup
}
\end{table}

\subsubsection{Additional reference-localization structure analyses}
\label{app:supp_results:hpa}

Four-channel fine-tuned SubCell achieves the highest aggregate HPA reference-localization retrieval across the 21 locations with at least three reference proteins (mean multi-label \texttt{mAP\_norm} 0.079 for SC ft/ViT and 0.078 for SC ft/MAE, with significant-only means of 0.171; Table~\ref{tab:hpa_numbers}, summarizing Figure~\ref{fig:axis3_hpa}). With 95\% gene-bootstrap confidence intervals, fine-tuned SubCell exceeds CellProfiler-GFP by $+0.017$ [0.000, 0.037] on mean \texttt{mAP\_norm}, whereas frozen SubCell, MorphEM, and DINOv3 cannot be distinguished from CellProfiler-GFP.

Across channels and model families, CellProfiler-GFP is competitive with frozen three-channel SubCell on mean \texttt{mAP\_norm} (0.061 vs.\ 0.063) and ties four-channel fine-tuned SubCell ViT/MAE and frozen three-channel SubCell ViT for the most BH-significant locations (8/21, 38.1\%), whereas CellProfiler-ALL drops to 0.042 and a single significant location, consistent with non-GFP CellProfiler features diluting localization signal. Three of CellProfiler-GFP's eight significant locations are sperm-tail labels (End-, Mid-, and Principal-piece) sharing 5--7 genes; in a post hoc 18-location sensitivity check excluding them, CellProfiler-GFP retains 5 of 18 significant locations vs.\ 8 of 18 for fine-tuned SubCell. Cytoself returns the lowest mean \texttt{mAP\_norm} among image settings (0.034) and only 2 significant locations, an inversion relative to its high hit rate in Section~\ref{sec:results:hits}.

\begin{table}[!htbp]
\centering
\tiny
\caption{\textbf{Image representation similarity for reference proteins annotated in HPA locations.} Per-representation location-level \texttt{mAP\_norm} across the 21 Human Protein Atlas (HPA) locations annotated to at least three reference proteins (underlying Figure~\ref{fig:axis3_hpa}), with gene-bootstrap 95\% CIs and an 18-location sensitivity column excluding sperm-tail labels. --: no significant locations.}
\label{tab:hpa_numbers}
\resizebox{\textwidth}{!}{\begingroup
\setlength{\tabcolsep}{3pt}
\begin{tabular}{lrrrrrr}
\toprule
Setting & \texttt{mAP\_norm} [gene-bootstrap CI] & \texttt{mAP\_norm}, significant locations & Significant locations & \% significant & Mean, no sperm tail & Sig., no sperm tail \\
\midrule
\multicolumn{7}{l}{\textit{Adapted (trained or fine-tuned on MisLocus images)}} \\
SC ft/ViT & 0.079 [0.057, 0.103] & 0.171 & 8 & 38.1\% & 0.084 & 8/18 \\
SC ft/MAE & 0.078 [0.058, 0.102] & 0.171 & 8 & 38.1\% & 0.085 & 8/18 \\
SC ft 3ch/ViT & 0.072 [0.054, 0.093] & 0.193 & 5 & 23.8\% & 0.076 & 5/18 \\
SC ft 2ch/ViT & 0.061 [0.045, 0.081] & 0.162 & 5 & 23.8\% & 0.067 & 5/18 \\
SC ft 3ch/MAE & 0.078 [0.059, 0.101] & 0.189 & 6 & 28.6\% & 0.082 & 6/18 \\
SC ft 2ch/MAE & 0.068 [0.050, 0.088] & 0.183 & 5 & 23.8\% & 0.071 & 5/18 \\
Cytoself & 0.034 [0.023, 0.049] & 0.111 & 2 & 9.5\% & 0.032 & 2/18 \\
\midrule
\multicolumn{7}{l}{\textit{Frozen (pretrained or engineered, no MisLocus training)}} \\
SC frozen 4ch/ViT & 0.066 [0.050, 0.084] & 0.182 & 5 & 23.8\% & 0.066 & 5/18 \\
SC frozen 4ch/MAE & 0.071 [0.053, 0.090] & 0.180 & 5 & 23.8\% & 0.074 & 5/18 \\
SC frozen 3ch/MAE & 0.063 [0.047, 0.082] & 0.168 & 5 & 23.8\% & 0.066 & 5/18 \\
SC frozen 3ch/ViT & 0.063 [0.045, 0.082] & 0.141 & 8 & 38.1\% & 0.053 & 5/18 \\
SC frozen 2ch/ViT & 0.044 [0.032, 0.062] & 0.115 & 4 & 19.0\% & 0.045 & 4/18 \\
SC frozen 2ch/MAE & 0.058 [0.043, 0.077] & 0.160 & 5 & 23.8\% & 0.059 & 5/18 \\
MorphEM ALL & 0.051 [0.038, 0.069] & 0.120 & 4 & 19.0\% & 0.057 & 4/18 \\
MorphEM GFP & 0.053 [0.039, 0.070] & 0.156 & 5 & 23.8\% & 0.057 & 5/18 \\
DINOv3 ViT-S ALL & 0.057 [0.043, 0.076] & 0.150 & 4 & 19.0\% & 0.062 & 4/18 \\
DINOv3 ViT-S GFP & 0.058 [0.043, 0.076] & 0.180 & 4 & 19.0\% & 0.060 & 4/18 \\
CellProfiler ALL & 0.042 [0.030, 0.056] & 0.119 & 1 & 4.8\% & 0.041 & 1/18 \\
CellProfiler GFP & 0.061 [0.041, 0.086] & 0.137 & 8 & 38.1\% & 0.052 & 5/18 \\
\midrule
\multicolumn{7}{l}{\textit{Trivial baselines}} \\
Intensity ALL & 0.025 [0.016, 0.039] & 0.139 & 1 & 4.8\% & 0.010 & 0/18 \\
Intensity context & 0.022 [0.011, 0.040] & -- & 0 & 0.0\% & 0.023 & 0/18 \\
\bottomrule
\end{tabular}
\endgroup
}
\end{table}

\FloatBarrier

\subsection{Validation and robustness analyses}
\label{app:validation}
\subsubsection{Evidence that the detected phenotype is mislocalization}
\label{app:validation:evidence}

MisLocus scores any reproducible variant-induced change in the image of the tagged protein. Three lines of evidence support calling this phenotype mislocalization.

\textit{The signal is biological rather than technical.} All scores are computed on held-out T4 plates never used to train classifiers or representations (Appendix~\ref{app:evaluation:heldout_split}), and control-calibrated thresholds call 3.6--4.2\% of XGBoost control comparisons hits (Appendix~\ref{app:evaluation:variant}). Hits reproduce across independent biological-replicate batches (Appendix~\ref{app:supp_results:hit_rules}), continuous scores separate pathogenic from benign variants within the same gene (Table~\ref{tab:predictors}), the cell-count baseline agrees with ClinVar and expert calls near chance (within-gene AUROC 0.52 and expert AUROC 0.51; Tables~\ref{tab:supp_hits_detail} and~\ref{tab:xgb_hit_rates_t4_gfp}), and retraining without 24 genes leaves their scores unchanged (Appendix~\ref{app:validation:heldout_genes}).

\textit{The signal is carried by the protein channel.} Features without the protein channel still produce hits, but those hits agree with neither ClinVar nor HPA localization and call at most 1 of the 9 expert positives (Appendix~\ref{app:validation:channels}). GFP-based features match or exceed all-channel features on within-gene ClinVar agreement in all six comparisons (MorphEM, DINOv3 ViT-S, and CellProfiler under XGBoost and PA, e.g., MorphEM 0.75 vs.\ 0.69; Table~\ref{tab:predictors_pa}), and frozen SubCell on DNA and GFP agrees better with ClinVar than on all four channels (0.75 vs.\ 0.70; Table~\ref{tab:supp_hits_detail}).

\textit{The phenotype includes changes in subcellular distribution.} Every image representation detects 8--9 of the 9 expert-called mislocalizations (Table~\ref{tab:supp_hit_rules}), scores rank the clear relocalizations called by blinded raters at the top (Appendix~\ref{app:validation:blinded_scoring}), and hits persist after matching cells on protein brightness (Appendix~\ref{app:validation:intensity}). Across the 19 image settings, representations that better organize reference proteins by HPA localization (Table~\ref{tab:hpa_numbers}) also agree more strongly with expert, clinical, and blinded labels under PA (Spearman $\rho = 0.54$--$0.75$, computed against Tables~\ref{tab:xgb_hit_rates_t4_gfp}, \ref{tab:predictors_pa}, \ref{tab:supp_hit_rules}, and~\ref{tab:val_heldout_profile}), though not under XGBoost ($\rho = 0.14$--$0.37$). The phenotype is not exclusively relocalization: protein intensity alone detects 8 of the 9 expert positives (Table~\ref{tab:supp_hit_rules}), and about two-thirds of XGBoost hits and three-fifths of PA hits are clear relocalizations or protein-channel changes not explained by brightness (Appendix~\ref{app:validation:hit_anatomy}).

\subsubsection{Agreement with expert mislocalization calls}
\label{app:validation:expert}

\begin{figure*}[!htbp]\centering
\includegraphics[width=.98\textwidth]{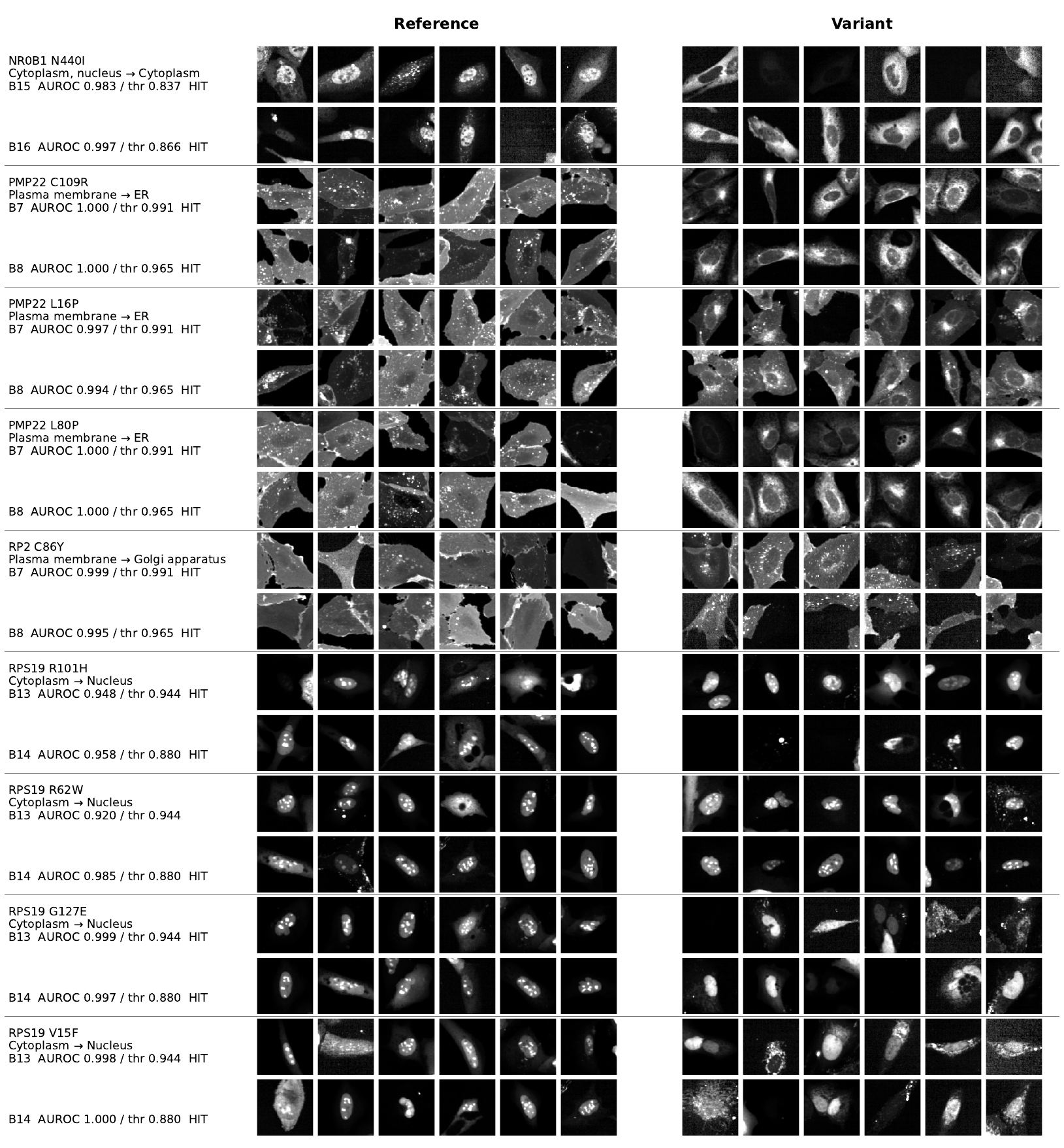}
\caption{\textbf{Paired reference--variant single-cell GFP panels for the 9 expert-called mislocalized variants.} Six randomly drawn T4 test cells per well for each batch in which the variant was scored. Each crop is scaled to its own 1st--99.5th percentile, matching the display used in blinded visual scoring (Figure~\ref{fig:val_blinded_examples}); crops whose 99.5th percentile falls below $2.5\times$ the allele background (1st percentile of displayed pixels for that allele) retain the shared allele window (6 of 216 crops). Per-cell scaling removes brightness differences: these variants are dimmer than their references (variant-to-reference mean GFP ratio of 0.20--0.66 over T4 test cells in the shown batches, e.g., RP2 C86Y 0.20, PMP22 L80P 0.52, and NR0B1 N440I 0.66). Each row lists the batch, fine-tuned SubCell ViT XGBoost AUROC, batch \v{S}id\'ak threshold, and hit call.}
\label{fig:val_paired_cells}
\end{figure*}

Table~\ref{tab:xgb_hit_rates_t4_gfp} compares continuous scores and hit precision against the calls of \citet{Lacoste2024_39353438} across the 64 variants imaged in both studies (9 mislocalized, 55 unchanged), and Table~\ref{tab:supp_hit_rules} gives the positives called by every setting. Table~\ref{tab:val_expert_positives} lists the annotated localization changes and compartments for each of the 9 expert positives alongside the majority label from our three blinded raters (Appendix~\ref{app:validation:blinded_scoring}), who call a clear localization difference for 6 of the 9. Assay differences likely account for the two RPS19 disagreements: \citet{Lacoste2024_39353438} imaged 3xFLAG-tagged constructs in HeLa cells and annotated reference RPS19 as cytoplasmic, whereas in MisLocus (mNeonGreen-tagged in U2OS cells) reference RPS19 is already partly nuclear, making the annotated shift harder to see visually. For the third discordant variant (PMP22 L16P), two of three raters scored it as unchanged. Figure~\ref{fig:val_paired_cells} displays GFP-channel single-cell panels for all 9 expert positives.

\begin{table*}[!htbp]\centering\tiny
\caption{\textbf{The 9 expert-called mislocalizations.} Localization change and compartments as annotated by \citet{Lacoste2024_39353438} (their Table~S1, compartments merged over annotated plates), majority blinded visual rating (counts out of raters giving a definite answer; Appendix~\ref{app:validation:blinded_scoring}), and whether fine-tuned SubCell ViT calls the variant a hit (XGBoost / PA).}
\label{tab:val_expert_positives}
\begin{tabular}{lp{0.12\textwidth}p{0.15\textwidth}p{0.15\textwidth}rp{0.13\textwidth}c}
\toprule
Variant & Authors' change & Reference (authors) & Variant (authors) & Plates (authors) & Blinded rating & Hit (XGB / PA) \\
\midrule
PMP22 C109R & Plasma membrane $\to$ ER & Golgi, plasma membrane, vesicles & ER & 2 & different (3/3) & yes / yes \\
PMP22 L16P & Plasma membrane $\to$ ER & Golgi, plasma membrane, vesicles & ER, Golgi, plasma membrane, vesicles & 2 & same (2/3) & yes / yes \\
PMP22 L80P & Plasma membrane $\to$ ER & Golgi, plasma membrane, vesicles & ER & 2 & different (3/3) & yes / yes \\
RP2 C86Y & Plasma membrane $\to$ Golgi & Plasma membrane & Golgi, plasma membrane, vesicles & 2 & different (2/3) & yes / yes \\
NR0B1 N440I & Cytoplasm and nucleus $\to$ cytoplasm & Cytoplasm, foci/aggregates, nucleus & Cytoplasm & 2 & different (3/3) & yes / yes \\
RPS19 R101H & Cytoplasm $\to$ nucleus & Cytoplasm & Nucleoli, nucleus, cytoplasm & 2 & same (2/2) & yes / no \\
RPS19 R62W & Cytoplasm $\to$ nucleus & Cytoplasm & Cytoplasm, nuclear membrane, nucleus & 2 & same (3/3) & yes / yes \\
RPS19 G127E & Cytoplasm $\to$ nucleus & Cytoplasm & Cytoplasm, nucleus & 2 & different (2/3) & yes / yes \\
RPS19 V15F & Cytoplasm $\to$ nucleus & Cytoplasm & Cytoplasm, nucleus & 1 & different (2/2) & yes / yes \\
\bottomrule
\end{tabular}
\end{table*}

\FloatBarrier
\subsubsection{Blinded visual scoring on held-out genes}
\label{app:validation:blinded_scoring}

\begin{figure*}[!htbp]\centering
\includegraphics[width=.95\textwidth]{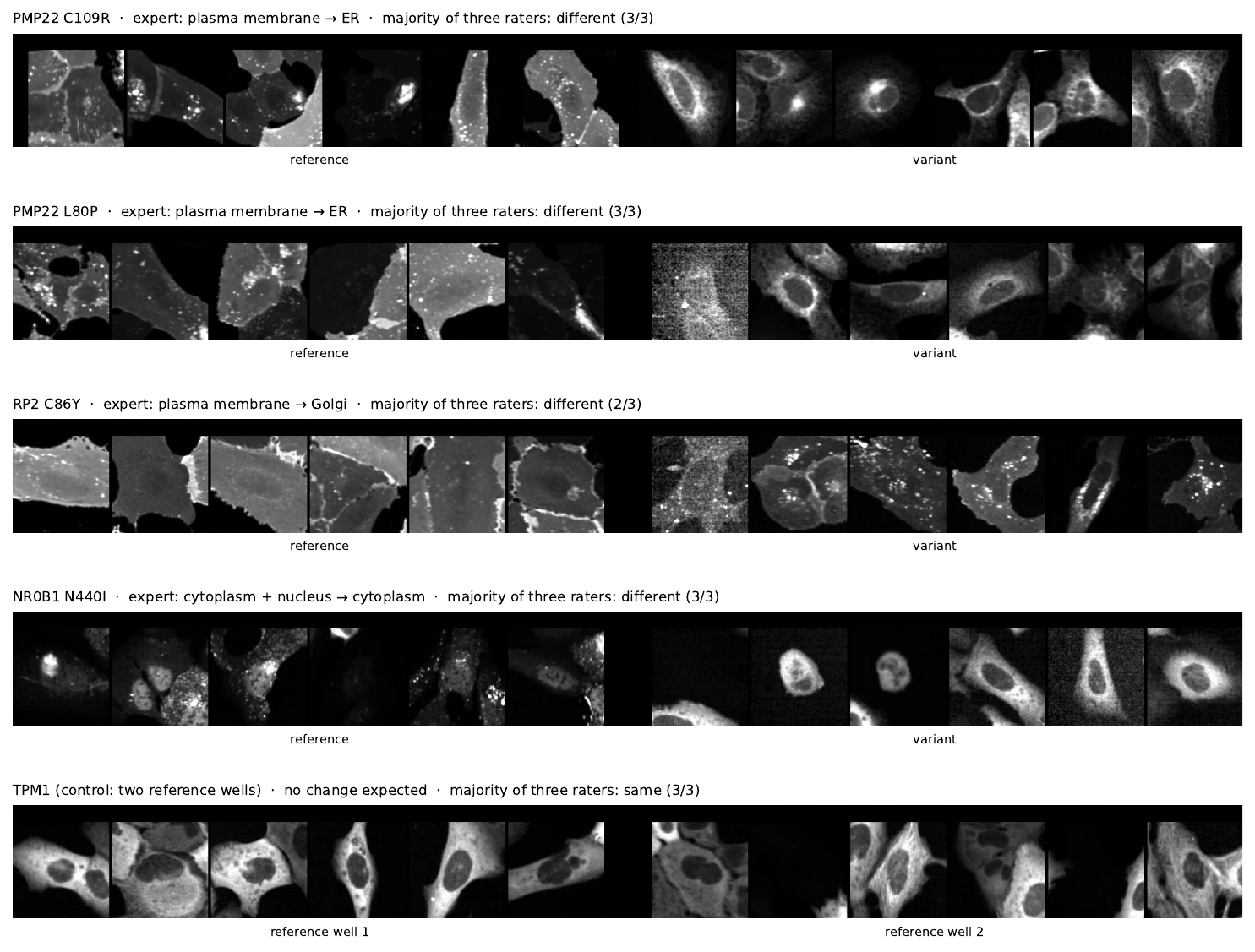}
\caption{\textbf{Examples from the blinded visual scoring.} Six per-cell normalized GFP crops of the reference (left) and variant (right), as presented to raters (sides were randomized during scoring and ordered here for display). Top four rows: expert-called mislocalizations in the held-out genes rated different by a majority of raters (3, 3, 2, and 3 of 3 raters). Bottom row: a reference-versus-reference control pair rated the same by all three raters.}
\label{fig:val_blinded_examples}
\end{figure*}

To evaluate visual agreement on variants not selected by model calls, three raters independently compared GFP images of each variant against its paired reference without knowing the variant identity, clinical labels, or model scores. Each item displayed six GFP crops per side from the same T4 plate, labeled only A and B (sides randomized), shown at both original intensity and per-cell normalized intensity (Figure~\ref{fig:val_blinded_examples}). Raters scored a difference only for a clear, obvious change in subcellular localization or pattern; brightness or abundance changes and subtle or partial redistributions were scored as no difference, so these labels mark clear relocalization only. Each rater scored all 162 variants of the 24 held-out genes (Appendix~\ref{app:representations:heldout_genes}) plus 12 reference-versus-reference control pairs (174 items total, identical images and written criterion). The first rater was one of the authors, and the third rater could additionally mark brightness-only differences (counted as no relocalization). ``Unsure'' answers (mostly nearly dark items) were excluded; counting them as differences labels all 162 variants (35 clear relocalizations) and lowers learned-representation AUROC to 0.78--0.84 under XGBoost and 0.81--0.87 under PA, still well above every intensity and cell-count baseline (0.40--0.66). Majority-of-three manual labels are released with the benchmark.

The first and third raters agree strongly (Cohen's $\kappa = 0.77$, 94\% agreement), whereas the second agrees moderately with both ($\kappa = 0.39$ and $0.36$, 75--76\%) owing to a lower calling threshold (calling 35\% of variants and 6 of 12 control pairs different, versus 15--16\% of variants and 1 of 10 and 2 of 9 control pairs, respectively, for the first and third raters). Defining majority-of-three labels (at least two raters calling clear relocalization vs.\ at least two rating same or brightness-only, ignoring unsure answers) assigns labels to 154 of 162 variants, of which 27 are clear relocalizations (18\% [12\%, 24\%]). These majority labels agree with the published expert calls ($\kappa = 0.59$, 6 of 9 positives; Table~\ref{tab:val_expert_positives}) and call 2 of 11 control pairs different, indicating that a small fraction of ``different'' calls may reflect well-to-well variation.

All released and frozen learned image representations rank these 27 clear relocalizations at the top (AUROC 0.91--0.94 under XGBoost, 0.88--0.95 under PA; Table~\ref{tab:val_heldout_profile}), with XGBoost hit calls recovering 78--93\% of them, whereas all-channel CellProfiler is lowest among image settings (0.86 XGBoost, 0.70 PA) and all-channel and context-only intensity baselines fail to rank them (0.47--0.56 and 0.37--0.39). Models retrained without these 24 genes match the released models closely (Appendix~\ref{app:validation:heldout_genes}). The ranking is also robust to the consensus rule: against variants called by all three raters (14 of 136), AUROC is 0.93--0.98 under XGBoost and 0.89--0.99 under PA, and against those called by both the first and second raters (19 of 150), 0.97--0.99 and 0.91--0.99.

As expected, representations call more hits than clear relocalizations because MisLocus scores any reproducible change in the protein image; precision of learned-representation hits against these blinded labels (0.32--0.66) therefore represents the fraction of hits that are overt relocalizations rather than a false-positive rate (decomposed further in Appendix~\ref{app:validation:hit_anatomy}).

\FloatBarrier
\subsubsection{Protein channel, context stains, and trivial baselines}
\label{app:validation:channels}

\paragraph{GFP-based, all-channel, and context-only features.}
To test whether mislocalization signal resides in the tagged protein channel, we compared GFP-based, all-channel (ALL), and context-only features (dropping all GFP-derived CellProfiler features, or the GFP block of MorphEM and DINOv3, leaving DNA, AGP, and Mito; Table~\ref{tab:val_channel_ablation}). Context-only features still produce XGBoost hits (8--27\%). They show weak clinical agreement (within-gene ClinVar AUROC 0.56--0.60 under XGBoost and 0.49--0.55 under PA, none significant) and resolve no significant HPA location (mean 0.013--0.014, 0 of 21). Under XGBoost, both context-only embeddings weakly distinguish mislocalized from unchanged variants (AUROC 0.69, permutation $p=0.03$). Each detects 1 of the 9 variants that experts classified as mislocalized. The corresponding GFP embeddings reach within-gene ClinVar AUROC 0.72--0.75 and detect 8--9 of the 9.

\begin{table*}[!htbp]\centering\tiny
\caption{\textbf{GFP-based, all-channel (ALL), and context-only features.} All available variants (980 XGBoost, 993 PA). \emph{Score}: gene-balanced XGBoost AUROC. \emph{Hits}: pooled \v{S}id\'ak hit rate (XGBoost / PA). \emph{ClinVar}: within-gene AUROC (XGBoost / PA; $^{*}$BH $q<0.05$, two-sided within-gene permutation test across these three context-only settings and Table~\ref{tab:predictors_pa} excluding the fine-tuned channel grid). \emph{Expert}: \citet{Lacoste2024_39353438} positives called (of 9, XGBoost / PA). \emph{HPA}: mean \texttt{mAP\_norm} (significant locations of 21).}
\label{tab:val_channel_ablation}
\begin{tabular}{llrrrrr}
\toprule
Representation & Features & Score & Hits (\%) & ClinVar within-gene & Expert & HPA \\
\midrule
CellProfiler & GFP & 0.785 & 22 / 4 & 0.72$^{*}$ / 0.59 & 8 / 1 & 0.061 (8) \\
 & ALL & 0.768 & 37 / 3 & 0.68$^{*}$ / 0.53 & 8 / 1 & 0.042 (1) \\
 & Context only & 0.683 & 27 / 7 & 0.56 / 0.55 & 1 / 0 & 0.013 (0) \\
\midrule
MorphEM & GFP & 0.728 & 37 / 27 & 0.75$^{*}$ / 0.65$^{*}$ & 9 / 6 & 0.053 (5) \\
 & ALL & 0.762 & 19 / 15 & 0.69$^{*}$ / 0.59 & 9 / 5 & 0.051 (4) \\
 & Context only & 0.664 & 8 / 6 & 0.60 / 0.49 & 1 / 0 & 0.014 (0) \\
\midrule
DINOv3 ViT-S & GFP & 0.728 & 41 / 26 & 0.72$^{*}$ / 0.65$^{*}$ & 8 / 6 & 0.058 (4) \\
 & ALL & 0.756 & 25 / 14 & 0.67$^{*}$ / 0.59 & 8 / 5 & 0.057 (4) \\
 & Context only & 0.655 & 9 / 5 & 0.57 / 0.51 & 1 / 0 & 0.013 (0) \\
\bottomrule
\end{tabular}
\end{table*}

Comparing GFP and ALL XGBoost hits across all 980 variants exposes opposite behaviors for CellProfiler and MorphEM. For CellProfiler, 196 variants are hits in both settings, 23 in GFP only, and 171 in ALL only; those 171 ALL-only hits draw only 22\% of classifier importance from GFP features (vs.\ 57\% for shared hits and 15\% for non-hits), relying instead on DNA (42\%) and non-GFP intensity (32\%), capture none of the 9 expert positives (all 8 CellProfiler positives are shared), and show only weak, non-significant ClinVar enrichment (within-gene odds ratio 2.1, $p=0.05$). MorphEM shows the reverse pattern: only 6 of its 183 ALL hits are not GFP hits, all 9 expert positives are shared, and MorphEM's GFP-only hits are 95\% ClinVar pathogenic or likely pathogenic (within-gene odds ratio 42, $p<0.001$).

\paragraph{Trivial baselines and DINOv3.}
\label{app:validation:baselines}
Intensity-only baselines reach XGBoost hit rates of 23--27\% (and 35\% under PA for all-channel intensity) at standard control hit rates, yet agree with ClinVar and expert calls near chance, except for GFP intensity (within-gene ClinVar AUROC 0.65, 8 of 9 expert positives). Site-level cell count fails on every axis (8\% hits, ClinVar 0.52, 1 of 9 expert positives), and every learned image setting exceeds every trivial baseline on expert-label AUROC across the 64 overlapping variants (Table~\ref{tab:supp_hit_rules}). Meanwhile, the natural-image encoder DINOv3 ViT-S performs on par with the microscopy foundation model MorphEM (protein channel: DINOv3 41\% hits, within-gene ClinVar 0.72, 8 of 9 expert positives, HPA 0.058; MorphEM 37\%, 0.75, 9 of 9, 0.053; Table~\ref{tab:val_channel_ablation}).

\FloatBarrier
\subsubsection{Fine-tuning and input-channel ablations}
\label{app:validation:ft_channels}

To separate the effect of context stains from that of cohort fine-tuning, we fine-tuned SubCell ViT and MAE on all genes with two (DNA, GFP), three (AGP, DNA, GFP), and four (AGP, Mito, DNA, GFP) input channels using the same recipe and seed (Table~\ref{tab:val_ft_channel_grid}). Fine-tuning raises gene-balanced XGBoost AUROC by a nearly constant margin across every channel count---ViT by $+0.024$, $+0.028$, and $+0.023$, and MAE by $+0.021$, $+0.025$, and $+0.030$ over the channel-matched frozen checkpoint---and at every channel count the fine-tuning gains on held-out and seen genes agree within confidence intervals (Table~\ref{tab:val_heldout_retraining}). Every fine-tuned model detects all 9 expert positives under XGBoost (expert AUROC 0.90--0.92).

Adding context channels, however, introduces a task trade-off. Additional channels consistently raise XGBoost AUROC (ViT: 0.752, 0.772, and 0.808; MAE: 0.757, 0.767, and 0.799 for two, three, and four channels) and HPA retrieval (ViT: 0.061, 0.072, and 0.079; MAE: 0.068, 0.078, and 0.078, saturating at three channels), whereas within-gene clinical agreement peaks at three channels (gene-balanced 0.82 and 0.83) and is lowest at four (0.75 and 0.78). Thus, the gain from fine-tuning depends on neither the channel set nor the backbone, whereas the higher absolute scores of four-channel models depend on the added context stains.

\begin{table*}[!htbp]\centering\small
\caption{\textbf{Fine-tuned and frozen SubCell ViT and MAE with two, three, and four input channels.} All genes, all available variants. \emph{XGBoost AUROC}: gene-balanced mean AUROC with gene-bootstrap 95\% CI. \emph{PA}: gene-balanced \texttt{mAP\_norm} floored at 0. \emph{ClinVar}: within-gene AUROC, pair-weighted / gene-balanced ($^{*}$BH $q<0.05$, two-sided within-gene permutation test as in Table~\ref{tab:predictors_pa}). \emph{Expert}: XGBoost AUROC against \citet{Lacoste2024_39353438} labels (positives called of 9). \emph{HPA}: mean \texttt{mAP\_norm} over 21 locations (significant locations). \emph{Hits}: pooled \v{S}id\'ak hit rate under XGBoost.}
\label{tab:val_ft_channel_grid}
\begin{adjustbox}{max width=\textwidth}
\begin{tabular}{llcccccc}
\toprule
Model & Channels & XGBoost AUROC & PA & ClinVar (XGBoost) & Expert (XGBoost) & HPA & Hits \\
\midrule
\multicolumn{8}{l}{\textit{SubCell ViT}} \\
Fine-tuned & DNA, GFP & 0.752 [0.732, 0.775] & 0.401 & 0.76$^{*}$ / 0.77$^{*}$ & 0.92 (9/9) & 0.061 (5) & 38\% \\
Fine-tuned & AGP, DNA, GFP & 0.772 [0.751, 0.794] & 0.366 & 0.75$^{*}$ / 0.82$^{*}$ & 0.91 (9/9) & 0.072 (5) & 27\% \\
Fine-tuned & AGP, Mito, DNA, GFP & 0.808 [0.789, 0.829] & 0.398 & 0.71$^{*}$ / 0.75$^{*}$ & 0.90 (9/9) & 0.079 (8) & 33\% \\
Frozen & DNA, GFP & 0.728 [0.708, 0.751] & 0.353 & 0.75$^{*}$ / 0.77$^{*}$ & 0.91 (9/9) & 0.044 (4) & 35\% \\
Frozen & AGP, DNA, GFP & 0.743 [0.723, 0.765] & 0.317 & 0.74$^{*}$ / 0.74$^{*}$ & 0.91 (8/9) & 0.063 (8) & 19\% \\
Frozen & AGP, Mito, DNA, GFP & 0.784 [0.765, 0.806] & 0.352 & 0.70$^{*}$ / 0.74$^{*}$ & 0.91 (9/9) & 0.066 (5) & 27\% \\
\midrule
\multicolumn{8}{l}{\textit{SubCell MAE}} \\
Fine-tuned & DNA, GFP & 0.757 [0.736, 0.780] & 0.402 & 0.75$^{*}$ / 0.79$^{*}$ & 0.91 (9/9) & 0.068 (5) & 40\% \\
Fine-tuned & AGP, DNA, GFP & 0.767 [0.746, 0.791] & 0.374 & 0.76$^{*}$ / 0.83$^{*}$ & 0.90 (9/9) & 0.078 (6) & 26\% \\
Fine-tuned & AGP, Mito, DNA, GFP & 0.799 [0.780, 0.821] & 0.394 & 0.71$^{*}$ / 0.78$^{*}$ & 0.90 (9/9) & 0.078 (8) & 37\% \\
Frozen & DNA, GFP & 0.736 [0.715, 0.758] & 0.367 & 0.75$^{*}$ / 0.79$^{*}$ & 0.91 (9/9) & 0.058 (5) & 37\% \\
Frozen & AGP, DNA, GFP & 0.742 [0.721, 0.765] & 0.340 & 0.75$^{*}$ / 0.81$^{*}$ & 0.91 (9/9) & 0.063 (5) & 23\% \\
Frozen & AGP, Mito, DNA, GFP & 0.770 [0.750, 0.792] & 0.344 & 0.70$^{*}$ / 0.81$^{*}$ & 0.91 (9/9) & 0.071 (5) & 25\% \\
\bottomrule
\end{tabular}
\end{adjustbox}
\end{table*}

\FloatBarrier
\subsubsection{Intensity controls and per-cell normalization}
\label{app:validation:intensity}

\paragraph{GFP-intensity matching.}
To separate subcellular redistribution from protein-abundance shifts, we evaluated nine representative settings (fine-tuned SubCell ViT and MAE, frozen three-channel SubCell ViT and MAE, Cytoself, and CellProfiler and MorphEM on GFP and ALL) on reference and variant cells matched on plate-normalized GFP intensity, alongside a random-subset control keeping the exact same number of cells per comparison (Table~\ref{tab:val_intensity_controls}). Differences between matched and random subsets isolate intensity effects, whereas differences between full data and random subsets reflect reduced cell counts. We first retain cells in the overlap of the reference and variant GFP intensity windows (25th--75th percentiles), widening to the 10th--90th percentiles if either side retains fewer than 20 cells. Joint four-channel matching uses the 10th--90th percentile windows jointly across all four channels. We require at least 20 cells per side and downsample the larger group to at most a $3{:}1$ ratio using seed 42 for both matching and the random-subset control.

Under XGBoost, GFP matching removes no more hits than random subsampling in eight of nine settings (e.g., fine-tuned SubCell ViT 30.4\% vs.\ 22.4\%, MAE 34.2\% vs.\ 24.2\%, MorphEM-GFP 32.2\% vs.\ 29.0\%, CellProfiler-ALL 25.1\% vs.\ 18.4\%), and the two are nearly equal for Cytoself (31.9\% vs.\ 32.3\%). Hit loss after matching is therefore driven primarily by cell loss rather than intensity, and fine-tuned SubCell retains significant within-gene ClinVar agreement after matching (AUROC 0.67 and 0.66, $p_\text{BH}=0.004$). Continuous scores drop slightly more under matching than under random subsampling (XGBoost AUROC by up to 0.03 for learned settings while CellProfiler rises slightly; fine-tuned SubCell PA \texttt{mAP\_norm} 0.27 vs.\ 0.32), and Cytoself's PA hit rate falls more steeply (3.1\% vs.\ 8.2\%), indicating that part of the continuous score tracks protein brightness. Joint four-channel matching retains fewer and different variants (707 XGBoost, 686 PA), so its hit rates are not directly comparable.

\paragraph{CellProfiler intensity-feature removal.}
Consistent with the TreeSHAP analysis (Appendix~\ref{app:supp_results:null_intensity}), removing all intensity features lowers CellProfiler-ALL's supervised hit rate from 37.4\% to 27.2\%, whereas removing only GFP-intensity features barely changes it (36.3\%; Table~\ref{tab:val_intensity_controls}).

\begin{table*}[!tb]\centering\tiny
\caption{\textbf{Intensity-controlled evaluation.} GFP-intensity matching of reference and variant cells, same-size random subsampling per comparison, four-channel intensity matching (nine representative settings), and CellProfiler intensity-feature removal, all under the \v{S}id\'ak rule. Each matching condition is reported on its shared variant set ($n$); intensity-feature removal uses the variants of Table~\ref{tab:xgb_hit_rates_t4_gfp}. ClinVar$_\text{wg}$: within-gene ClinVar AUROC (within-gene permutation $p_\text{BH}$ adjusted across settings per condition). Gene-balanced [CI]: gene-balanced hit rate with gene-bootstrap 95\% CI. AUROC$_\text{gm}$, mAP$_\text{gm}$: gene-balanced mean score.}
\label{tab:val_intensity_controls}
\resizebox{\textwidth}{!}{\begingroup
\setlength{\tabcolsep}{3pt}
\begin{tabular}{ll|rrrrrr|rrrrrr}
\toprule
 & & \multicolumn{6}{c|}{XGBoost} & \multicolumn{6}{c}{PA (\v{S}id\'ak re-call)} \\
\cmidrule(lr){3-8} \cmidrule(lr){9-14}
Setting & Control & $n$ & Hits \% & Gene-balanced [CI] & AUROC$_\text{gm}$ & ClinVar$_\text{wg}$ & $p_\text{BH}$ & $n$ & Hits \% & Gene-balanced [CI] & mAP$_\text{gm}$ & ClinVar$_\text{wg}$ & $p_\text{BH}$ \\
\midrule
SC ft/ViT & unmatched & 980 & 33.2 & 32 [25--38] & 0.808 & 0.71 & $5.6\times10^{-4}$ & 993 & 28.7 & 31 [24--38] & 0.398 & 0.69 & 0.004 \\
 & GFP-intensity matched & 929 & 30.4 & 33 [26--39] & 0.765 & 0.67 & 0.004 & 924 & 22.8 & 24 [18--30] & 0.274 & 0.66 & 0.027 \\
 & Random same-size subset & 929 & 22.4 & 25 [19--31] & 0.779 & 0.70 & $7.5\times10^{-4}$ & 924 & 19.4 & 22 [17--29] & 0.319 & 0.67 & 0.008 \\
 & 4-channel intensity matched & 707 & 39.6 & 41 [33--48] & 0.740 & 0.80 & $6.4\times10^{-4}$ & 686 & 19.0 & 17 [12--23] & 0.244 & 0.68 & 0.016 \\
\midrule
SC ft/MAE & unmatched & 980 & 36.5 & 34 [27--41] & 0.799 & 0.71 & $5.6\times10^{-4}$ & 993 & 30.8 & 34 [27--40] & 0.394 & 0.68 & 0.004 \\
 & GFP-intensity matched & 929 & 34.2 & 34 [27--41] & 0.751 & 0.66 & 0.004 & 924 & 21.8 & 22 [17--29] & 0.268 & 0.66 & 0.027 \\
 & Random same-size subset & 929 & 24.2 & 26 [20--32] & 0.761 & 0.70 & 0.001 & 924 & 18.1 & 21 [15--27] & 0.305 & 0.67 & 0.008 \\
 & 4-channel intensity matched & 707 & 41.6 & 51 [43--59] & 0.725 & 0.75 & $6.4\times10^{-4}$ & 686 & 16.8 & 16 [11--22] & 0.242 & 0.69 & 0.016 \\
\midrule
SC frozen 3ch/MAE & unmatched & 980 & 22.8 & 28 [21--34] & 0.742 & 0.75 & $5.6\times10^{-4}$ & 993 & 29.7 & 33 [26--40] & 0.340 & 0.68 & 0.004 \\
 & GFP-intensity matched & 929 & 25.0 & 27 [20--33] & 0.690 & 0.73 & 0.003 & 924 & 14.2 & 14 [10--20] & 0.193 & 0.60 & 0.112 \\
 & Random same-size subset & 929 & 16.4 & 21 [15--28] & 0.713 & 0.75 & $7.5\times10^{-4}$ & 924 & 14.4 & 18 [13--25] & 0.248 & 0.71 & 0.002 \\
 & 4-channel intensity matched & 707 & 34.7 & 40 [32--48] & 0.676 & 0.78 & $6.4\times10^{-4}$ & 686 & 10.3 & 10 [6--15] & 0.172 & 0.61 & 0.185 \\
\midrule
SC frozen 3ch/ViT & unmatched & 980 & 19.4 & 24 [18--31] & 0.743 & 0.74 & $5.6\times10^{-4}$ & 993 & 28.6 & 30 [23--36] & 0.317 & 0.67 & 0.004 \\
 & GFP-intensity matched & 929 & 19.7 & 23 [17--30] & 0.687 & 0.70 & 0.003 & 924 & 9.1 & 11 [7--15] & 0.137 & 0.60 & 0.112 \\
 & Random same-size subset & 929 & 16.7 & 22 [16--29] & 0.716 & 0.77 & $7.5\times10^{-4}$ & 924 & 13.7 & 18 [13--25] & 0.231 & 0.67 & 0.006 \\
 & 4-channel intensity matched & 707 & 38.3 & 48 [40--56] & 0.678 & 0.77 & $6.4\times10^{-4}$ & 686 & 7.9 & 5 [3--8] & 0.122 & 0.58 & 0.302 \\
\midrule
MorphEM ALL & unmatched & 980 & 18.7 & 22 [16--28] & 0.762 & 0.69 & $5.6\times10^{-4}$ & 993 & 14.8 & 17 [12--22] & 0.255 & 0.59 & 0.116 \\
 & GFP-intensity matched & 929 & 16.0 & 19 [13--25] & 0.723 & 0.67 & 0.004 & 924 & 7.8 & 8 [5--12] & 0.175 & 0.59 & 0.143 \\
 & Random same-size subset & 929 & 12.9 & 15 [10--21] & 0.727 & 0.69 & 0.001 & 924 & 6.2 & 8 [4--12] & 0.193 & 0.61 & 0.053 \\
 & 4-channel intensity matched & 707 & 23.2 & 26 [19--33] & 0.706 & 0.74 & $6.4\times10^{-4}$ & 686 & 7.1 & 8 [4--13] & 0.160 & 0.53 & 0.715 \\
\midrule
MorphEM GFP & unmatched & 980 & 36.8 & 46 [39--54] & 0.728 & 0.75 & $5.6\times10^{-4}$ & 993 & 27.2 & 35 [28--42] & 0.359 & 0.65 & 0.007 \\
 & GFP-intensity matched & 929 & 32.2 & 41 [34--48] & 0.690 & 0.68 & 0.004 & 924 & 17.2 & 22 [15--28] & 0.238 & 0.61 & 0.101 \\
 & Random same-size subset & 929 & 29.0 & 40 [33--47] & 0.700 & 0.75 & $7.5\times10^{-4}$ & 924 & 18.2 & 22 [16--28] & 0.278 & 0.70 & 0.002 \\
 & 4-channel intensity matched & 707 & 36.1 & 46 [37--54] & 0.679 & 0.76 & $6.4\times10^{-4}$ & 686 & 13.4 & 14 [8--19] & 0.225 & 0.63 & 0.125 \\
\midrule
Cytoself & unmatched & 980 & 43.1 & 51 [44--59] & 0.695 & 0.72 & $5.6\times10^{-4}$ & 993 & 16.2 & 17 [13--22] & 0.199 & 0.67 & 0.004 \\
 & GFP-intensity matched & 929 & 31.9 & 36 [29--43] & 0.634 & 0.70 & 0.002 & 924 & 3.1 & 3 [1--5] & 0.076 & 0.61 & 0.101 \\
 & Random same-size subset & 929 & 32.3 & 47 [39--54] & 0.667 & 0.71 & $7.5\times10^{-4}$ & 924 & 8.2 & 8 [5--12] & 0.136 & 0.64 & 0.012 \\
 & 4-channel intensity matched & 707 & 27.4 & 29 [22--36] & 0.622 & 0.67 & 0.009 & 686 & 3.1 & 2 [0--4] & 0.082 & 0.69 & 0.019 \\
\midrule
CellProfiler ALL & unmatched & 980 & 37.4 & 35 [29--41] & 0.768 & 0.68 & 0.001 & 993 & 2.9 & 1 [0--3] & 0.076 & 0.53 & 0.572 \\
 & GFP-intensity matched & 929 & 25.1 & 26 [20--32] & 0.761 & 0.66 & 0.004 & 924 & 0.0 & 0 [0--0] & 0.036 & 0.45 & 0.427 \\
 & Random same-size subset & 929 & 18.4 & 20 [14--26] & 0.756 & 0.68 & 0.001 & 924 & 0.1 & 0 [0--0] & 0.047 & 0.51 & 0.810 \\
 & 4-channel intensity matched & 707 & 33.2 & 30 [23--36] & 0.709 & 0.69 & 0.004 & 686 & 0.0 & 0 [0--0] & 0.040 & 0.50 & 0.964 \\
\midrule
CellProfiler GFP & unmatched & 980 & 22.3 & 24 [18--30] & 0.785 & 0.72 & $5.6\times10^{-4}$ & 993 & 3.8 & 4 [2--6] & 0.106 & 0.59 & 0.116 \\
 & GFP-intensity matched & 929 & 14.1 & 17 [12--22] & 0.754 & 0.74 & 0.002 & 924 & 0.3 & 0 [0--0] & 0.040 & 0.50 & 0.994 \\
 & Random same-size subset & 929 & 13.6 & 20 [14--25] & 0.745 & 0.72 & $7.5\times10^{-4}$ & 924 & 0.1 & 0 [0--0] & 0.064 & 0.58 & 0.169 \\
 & 4-channel intensity matched & 707 & 27.9 & 27 [20--34] & 0.723 & 0.77 & $6.4\times10^{-4}$ & 686 & 0.0 & 0 [0--0] & 0.043 & 0.58 & 0.302 \\
\midrule
CellProfiler GFP, no intensity & intensity features removed & 980 & 23.3 & 25 [19--31] & 0.780 & 0.71 & 0.001 & 993 & 3.7 & 3 [2--5] & 0.103 & 0.58 & 0.340 \\
\midrule
CellProfiler ALL, no intensity & intensity features removed & 980 & 27.2 & 25 [20--31] & 0.736 & 0.65 & 0.006 & 993 & 2.4 & 1 [0--2] & 0.074 & 0.53 & 0.610 \\
\midrule
CellProfiler ALL, no GFP intensity & GFP-intensity features removed & 980 & 36.3 & 33 [27--39] & 0.764 & 0.67 & 0.001 & 993 & 2.4 & 1 [0--2] & 0.075 & 0.53 & 0.610 \\
\bottomrule
\end{tabular}
\endgroup
}
\end{table*}

\paragraph{SubCell without per-cell normalization.}
Per-cell normalization does not explain the performance gap between SubCell and CellProfiler. Because standard SubCell preprocessing scales each crop individually to $[0, 1]$---removing inter-cell intensity differences---we re-extracted frozen three-channel SubCell ViT and MAE embeddings using a single fixed scale per plate and channel (the 0.1st and 99.9th percentiles of up to 1,024 reference cells per plate, clipped to $[0, 1]$ and fixed before extraction), keeping all other steps identical. Relative to per-cell-normalized features from the same extractor (within 0.001 of released gene-balanced scores), fixed per-plate scaling changes gene-balanced XGBoost AUROC by only $+0.004$ [$-0.000$, $+0.008$] for ViT (0.747 vs.\ 0.743; signed zero reflects rounding to three decimals) and $+0.008$ [$+0.003$, $+0.014$] for MAE, leaves expert AUROC at 0.91 and blinded-label AUROC at 0.92--0.94, and slightly lowers PA \texttt{mAP\_norm} (ViT 0.307 vs.\ 0.316, MAE 0.336 vs.\ 0.339, floored at 0). CellProfiler-GFP still leads fixed-scale ViT under XGBoost (0.785; $+0.038$ [$+0.026$, $+0.051$]) and trails sharply under PA (0.106), and fixed-scale scores correlate slightly less with the GFP-intensity baseline within genes (Spearman $\rho = 0.59$ vs.\ $0.63$ for ViT; $0.58$ vs.\ $0.62$ for MAE).

\FloatBarrier
\subsubsection{Generalization to 24 held-out genes}
\label{app:validation:heldout_genes}

\paragraph{Held-out-gene retraining on the standard benchmark.}
To test whether training on allele identity explains the performance of MisLocus-trained models, we retrained fine-tuned SubCell (ViT and MAE across two, three, and four channels) and Cytoself with all cells of the 24 held-out genes (162 variants, including all 9 expert positives) excluded from training and validation (Appendix~\ref{app:representations:heldout_genes}; evaluated on the Table~\ref{tab:xgb_hit_rates_t4_gfp} standard in Table~\ref{tab:val_heldout_retraining}).

We used seed 42 for the primary fine-tuned SubCell ViT model and seeds 43 and 44 to assess seed sensitivity. On the 24 held-out genes, retrained models match the released all-gene models within seed-level noise (three released seeds of SC ft/ViT vary by 0.002 AUROC): retrained SC ft/ViT scores 0.796 vs.\ 0.799 for the released model (paired difference $-0.003$ [$-0.008$, $+0.002$]; held-out minus seen $-0.003$ [$-0.009$, $+0.003$]), retrained SC ft/MAE scores 0.791 vs.\ 0.794 (held-out minus seen $+0.000$ [$-0.005$, $+0.005$]), and retrained Cytoself scores 0.695 vs.\ 0.692 (paired difference $+0.004$ [$-0.006$, $+0.013$]; held-out minus seen $-0.009$ [$-0.020$, $+0.001$]). Every retrained SubCell model calls all 9 expert positives under XGBoost, and retrained Cytoself calls 8. Moreover, the gain from fine-tuning does not differ detectably between unseen and seen genes: retrained SC ft/ViT exceeds frozen four-channel SubCell by $+0.020$ [$+0.008$, $+0.031$] on held-out genes vs.\ $+0.024$ [$+0.018$, $+0.029$] on seen genes (difference $-0.004$ [$-0.016$, $+0.008$]).

Retrained models likewise match released models on blinded visual labels (Table~\ref{tab:val_heldout_profile}): fine-tuned SubCell ViT achieves AUROC 0.928 vs.\ 0.929 (XGBoost) and 0.931 vs.\ 0.935 (PA), MAE achieves 0.928 vs.\ 0.926 (XGBoost) and 0.934 vs.\ 0.934 (PA), and Cytoself scores 0.925 vs.\ 0.912 (XGBoost) with a modest drop under PA (0.829 vs.\ 0.882).

\begin{table*}[!htbp]\centering\tiny
\caption{\textbf{Held-out-gene retraining on the Table~\ref{tab:xgb_hit_rates_t4_gfp} standard.} All available variants. Columns 2--4: gene-balanced mean XGBoost AUROC with 95\% gene-bootstrap CI over all genes, the 24 held-out genes, and the remaining seen genes. \emph{PA}: gene-balanced \texttt{mAP\_norm} on held-out genes (floored at 0). \emph{Expert}: AUROC against \citet{Lacoste2024_39353438} labels on held-out genes (9 positives, 11 negatives) and positives called. Difference rows are paired gene-bootstrap differences; ``Held-out minus seen'' tests whether the preceding difference is larger on held-out genes (signed zeros such as $-0.000$ and $+0.000$ reflect rounding to three decimals). Three seeds of SC ft/ViT differ by 0.002 AUROC on held-out genes. All-genes CIs reuse Table~\ref{tab:xgb_hit_rates_t4_gfp} resamples and match its entries; held-out and seen CIs share one resample set per subset for paired differences.}
\label{tab:val_heldout_retraining}
\begin{adjustbox}{max width=\textwidth}
\begin{tabular}{lccccc}
\toprule
Model & All genes & Held-out genes & Seen genes & PA, held-out & Expert, held-out \\
\midrule
\multicolumn{6}{l}{\textbf{SubCell ViT}} \\
SC ft/ViT, retrained & 0.807 [0.788, 0.829] & 0.796 [0.739, 0.855] & 0.810 [0.791, 0.830] & 0.420 & 0.92 (9/9) \\
SC ft/ViT & 0.808 [0.789, 0.829] & 0.799 [0.744, 0.855] & 0.810 [0.790, 0.831] & 0.421 & 0.91 (9/9) \\
SC frozen 4ch/ViT & 0.784 [0.765, 0.806] & 0.776 [0.721, 0.834] & 0.786 [0.766, 0.808] & 0.340 & 0.90 (9/9) \\
\quad Retrained minus SC ft/ViT & & \textminus0.003 [\textminus0.008, +0.002] & +0.000 [\textminus0.002, +0.002] & & \\
\quad Held-out minus seen & & \textminus0.003 [\textminus0.009, +0.003] & & & \\
\quad Retrained minus SC frozen 4ch/ViT & & +0.020 [+0.008, +0.031] & +0.024 [+0.018, +0.029] & & \\
\quad Held-out minus seen & & \textminus0.004 [\textminus0.016, +0.008] & & & \\
SC ft 3ch/ViT, retrained & 0.771 [0.750, 0.794] & 0.765 [0.709, 0.824] & 0.773 [0.752, 0.796] & 0.371 & 0.90 (9/9) \\
SC frozen 3ch/ViT & 0.743 [0.723, 0.765] & 0.741 [0.686, 0.799] & 0.744 [0.723, 0.766] & 0.322 & 0.90 (8/9) \\
\quad Retrained minus SC frozen 3ch/ViT & & +0.025 [+0.015, +0.033] & +0.029 [+0.024, +0.034] & & \\
\quad Held-out minus seen & & \textminus0.004 [\textminus0.015, +0.006] & & & \\
SC ft 2ch/ViT, retrained & 0.751 [0.730, 0.774] & 0.747 [0.692, 0.808] & 0.752 [0.729, 0.776] & 0.411 & 0.91 (9/9) \\
SC frozen 2ch/ViT & 0.728 [0.708, 0.751] & 0.725 [0.671, 0.787] & 0.729 [0.706, 0.752] & 0.346 & 0.92 (9/9) \\
\quad Retrained minus SC frozen 2ch/ViT & & +0.021 [+0.014, +0.029] & +0.023 [+0.019, +0.027] & & \\
\quad Held-out minus seen & & \textminus0.001 [\textminus0.010, +0.008] & & & \\
\midrule
\multicolumn{6}{l}{\textbf{SubCell MAE}} \\
SC ft/MAE, retrained & 0.796 [0.776, 0.818] & 0.791 [0.731, 0.850] & 0.797 [0.776, 0.819] & 0.395 & 0.90 (9/9) \\
SC ft/MAE & 0.799 [0.780, 0.821] & 0.794 [0.736, 0.852] & 0.800 [0.779, 0.821] & 0.397 & 0.89 (9/9) \\
SC frozen 4ch/MAE & 0.770 [0.750, 0.792] & 0.761 [0.705, 0.819] & 0.772 [0.750, 0.793] & 0.329 & 0.90 (9/9) \\
\quad Retrained minus SC ft/MAE & & \textminus0.003 [\textminus0.007, +0.000] & \textminus0.003 [\textminus0.007, \textminus0.000] & & \\
\quad Held-out minus seen & & +0.000 [\textminus0.005, +0.005] & & & \\
\quad Retrained minus SC frozen 4ch/MAE & & +0.030 [+0.018, +0.041] & +0.025 [+0.020, +0.030] & & \\
\quad Held-out minus seen & & +0.004 [\textminus0.009, +0.016] & & & \\
SC ft 3ch/MAE, retrained & 0.767 [0.746, 0.791] & 0.765 [0.708, 0.825] & 0.768 [0.746, 0.791] & 0.382 & 0.90 (9/9) \\
SC frozen 3ch/MAE & 0.742 [0.721, 0.765] & 0.740 [0.685, 0.800] & 0.742 [0.720, 0.766] & 0.329 & 0.91 (9/9) \\
\quad Retrained minus SC frozen 3ch/MAE & & +0.025 [+0.013, +0.038] & +0.025 [+0.020, +0.031] & & \\
\quad Held-out minus seen & & \textminus0.001 [\textminus0.014, +0.014] & & & \\
SC ft 2ch/MAE, retrained & 0.759 [0.738, 0.781] & 0.754 [0.701, 0.813] & 0.760 [0.737, 0.782] & 0.396 & 0.90 (9/9) \\
SC frozen 2ch/MAE & 0.736 [0.715, 0.758] & 0.736 [0.685, 0.794] & 0.736 [0.714, 0.759] & 0.358 & 0.91 (9/9) \\
\quad Retrained minus SC frozen 2ch/MAE & & +0.018 [+0.010, +0.025] & +0.024 [+0.019, +0.029] & & \\
\quad Held-out minus seen & & \textminus0.007 [\textminus0.016, +0.003] & & & \\
\midrule
\multicolumn{6}{l}{\textbf{Cytoself}} \\
Cytoself, retrained & 0.707 [0.685, 0.730] & 0.695 [0.639, 0.756] & 0.709 [0.686, 0.733] & 0.207 & 0.86 (8/9) \\
Cytoself & 0.695 [0.675, 0.717] & 0.692 [0.642, 0.747] & 0.696 [0.675, 0.719] & 0.204 & 0.87 (9/9) \\
\quad Retrained minus Cytoself & & +0.004 [\textminus0.006, +0.013] & +0.013 [+0.008, +0.019] & & \\
\quad Held-out minus seen & & \textminus0.009 [\textminus0.020, +0.001] & & & \\
\bottomrule
\end{tabular}
\end{adjustbox}
\end{table*}

\paragraph{Localization retrieval after held-out-gene retraining.}
Table~\ref{tab:val_heldout_hpa} reports HPA reference-localization retrieval (mean \texttt{mAP\_norm} over 21 locations, T4 reference profiles, gene-bootstrap 95\% CI; protocol as in Table~\ref{tab:hpa_numbers}) for every model retrained without the 24 held-out genes. Retraining leaves HPA retrieval essentially unchanged across all fine-tuned SubCell models (four channels: ViT 0.077 vs.\ 0.079, MAE 0.077 vs.\ 0.078; three channels: ViT 0.071 vs.\ 0.072, MAE 0.077 vs.\ 0.078; two channels: ViT 0.061 vs.\ 0.061, MAE 0.069 vs.\ 0.068), each remaining above its channel-matched frozen counterpart, though three models retain slightly fewer significant locations (four-channel ViT 6 and MAE 7 vs.\ 8; three-channel MAE 5 vs.\ 6). Cytoself is also unchanged in mean score (0.035 vs.\ 0.034), with 0 vs.\ 2 significant locations.

\paragraph{Unified evaluation profile on the 24 held-out genes.}
Table~\ref{tab:val_heldout_profile} collects every metric available on the 162 variants of the 24 held-out genes across all settings: gene-balanced score, expert-call agreement, blinded-label agreement, hit calls (with recall and precision against blinded labels), and within-gene ClinVar agreement. Within-gene ClinVar agreement is weakly informative on this subset: of 162 variants, 102 carry a pathogenic or benign label, but only 8 genes contain both classes, and 315 of the 339 within-gene comparisons come from BRCA1 alone (21 pathogenic $\times$ 15 benign). Pair-weighted agreement is therefore essentially a BRCA1 test, where no setting separates pathogenic from benign variants (0.37--0.60). Table~\ref{tab:val_heldout_profile} instead reports the gene-balanced mean of per-gene AUROCs (counting BRCA1 once), which is higher for learned settings (XGBoost 0.69--0.93) but rests on only 8 genes (6 contributing 1--2 comparisons) and also reaches 0.64--0.72 for intensity baselines; we therefore evaluate clinical agreement on all genes in Tables~\ref{tab:supp_hits_detail} and~\ref{tab:predictors_pa}.

\subsubsection{Decomposing what mislocalization hits capture}
\label{app:validation:hit_anatomy}

To quantify the composition of model-called hits across the 162 held-out variants, we assigned each hit of seven learned image settings (fine-tuned SubCell ViT and MAE, frozen three-channel SubCell ViT and MAE, MorphEM-GFP, MorphEM-ALL, and Cytoself) to the first matching category in priority order: (1) clear relocalization (majority-of-three blinded label); (2) no majority blinded label; (3) \emph{added-stain hits}, where the counterpart with fewer context stains is not a hit (MorphEM-GFP for MorphEM-ALL; frozen three-channel SubCell for fine-tuned four-channel SubCell---distinct from the GFP-free ``context-only'' features of Appendix~\ref{app:validation:channels}); (4) surviving per-cell GFP-intensity matching (Appendix~\ref{app:validation:intensity}); and (5) lost under GFP-intensity matching while retained under the same-size random subset, split by whether the mean-GFP-intensity baseline (Appendix~\ref{app:validation:baselines}) also calls a hit (indicating a mean-intensity shift, distinct from total abundance) or not (spurious intensity shift).

Percentages are rounded independently, so category totals can exceed 100\%. Pooled across the seven learned settings, hits decompose under XGBoost and PA, respectively, into clear relocalizations (41\% under XGBoost, 51\% under PA), hits surviving GFP-intensity matching---reflecting partial redistribution or other spatial shifts not explained by GFP brightness (25\% and 11\%), added-stain hits (19\% and 9\%), mean-GFP intensity shifts (3\% and 3\%), spurious intensity shifts lost under matching without a mean-intensity hit (1\% and 1\%), and unresolved hits that are also lost under random subsampling, unscored after matching, or lacking a majority label (12\% and 25\%, of which 3\% and 4\% lack a majority label). Loss under random subsampling primarily reflects statistical power loss, as intensity matching retains roughly one-quarter of cells (preventing finer splitting of PA hits).

Two additional diagnostics clarify this breakdown. First, expected background noise cannot be assigned to individual variants, but multiplying the empirical control false-hit rate by the number of held-out variants accounts for roughly 12\% of XGBoost hits and 27\% of PA hits (27\% and 36\% under leave-one-control-gene-out control rates). Second, added-stain hits arise chiefly from fine-tuned four-channel SubCell (35--37 of its 74--79 XGBoost hits relative to frozen three-channel SubCell, where fine-tuning and added stains co-occur); frozen four-channel SubCell shows a comparable count over frozen three-channel SubCell (24--31), confirming that most stem from the added stain (outside the seven settings, CellProfiler-ALL has 20 of 75 added-stain hits over CellProfiler-GFP). Finally, 17 of the 27 visually confirmed clear relocalizations also differ in GFP intensity, confirming that real relocalization and brightness shifts frequently co-occur.

\begin{table}[!htbp]\centering\small
\caption{\textbf{HPA localization retrieval after held-out-gene retraining.} Mean \texttt{mAP\_norm} over the 21 HPA locations with gene-bootstrap 95\% CI and count of significant locations (as in Table~\ref{tab:hpa_numbers}). \emph{Frozen}: channel-matched frozen SubCell model; --: no frozen counterpart.}
\label{tab:val_heldout_hpa}
\begin{tabular}{llll}
\toprule
Model & Trained on all genes & Retrained without held-out genes & Frozen \\
\midrule
SC ft/ViT & 0.079 [0.057, 0.103] (8) & 0.077 [0.056, 0.101] (6) & 0.066 [0.050, 0.084] (5) \\
SC ft 3ch/ViT & 0.072 [0.054, 0.093] (5) & 0.071 [0.053, 0.092] (5) & 0.063 [0.045, 0.082] (8) \\
SC ft 2ch/ViT & 0.061 [0.045, 0.081] (5) & 0.061 [0.046, 0.081] (5) & 0.044 [0.032, 0.062] (4) \\
SC ft/MAE & 0.078 [0.058, 0.102] (8) & 0.077 [0.057, 0.099] (7) & 0.071 [0.053, 0.090] (5) \\
SC ft 3ch/MAE & 0.078 [0.059, 0.101] (6) & 0.077 [0.058, 0.099] (5) & 0.063 [0.047, 0.082] (5) \\
SC ft 2ch/MAE & 0.068 [0.050, 0.088] (5) & 0.069 [0.051, 0.089] (5) & 0.058 [0.043, 0.077] (5) \\
Cytoself & 0.034 [0.023, 0.049] (2) & 0.035 [0.024, 0.047] (0) & -- \\
\bottomrule
\end{tabular}
\end{table}
\FloatBarrier

\begin{table*}[!htbp]\centering
\caption{\textbf{Unified evaluation profile on the 24 held-out genes, supervised (XGBoost) and unsupervised retrieval (PA).} All 162 available variants of the 24 held-out genes. \emph{Score}: gene-balanced mean AUROC (XGBoost) or gene-balanced \texttt{mAP\_norm} floored at 0 (PA). \emph{Expert}: AUROC against \citet{Lacoste2024_39353438} calls (9 positives, 11 negatives) and positives called. \emph{Blinded labels}: AUROC (gene-bootstrap 95\% CI) and AP against majority-of-three blinded clear relocalizations (27 of 154 labeled variants; Appendix~\ref{app:validation:blinded_scoring}). \emph{Hits}: \v{S}id\'ak hit rate, recall, and precision against blinded labels. \emph{ClinVar}: gene-balanced within-gene AUROC (informative genes in parentheses; $^{*}$within-gene permutation $p<0.05$, uncorrected). Retrained rows exclude the 24 held-out genes during training (Appendix~\ref{app:representations:heldout_genes}). n/m: not meaningful (single-feature retrieval); --: no PA score. The PA block reports score, blinded-label AUROC, and hit rate.}
\label{tab:val_heldout_profile}
\begingroup\footnotesize
\setlength{\tabcolsep}{3pt}
\begin{adjustbox}{max width=\textwidth}
\begin{tabular}{l|lllllll|lll}
\toprule
 & \multicolumn{7}{c|}{XGBoost} & \multicolumn{3}{c}{PA} \\
\cmidrule(lr){2-8}\cmidrule(lr){9-11}
 & & Expert & \multicolumn{2}{c}{Blinded labels} & & Hits vs labels & ClinVar & & Blinded labels & \\
Setting & Score & AUROC (called) & AUROC [CI] & AP & Hits \% & Recall / prec. & gene-balanced (genes) & Score & AUROC [CI] & Hits \% \\
\midrule
\multicolumn{11}{l}{\textit{Adapted, released (trained on all genes)}} \\
SC ft/ViT & 0.799 & 0.91 (9/9) & 0.93 [0.81, 0.99] & 0.76 & 46 & 0.93 / 0.34 & 0.70 (8) & 0.421 & 0.93 [0.85, 0.98] & 30 \\
SC ft/MAE & 0.794 & 0.89 (9/9) & 0.93 [0.81, 0.99] & 0.79 & 49 & 0.93 / 0.32 & 0.76$^{*}$ (8) & 0.397 & 0.93 [0.85, 0.99] & 31 \\
SC ft 3ch/ViT & 0.766 & 0.90 (9/9) & 0.93 [0.83, 0.99] & 0.83 & 28 & 0.81 / 0.49 & 0.90$^{*}$ (8) & 0.371 & 0.94 [0.88, 0.98] & 23 \\
SC ft 2ch/ViT & 0.748 & 0.91 (9/9) & 0.94 [0.84, 1.00] & 0.86 & 36 & 0.85 / 0.42 & 0.79$^{*}$ (8) & 0.411 & 0.93 [0.85, 0.99] & 33 \\
SC ft 3ch/MAE & 0.766 & 0.90 (9/9) & 0.93 [0.82, 0.99] & 0.79 & 28 & 0.81 / 0.50 & 0.90$^{*}$ (8) & 0.383 & 0.93 [0.84, 0.99] & 26 \\
SC ft 2ch/MAE & 0.754 & 0.90 (9/9) & 0.93 [0.83, 0.99] & 0.83 & 41 & 0.89 / 0.38 & 0.91$^{*}$ (8) & 0.398 & 0.92 [0.81, 0.98] & 35 \\
Cytoself & 0.692 & 0.87 (9/9) & 0.91 [0.82, 0.98] & 0.76 & 45 & 0.89 / 0.34 & 0.79$^{*}$ (8) & 0.204 & 0.88 [0.78, 0.95] & 15 \\
\midrule
\multicolumn{11}{l}{\textit{Adapted, retrained without the 24 held-out genes}} \\
SC ft/ViT & 0.796 & 0.92 (9/9) & 0.93 [0.81, 0.99] & 0.75 & 44 & 0.89 / 0.34 & 0.70 (8) & 0.420 & 0.93 [0.83, 0.98] & 30 \\
SC ft/MAE & 0.791 & 0.90 (9/9) & 0.93 [0.81, 0.99] & 0.75 & 48 & 0.93 / 0.33 & 0.88$^{*}$ (8) & 0.395 & 0.93 [0.85, 0.99] & 30 \\
SC ft 3ch/ViT & 0.765 & 0.90 (9/9) & 0.94 [0.84, 1.00] & 0.85 & 26 & 0.81 / 0.54 & 0.90$^{*}$ (8) & 0.371 & 0.94 [0.87, 0.98] & 24 \\
SC ft 2ch/ViT & 0.747 & 0.91 (9/9) & 0.94 [0.85, 1.00] & 0.84 & 33 & 0.81 / 0.44 & 0.85$^{*}$ (8) & 0.411 & 0.93 [0.85, 0.99] & 32 \\
SC ft 3ch/MAE & 0.765 & 0.90 (9/9) & 0.92 [0.80, 0.99] & 0.80 & 27 & 0.81 / 0.52 & 0.84$^{*}$ (8) & 0.382 & 0.93 [0.83, 0.99] & 26 \\
SC ft 2ch/MAE & 0.754 & 0.90 (9/9) & 0.93 [0.83, 0.99] & 0.85 & 36 & 0.85 / 0.41 & 0.91$^{*}$ (8) & 0.396 & 0.92 [0.80, 0.98] & 36 \\
Cytoself & 0.695 & 0.86 (8/9) & 0.93 [0.83, 0.99] & 0.80 & 44 & 0.85 / 0.33 & 0.93$^{*}$ (8) & 0.207 & 0.83 [0.72, 0.95] & 25 \\
\midrule
\multicolumn{11}{l}{\textit{Frozen (pretrained or engineered, no MisLocus training)}} \\
SC frozen 4ch/ViT & 0.776 & 0.90 (9/9) & 0.94 [0.81, 1.00] & 0.88 & 41 & 0.89 / 0.36 & 0.69 (8) & 0.340 & 0.94 [0.86, 0.99] & 27 \\
SC frozen 4ch/MAE & 0.761 & 0.90 (9/9) & 0.94 [0.80, 1.00] & 0.88 & 40 & 0.89 / 0.38 & 0.88$^{*}$ (8) & 0.329 & 0.93 [0.83, 0.99] & 22 \\
SC frozen 3ch/MAE & 0.740 & 0.91 (9/9) & 0.93 [0.82, 1.00] & 0.83 & 25 & 0.81 / 0.55 & 0.90$^{*}$ (8) & 0.329 & 0.94 [0.85, 0.99] & 25 \\
SC frozen 3ch/ViT & 0.741 & 0.90 (8/9) & 0.94 [0.84, 1.00] & 0.88 & 20 & 0.78 / 0.66 & 0.76$^{*}$ (8) & 0.322 & 0.94 [0.88, 0.99] & 24 \\
SC frozen 2ch/ViT & 0.725 & 0.92 (9/9) & 0.94 [0.85, 1.00] & 0.87 & 33 & 0.81 / 0.43 & 0.92$^{*}$ (8) & 0.346 & 0.92 [0.80, 0.98] & 30 \\
SC frozen 2ch/MAE & 0.736 & 0.91 (9/9) & 0.93 [0.82, 1.00] & 0.87 & 34 & 0.81 / 0.42 & 0.91$^{*}$ (8) & 0.358 & 0.93 [0.82, 0.99] & 29 \\
MorphEM ALL & 0.751 & 0.90 (9/9) & 0.93 [0.80, 0.99] & 0.85 & 22 & 0.78 / 0.62 & 0.91$^{*}$ (8) & 0.236 & 0.91 [0.79, 0.98] & 12 \\
MorphEM GFP & 0.729 & 0.89 (9/9) & 0.93 [0.83, 1.00] & 0.85 & 36 & 0.85 / 0.41 & 0.77$^{*}$ (8) & 0.359 & 0.95 [0.89, 0.99] & 29 \\
DINOv3 ViT-S ALL & 0.739 & 0.84 (8/9) & 0.93 [0.80, 0.99] & 0.85 & 27 & 0.85 / 0.53 & 0.84$^{*}$ (8) & 0.260 & 0.90 [0.76, 0.98] & 15 \\
DINOv3 ViT-S GFP & 0.720 & 0.84 (8/9) & 0.93 [0.83, 0.99] & 0.85 & 38 & 0.85 / 0.38 & 0.77$^{*}$ (8) & 0.342 & 0.92 [0.83, 0.99] & 28 \\
CellProfiler ALL & 0.774 & 0.90 (8/9) & 0.86 [0.72, 0.99] & 0.49 & 46 & 0.85 / 0.31 & 0.85$^{*}$ (8) & 0.064 & 0.70 [0.60, 0.85] & 1 \\
CellProfiler GFP & 0.775 & 0.89 (8/9) & 0.92 [0.83, 0.98] & 0.72 & 36 & 0.89 / 0.41 & 0.70 (8) & 0.093 & 0.82 [0.68, 0.92] & 2 \\
\midrule
\multicolumn{11}{l}{\textit{Trivial baselines}} \\
Intensity GFP & 0.613 & 0.84 (8/9) & 0.77 [0.64, 0.89] & 0.45 & 28 & 0.63 / 0.39 & 0.64 (8) & n/m & n/m & n/m \\
Intensity ALL & 0.688 & 0.79 (3/9) & 0.56 [0.41, 0.87] & 0.29 & 31 & 0.33 / 0.18 & 0.72 (8) & 0.168 & 0.47 [0.32, 0.69] & 30 \\
Intensity context & 0.620 & 0.36 (0/9) & 0.39 [0.27, 0.61] & 0.15 & 33 & 0.26 / 0.13 & 0.69 (8) & 0.137 & 0.37 [0.25, 0.55] & 22 \\
Cell count (site) & 0.573 & 0.59 (1/9) & 0.44 [0.27, 0.75] & 0.21 & 10 & 0.19 / 0.29 & 0.33 (8) & -- & -- & -- \\
\bottomrule
\end{tabular}
\end{adjustbox}
\endgroup

\end{table*}

\end{document}